\pdfoutput=1
\documentclass[10pt]{article}
\usepackage{agibot_report}
\newcommand{\ReportTitle}{EgoCraft: A Recipe for Turning\\Human Experience into Robot Skills}
\newcommand{\ReportCoreAuthors}{%
\ReportAuthor{Yan~Huang$^{1,2}$}\ReportAuthorSep
\ReportAuthor{Linqing~Zhong$^{1,3}$}\ReportAuthorSep
\ReportAuthor{Yang~Zhao$^{1,4}$}\ReportAuthorSep
\ReportAuthor{Yingqiao~Wang$^{1,4}$}\ReportAuthorSep
\ReportAuthor{Xinyue~Zhang$^{1,2}$}\ReportAuthorSep
\ReportAuthor{Yuan~Xu$^{1,5}$}\ReportAuthorSep
\ReportAuthor{Ziyu~Xiong$^{1\dagger}$}}
\newcommand{\ReportContributors}{%
\ReportAuthor{Jing~Wu$^{1}$}\ReportAuthorSep
\ReportAuthor{Renxue~Wan$^{1}$}\ReportAuthorSep
\ReportAuthor{Bingcheng~Peng$^{1}$}\ReportAuthorSep
\ReportAuthor{Aogelijiang~Niyazi$^{6}$}\ReportAuthorSep
\ReportAuthor{Daizhen~Lv$^{1}$}\ReportAuthorSep
\ReportAuthor{Lianjin~Ye$^{6}$}\ReportAuthorSep
\ReportAuthor{Zhiwen~Hou$^{6}$}\ReportAuthorSep
\ReportAuthor{Bowen~Jiang$^{6}$}\ReportAuthorSep
\ReportAuthor{Kunyu~Yu$^{6}$}\ReportAuthorSep
\ReportAuthor{Guanghui~Ren$^{1}$}\ReportAuthorSep
\ReportAuthor{Xuan~Hu$^{1}$}\ReportAuthorSep
\ReportAuthor{Zhikai~Cai$^{1}$}\ReportAuthorSep
\ReportAuthor{Geng~Xi$^{1}$}\ReportAuthorSep
\ReportAuthor{Si~Liu$^{3}$}}
\newcommand{\ReportSupervisors}{%
\ReportAuthor{Wenbo~Ding$^{2}$}\ReportAuthorSep
\ReportAuthor{Maoqing~Yao$^{1,6*}$}}
\newcommand{\ReportAffiliations}{%
\mbox{$^{1}$AgiBot}\ReportAffiliationSep
\mbox{$^{2}$Tsinghua University}\ReportAffiliationSep
\mbox{$^{3}$Beihang University}\ReportAffiliationSep
\mbox{$^{4}$Shanghai Jiao Tong University}\ReportAffiliationSep
\mbox{$^{5}$Chinese Academy of Sciences}\ReportAffiliationSep
\mbox{$^{6}$Maniformer}}
\newcommand{\ReportAuthorNote}{$^{\dagger}$Project lead.\quad $^{*}$Corresponding author.}
\newcommand{\ReportDate}{December 2026}
\newcommand{\ReportVersion}{}
\newcommand{\ReportProjectURL}{https://egocraft-research.github.io/}
\newcommand{\ReportCodeURL}{https://github.com/AgibotTech/EgoCraft}
\newcommand{\ReportModelsURL}{https://huggingface.co/agibot-world/EgoCraft-4B-Base}
\newcommand{\ReportCoverNote}{}

\hypersetup{
  pdftitle={\ReportTitle},
  pdfauthor={\ReportCoreAuthors\ReportAuthorSep\ReportContributors\ReportAuthorSep\ReportSupervisors},
  pdfsubject={AgiBot Technical Report}
}
\usepackage{float}
\usepackage{needspace}
\usepackage{wrapfig}
\newsavebox{\sidegraphic}
\newcommand{\sidefigure}[3]{%
  \par
  \sbox{\sidegraphic}{\begin{minipage}{#1\linewidth}
    \centering
    \captionsetup{type=figure,font=reportwrapcaption,skip=3pt}%
    #2%
  \end{minipage}}%
  \Needspace{\dimexpr\ht\sidegraphic+\dp\sidegraphic+6pt\relax}%
  \begin{wrapfigure}{r}{\wd\sidegraphic}
    \vspace{-\intextsep}%
    \usebox{\sidegraphic}%
    \vspace{-4pt}%
  \end{wrapfigure}%
  #3\par}
\usepackage{placeins}
\usepackage{longtable}
\usetikzlibrary{fadings}
\begin{document}
\MakeReportCover{%

Egocentric human videos capture everyday manipulation at scale, providing diverse interactions and environmental contexts for robot policy learning. However, unlike robot teleoperation data, they lack reliable action labels and differ in visual perspective and end-effector kinematics. Hence, careful design is required to harness the full potential of egocentric data.
In this work, we investigate how to comprehensively incorporate egocentric data to effectively transfer human experience into robot skills. To begin with, we devise an automated data processing pipeline, which transforms raw recordings into a comprehensive training corpus spanning multiple dimensions of supervision: visual sequences capturing environmental dynamics, diverse visual question answering (VQA) pairs supporting semantic understanding and embodied grounding, and reliable action trajectories representing manipulation behaviors.
Building on this pipeline, we introduce EgoCraft, a vision--language--action (VLA) model pre-trained on over 100,000 hours of egocentric human videos. A unified architecture is designed to enable joint, end-to-end learning of visual dynamics, language grounding, and manipulation from these heterogeneous data sources.
Then, we perform extensive simulation and real-world evaluations, covering zero-shot transfer, few-shot adaptation, long-horizon execution, and dexterous manipulation.
EgoCraft achieves 58.56\% average success rate on RoboCasa365 and 87.08\% on RoboCasa GR1 Tabletop, demonstrating the effectiveness of our approach.
Moreover, detailed ablation studies are conducted to further evaluate the contributions of visual prediction and embodied grounding, as well as the effects of action supervision quality and representation granularity. These findings provide empirical guidance, from supervision design to training strategy, for effective use of egocentric data.
}{%
    \includegraphics[width=\linewidth]{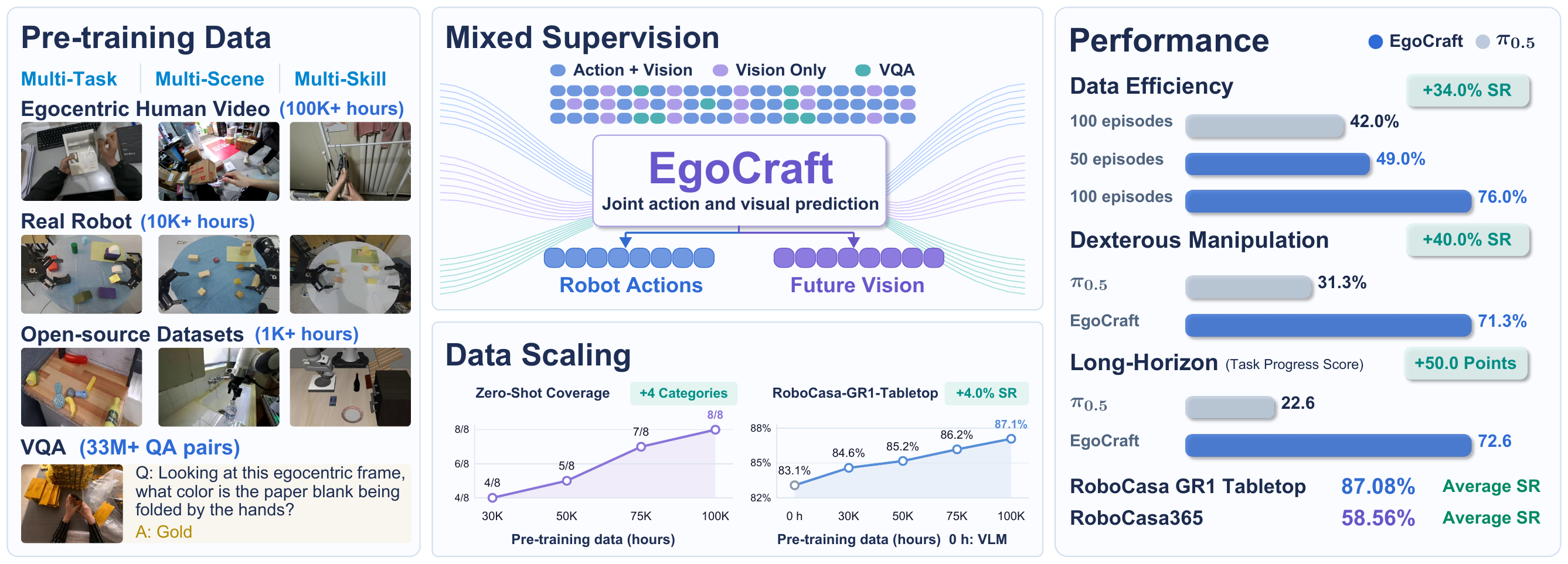}\par
    \captionof{figure}{EgoCraft turns human experience into transferable robot skills. Left: Our raw data sources consist of egocentric human videos, a limited amount of real-robot data, and publicly available datasets. An automated data processing pipeline is devised to transform these raw data into embodied question answering pairs. Center: EgoCraft is designed as a unified architecture to enable co-training on heterogeneous data sources, jointly optimizing action prediction, future visual prediction, and embodied VQA objectives. Right: Through pre-training on egocentric data, EgoCraft achieves remarkable performance against $\pi_{0.5}$, including few-shot adaptation, dexterous manipulation, and long-horizon execution.}
    \label{fig:cover-teaser}
}
\ReportTOC

\section{Introduction}
\label{sec:intro}
Generalist robot policies enable robots to perform manipulation tasks across diverse objects and unstructured environments~\cite{rt1_2023,octo_2024,pi05_2025}, paving the way for robotic systems capable of operating autonomously in a wide range of real-world scenarios. However, training such policies places substantial demands on both the quality and scale of manipulation data. To meet these demands, considerable research efforts have been devoted to building high-quality robot demonstration datasets through real-world teleoperation~\cite{oxe_2024,droid_2024,agibotworld2025}. Nevertheless, real-world data collection remains constrained by robot hardware availability, teleoperation throughput, and the diversity of accessible environments. Consequently, scaling up diverse robot experience remains a major bottleneck for generalist policy learning.

Alternatively, egocentric human video can be recorded independently of robot hardware, allowing data collection to span diverse everyday environments and capture a rich range of manipulation behaviors~\cite{epickitchens_2022,ego4d_2022,egoexo4d_2024,egodex_2025,humannet2026}. These properties make egocentric data a promising paradigm for robot learning. Motivated by this potential, recent approaches~\cite{egomimic2024,egoscale2026,humanscale2026,openhumanwam2026} have explored different paradigms of extracting transferable knowledge from human videos, including visual sequence prediction, language-based embodied reasoning, and action representation learning..
For instance, Dyna-2~\cite{dyna2_2026} learns transferable world--action models through video and action prediction. PhysBrain~\cite{physbrain_2025} converts egocentric videos into structured question--answer supervision to enhance embodied awareness. HumanEgo~\cite{humanego_2026} learns policies from hand--object interaction representations with dense auxiliary supervision. Together, these studies demonstrate the potential of human experience to support robot learning through diverse forms of supervision. However, how to effectively integrate these complementary signals into a unified robotic policy, and how each contributes to downstream robotic manipulation capabilities, remain insufficiently explored.

To address these questions, we investigate a systematic recipe for transforming large-scale egocentric human experience into transferable robot skills. Intuitively, an egocentric recording captures human wrist motion alongside the visual and semantic context of an interaction, providing three complementary sources of supervision for robot learning. First, human wrist trajectories provide direct action supervision for manipulation learning. Second, accompanying video sequences provide future visual prediction targets, enabling videos without robot action annotations to contribute to learning environmental dynamics~\cite{dyna2_2026}. Third, scene semantics and spatial relations embedded in egocentric videos can be expressed through embodied visual question answering (VQA), providing structured supervision to enhance a policy's embodied reasoning capabilities~\cite{physbrain_2025}. By jointly leveraging these signals for policy pre-training and evaluating the resulting models across diverse downstream tasks, we systematically investigate the individual contributions and complementary benefits of different forms of egocentric supervision.

To convert raw recordings into training data for these complementary objectives, we develop an automated data processing pipeline. Specifically, given an egocentric recording, we sample video frames and construct predefined multidimensional QA templates, such as scene understanding and object grounding. An open-source vision--language model (VLM)~\cite{qwen35_2026} assists with question--answer generation, phrasing refinement, and quality verification to produce high-quality embodied VQA pairs. In parallel, we produce human motion annotations via Maniformer's in-house handpose algorithm. Then, we retarget human motion to the robot and use the resulting retargeting errors to assess the reliability of action annotations. During training, action supervision is applied only to high-quality wrist trajectories.
Meanwhile, the video sequences provide future visual prediction targets for learning environmental dynamics.
Building on this pipeline, we construct a large-scale pre-training corpus comprising over 100K hours of egocentric recordings and 33.18M embodied VQA pairs.

Subsequently, we introduce EgoCraft, a vision--language--action (VLA) model pre-trained on over 100K hours of egocentric data. As shown in Fig.~\ref{fig:cover-teaser}, EgoCraft jointly optimizes action prediction, future visual prediction, and embodied VQA objectives within a unified architecture.

Empirically, we evaluate EgoCraft through extensive simulation and real-world experiments. In simulation, EgoCraft achieves average success rates of 58.56\% on RoboCasa365 and 87.08\% on RoboCasa-GR1-Tabletop. On real hardware, we validate the transfer of egocentric experience to robot skills across multiple evaluation settings, including zero-shot deployment and few-shot adaptation. Finally, systematic scaling and ablation studies are performed to investigate the effects of data scale, supervision design, and training strategies on downstream transfer.

Our main contributions are summarized as follows:
\begin{itemize}
  \item \textbf{An automated pipeline for large-scale egocentric data construction (\S~\ref{sec:corpus}).} We develop an automated pipeline that transforms raw egocentric recordings into complementary action, visual prediction, and embodied VQA supervision, featuring template-guided question--answer generation and retargeting-based action quality assessment.
  
  \item \textbf{A unified VLA framework for multi-objective learning (\S~\ref{sec:model-pretrain}--\S~\ref{sec:posttrain-eval}).} We introduce EgoCraft, a VLA model pre-trained on over 100K hours of egocentric human recordings, which jointly learns manipulation, visual dynamics, and embodied grounding through end-to-end optimization with supervision-aware routing.
  
  \item \textbf{Systematic evaluation of egocentric supervision for human-to-robot transfer (\S~\ref{sec:capabilities}--\S~\ref{sec:ablations}).} Extensive simulation and real-world evaluations demonstrate the scaling and transfer benefits of large-scale egocentric pre-training, while controlled ablation studies quantify the individual contributions and complementary benefits of different supervision objectives.
\end{itemize}

\begin{figure}[t]
  \centering
  \includegraphics[width=\linewidth]{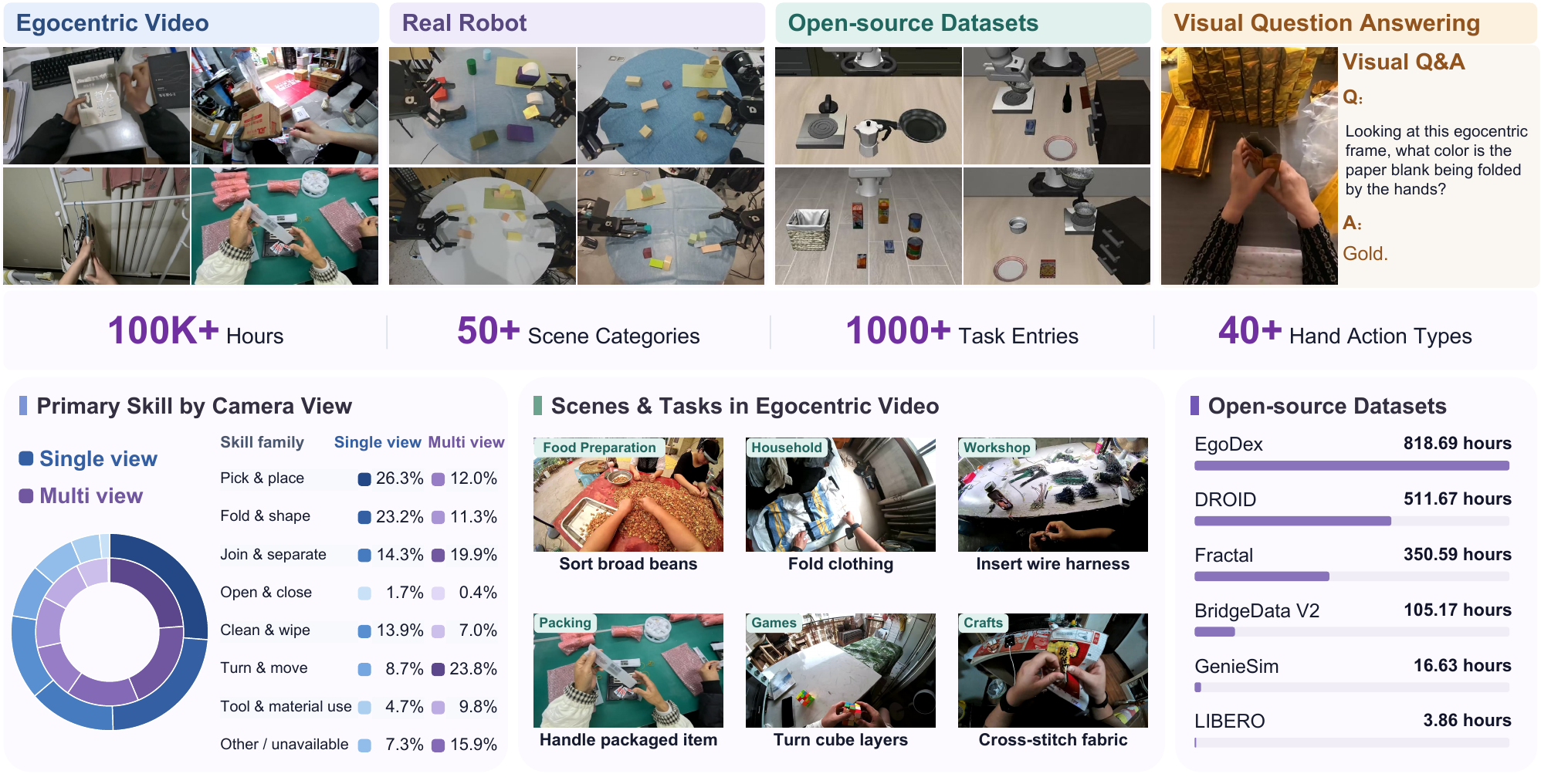}
  \caption{The EgoCraft pre-training corpus combines over 100K hours of egocentric data and 33.18M VQA pairs generated from our automated data processing pipeline. Top: we present the scale of each data category. Bottom: we summarize manipulation skill distributions in the egocentric data according to task annotations, illustrate representative scenes and tasks, and report the duration of each public dataset.}
  \label{fig:egocraft-data-sources}
\end{figure}

\section{Related Work}
\label{sec:related}

\subsection{From Human Video to Robot Policies}
\label{sec:rel-vla}
Human videos support robot learning through both visual knowledge and demonstrations of behavior. Early work trains visual encoders on human videos to convert camera images into features for robot policies. R3M~\cite{r3m_2022} combines temporal contrastive learning and video--language alignment to learn transferable visual features. Similarly, VIP~\cite{vip_2023} uses a goal-conditioned value objective to learn visual representations and rewards for robot control. Such representations help policies learn from limited robot data, but do not directly supply action targets. Therefore, recent work seeks behavioral supervision in the videos themselves. One route infers latent actions from visual transitions, as in LAPA~\cite{lapa2024}. Another aligns tracked human motion with robot demonstrations. For instance, EgoMimic~\cite{egomimic2024} uses a common camera-centered action frame for human--robot co-training, while HumanEgo~\cite{humanego_2026} encodes hand--object relations as interaction-centric tokens. More recently, Ego-MINT~\cite{egomint_2026} aligns video and action sequences through shared behavior tokens. Together, these approaches make action representation and human--robot alignment central to transfer.

\subsection{Learning Visual Dynamics and Embodied Grounding}
\label{sec:rel-wam}
Beyond trajectories, a recording also reveals the visual consequences and semantic context of an interaction. Future visual prediction turns successive frames into supervision, thus allowing videos without action labels to contribute to learning. GR-1~\cite{gr1_2024} and GR-2~\cite{gr2_2024} exploit this signal through video pre-training followed by joint visual and action learning. Meanwhile, embodied VQA makes scene semantics and spatial relations explicit, providing supervision for task grounding. PhysBrain~\cite{physbrain_2025} converts egocentric videos into template-guided QA to strengthen embodied understanding before policy adaptation. Visual prediction and VQA thus provide complementary supervision of temporal dynamics and task-relevant context. Accordingly, recent models bring these signals together with action learning. PhysBrain 1.5~\cite{physbrain15_2026} uses autoregressive learning over language, motion, and visual targets, whereas HWM-0~\cite{hwm0_2026} conditions video and action prediction branches on embodied vision--language representations.

\subsection{Scaling Egocentric Pre-training}
\label{sec:rel-ego}
With these supervision signals available, a natural next step is to enlarge the pre-training corpus. EgoScale~\cite{egoscale2026} scales wrist and finger-motion supervision for dexterous transfer, whereas Dyna-2~\cite{dyna2_2026} scales joint video--action pre-training to over one million hours. Open-HumanWAM~\cite{openhumanwam2026} further studies human-only and human--robot pre-training using a curated 50,000-hour corpus. These studies demonstrate that increasing egocentric experience can improve downstream robot transfer.
However, the contribution of additional footage depends on its supervision quality and the training setting. For instance, ACE-Ego-0~\cite{aceego_2026} weights noisy human pseudo-actions according to their reliability. Controlled studies further examine how the data is used: Ego4WAM~\cite{ego4wam2026} varies alignment, diversity, and available supervision, while some works~\cite{lendhands_2026} compare action representations and video--action pre-training objectives. Therefore, effective scaling requires coordinated choices about which data to use, which targets each sample provides, and how human and robot experience are combined.

In this work, we study these choices through joint action, future visual, and embodied VQA pre-training, with controlled evaluations of supervision design and human--robot training strategies.
\section{Automated Data Processing Pipeline}
\label{sec:corpus}

Our automated data processing pipeline converts egocentric recordings into three forms of supervision: wrist trajectories for action learning, video frame pairs for future visual prediction, and embodied VQA pairs for grounding scene semantics and spatial relations. The following subsections describe the source data and annotations (\S~\ref{sec:corpus-sources}), a common observation and action representation (\S~\ref{sec:corpus-unify}), and the processing steps that construct these training targets (\S~\ref{sec:corpus-pipeline}).

\subsection{Data Sources and Upstream Annotations}
\label{sec:corpus-sources}

As illustrated in Fig.~\ref{fig:egocraft-data-sources}, the pre-training corpus combines over 100K hours of human egocentric recordings with real-robot demonstrations and public real-world and simulation datasets. Together, these sources contain 14.79M episodes, where an episode denotes a recorded manipulation sequence. Using our automated data processing pipeline, we additionally generate 33.18M embodied question--answer pairs from the collected data to support semantic understanding and spatial grounding.

\textbf{Human egocentric demonstrations.} Human recordings supply most of the training hours and include single-view and multi-view videos of everyday manipulation in homes, kitchens, workshops, packing stations, and craft settings. Preparing these recordings for policy learning requires two complementary types of annotation: motion annotations for constructing action targets and semantic annotations for describing tasks and interaction steps. These annotations are obtained through two parallel processes.

To obtain motion annotations, we estimate head and hand poses from the available sensor observations. Specifically, for recordings with stereo video and inertial measurement unit (IMU) data, we utilize ORB-SLAM3~\cite{orbslam3_2021} to estimate head-camera poses in the world frame, while Maniformer's in-house handpose algorithm recovers 21 keypoints per hand from multi-camera observations. Wrist poses are expressed in the head-camera frame, and the head trajectory relates these frames across time.

To obtain semantic annotations in parallel, Maniformer's in-house VLM segments each video in time and captions the resulting segments, producing episode-level task instructions, subtask descriptions, and atomic-skill labels. These atomic-skill labels constitute the skill distributions in Fig.~\ref{fig:egocraft-data-sources}. Note that the \emph{Other / unavailable} category denotes segments labeled as having no meaningful manipulation content, including uninformative episode beginnings and endings.

Through these processes, we obtain motion and semantic annotations for policy training, which also serve as inputs to our action-grading and VQA-generation pipelines, as illustrated in \S~\ref{sec:corpus-pipeline}.

\textbf{Real-robot teleoperation.} Practically, incorporating real-robot demonstrations into pre-training, as a physical probe, allows us to monitor the progress of egocentric pre-training, as we can perform zero-shot robot evaluation by deploying the resulting checkpoints directly. Hence, during the data collection period, we complement the egocentric data with approximately 10K hours of teleoperated demonstrations on AgiBot G02. Specifically, we collect demonstrations using two end-effector types: SP-90D parallel grippers and 20-DoF WUJI dexterous hands. Note that the latter include both the first-generation WUJI Hand and the second-generation WUJI Hand~2, which we denote as WUJI Gen~1 and WUJI Gen~2, respectively.

\textbf{Public real-world and simulation datasets.} To broaden coverage across embodiments and domains, we incorporate six popular open-source datasets. Concretely, these include EgoDex~\cite{egodex_2025} for human manipulation; DROID~\cite{droid_2024}, Fractal~\cite{rt1_2023}, and BridgeData V2~\cite{bridgev2_2023} for robot manipulation on other embodiments; and GenieSim~\cite{geniesim_2026} and LIBERO~\cite{libero_2023} for simulated manipulation. However, these sources do not consistently provide complete action annotations, such as lacking joint states or end-effector poses. Consequently, we omit their action labels and use the videos only for future visual prediction.

\begin{figure}[t]
  \centering
  \includegraphics[width=\linewidth]{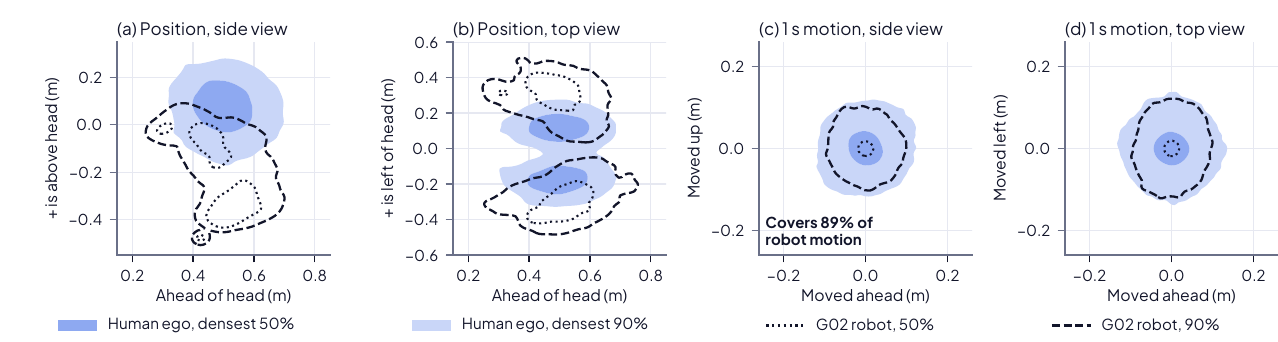}
  \caption{Human--robot motion distributions in the head-centric frame. (a, b) Absolute positions in side and top views. (c, d) One-second displacements in the same views. Shading shows the densest 50\% and 90\% of human trajectories retained for action supervision (L1--L2); G02 contours are dotted (50\%) and dashed (90\%).}
  \label{fig:ego-robot-coverage}
\end{figure}

\subsection{Unified Observation and Action Representation}
\label{sec:corpus-unify}

Human hand annotations are expressed in the head-camera frame, whereas robot end-effector poses are recovered in the robot base frame. Accordingly, we transform robot poses into the head-camera frame and adopt a common axis convention, so that both sources describe wrist motion relative to the observed head view. A shared channel layout then accommodates wrist motion and embodiment-specific gripper or finger commands.

\textbf{Observations.} The observation interface consists of a head image, optional left and right wrist images, and a language instruction. Available camera views occupy their designated slots; missing wrist views are filled with blank images and masked out of the backbone input. All images are resized with padding to 448\texttimes448, preserving the original aspect ratio without cropping.

\textbf{Head-camera reference frame.} We define $H_t$ at the head-camera pose at observation time $t$, with $x$ forward, $y$ left, and $z$ upward. The robot head-camera pose is obtained through forward kinematics, while the human head-camera pose comes from the supplied annotations; camera axes are converted to the common convention.

Let $W$ denote the world frame for human recordings or the base frame for robot demonstrations. We write the head-camera pose and a future human wrist or robot end-effector pose in $W$ as $\mathbf{T}^{W}_{H}(t)$ and $\mathbf{T}^{W}_{E}(t+k)$, respectively. For human recordings, the world-frame wrist pose is obtained by combining the camera-relative hand annotation with the estimated head-camera pose at $t+k$. Expressing the target in the current head-camera frame gives
\begin{equation}
\mathbf{T}^{H_t}_{E}(t+k) = \left[\mathbf{T}^{W}_{H}(t)\right]^{-1} \mathbf{T}^{W}_{E}(t+k).
\end{equation}
The reference frame remains fixed at time $t$ throughout the predicted action sequence. Thus, subsequent head motion does not change the coordinate frame of targets conditioned on the current image.

\textbf{Relative pose actions.} We resample trajectories to 30\,Hz and form action chunks of $H = 30$ steps, corresponding to a one-second control horizon. Let $\mathbf{p}_{t+k}$ and $\mathbf{R}_{t+k}$ denote the wrist position and rotation at time $t+k$, both expressed in the fixed frame $H_t$. The state records the current pose in this frame, with orientation stored as a rotation vector. Actions instead encode changes from that pose for $k = 0, \dots, H-1$:
\begin{equation}
\Delta\mathbf{p}_{t+k} = \mathbf{p}_{t+k} - \mathbf{p}_t, \qquad
\Delta\mathbf{r}_{t+k} = \log\!\left(\mathbf{R}_{t+k}\mathbf{R}_t^{\top}\right)^{\vee},
\end{equation}
where $\log(\cdot)^{\vee}$ maps a rotation matrix to its rotation vector. By subtracting the current position, relative translation removes static offsets in wrist placement and provides comparable local-motion targets across human and robot workspaces~\cite{umi_2024}. Gripper widths and finger angles, however, remain absolute control targets.

\begin{figure}[t]
  \centering
  \includegraphics[width=\linewidth]{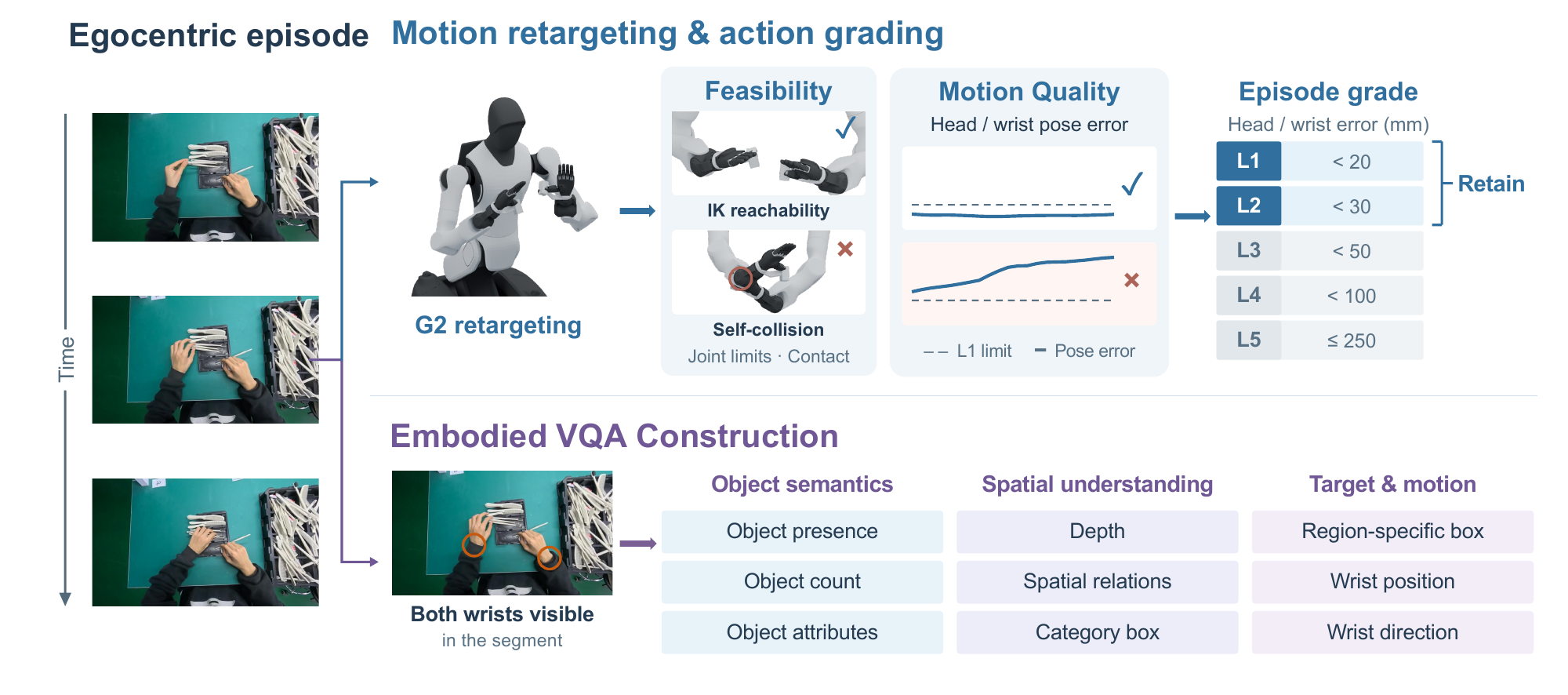}
  \caption{Action grading and VQA generation from egocentric recordings. Top: episodes are graded by median retargeting error, retaining L1--L2 for action supervision. Bottom: frames with both wrists in view yield nine question types grouped into scene understanding, object grounding, and hand position and motion.}
  \label{fig:ego-clip-targets}
\end{figure}

\textbf{Shared action layout.} Following the structured action layout of RDT-1B~\cite{rdt1b_2025}, we reserve six wrist-pose channels and 20 end-effector channels per arm, giving a 52-dimensional action vector:
\begin{equation}
\mathbf{a} = \left[\,\Delta\mathbf{p}^{L},\ \Delta\mathbf{r}^{L},\ \mathbf{g}^{L},\ \Delta\mathbf{p}^{R},\ \Delta\mathbf{r}^{R},\ \mathbf{g}^{R}\,\right] \in \mathbb{R}^{52},
\end{equation}
where superscripts $L$ and $R$ denote the two arms, $\Delta\mathbf{p}, \Delta\mathbf{r} \in \mathbb{R}^{3}$ encode wrist translation and rotation changes, and $\mathbf{g} \in \mathbb{R}^{20}$ holds end-effector commands. The state $\mathbf{s}$ uses the same layout but stores current wrist poses in $H_t$ in place of relative actions.

WUJI Gen~1 and Gen~2 hands fill all 20 end-effector channels with joint angles, while the SP-90D gripper uses only the first channel for opening width. For human recordings, we design the action space to retain only the 12 wrist channels; \S~\ref{sec:ablation-q3} compares this wrist-only design with additional finger supervision. An embodiment mask $\mathbf{m}_e \in \{0,1\}^{52}$ excludes unavailable channels from the action loss, which also ignores padded timesteps. Consequently, wrist-motion supervision is shared across human and robot demonstrations, while gripper and finger supervision comes from the corresponding robot data.

\textbf{Human--robot motion coverage.} To examine this representation empirically, we compare G02 teleoperation with the human trajectories retained for action supervision (\S~\ref{sec:corpus-pipeline}). Fig.~\ref{fig:ego-robot-coverage}(a, b) shows that absolute human wrist positions are generally higher and closer to the body midline than robot end-effector positions. Their one-second displacements, however, overlap substantially and cover most of the robot motion range (Fig.~\ref{fig:ego-robot-coverage}(c, d)). This overlap supports sharing local-motion targets despite differences in absolute wrist placement.

\subsection{Supervision Construction}
\label{sec:corpus-pipeline}

Using the annotations and shared representation above, we grade human wrist trajectories for action learning and generate embodied VQA pairs from skill segments (Fig.~\ref{fig:ego-clip-targets}). Video sequences additionally supply future visual targets without requiring action labels.

\begin{table}[!htbp]
\centering
\caption{Human episode grades and supervision assignments. Intervals refer to median retargeting error $\bar{E}$ (mm), with $E_i = +\infty$ for frames where the IK solver does not converge. An episode is marked Failed if $\bar{E}>250\,\mathrm{mm}$ or IK fails to converge on more than 5\% of its frames. Episode shares are percentages of all assessed episodes.}
\label{tab:egocraft-data-3}
\small
\setlength{\tabcolsep}{4pt}
\begin{tabularx}{\linewidth}{@{}l *{6}{>{\centering\arraybackslash}X}@{}}
\ReportTopRule
\multicolumn{1}{@{}>{\columncolor{TableHeadNeutral}[0pt][2pt]}c}{\rule[-3.2pt]{0pt}{11.2pt}\tablehead{Supervision}}
 & \multicolumn{2}{>{\columncolor{GradeGood}[2pt][2pt]}c}{\tablehead{Action and vision}}
 & \multicolumn{3}{>{\columncolor{GradeLow}[2pt][2pt]}c}{\tablehead{Vision only}}
 & \multicolumn{1}{>{\columncolor{GradeDrop}[2pt][0pt]}c@{}}{\tablehead{Discarded}} \\
\arrayrulecolor{TableRuleMuted}\cmidrule(r{2pt}){1-1}\cmidrule(l{2pt}r{2pt}){2-3}\cmidrule(l{2pt}r{2pt}){4-6}\cmidrule(l{2pt}){7-7}\arrayrulecolor{ReportInk}
Grade & L1 & L2 & L3 & L4 & L5 & Failed \\
\midrule
Median error $\bar{E}$ (mm) & $[0,20)$ & $[20,30)$ & $[30,50)$ & $[50,100)$ & $[100,250]$ & Otherwise \\
Episode share & 22.53\% & 33.47\% & 28.21\% & 11.62\% & 3.09\% & 1.08\% \\
\bottomrule
\end{tabularx}
\end{table}

\textbf{Retargeting-based action grading.} Retargeting error measures how closely human motion can be reproduced under G02's kinematic constraints. Tracking artifacts such as abrupt jumps and implausible poses can increase this error. We therefore use it as an indirect indicator of action-label reliability to select human wrist trajectories suitable for action supervision.

To compute this error, we first smooth head and wrist positions with a One-Euro filter~\cite{oneeuro_2012} and filter rotations on $\mathrm{SO}(3)$ to reduce tracking jitter. We then map these poses to G02's head and arm end links through fixed offsets. A velocity-level whole-body inverse kinematics (IK) solver tracks the targets under joint-position and velocity limits, and forward kinematics (FK) reconstructs the reached robot poses.

Specifically, for frame $i$ and link $e \in \{\mathrm{left}, \mathrm{right}, \mathrm{head}\}$, let $d_{e,i}$ be the position error in millimeters between the mapped human target and the FK-reconstructed pose, and $\theta_{e,i}$ the rotation error in radians. We combine these errors as
\begin{equation}
 E_i = \max_{e}\left[d_{e,i} + 2L_e\sin(\theta_{e,i}/2)\right],
\end{equation}
where $2L_e\sin(\theta_{e,i}/2)$ converts the angular error into the linear displacement at lever arm $L_e$: 207\,mm from wrist to fingertip and 500\,mm from head to workspace. Note that the maximum assigns each frame the error of its worst-matched link.

We summarize each episode by its median frame-level retargeting error, $\bar{E} = \operatorname{median}_i E_i$. Then, we assign a quality grade using the thresholds and failure criteria in Tab.~\ref{tab:egocraft-data-3}. These grades determine the supervision used for training: L1--L2 episodes provide action and future visual supervision, L3--L5 provide future visual supervision only, and Failed episodes are discarded. For action supervision, the targets remain the human wrist trajectories in the shared representation; the IK--FK reconstruction is used only for grading.

\sidefigure{.54}{
  \includegraphics[width=\linewidth]{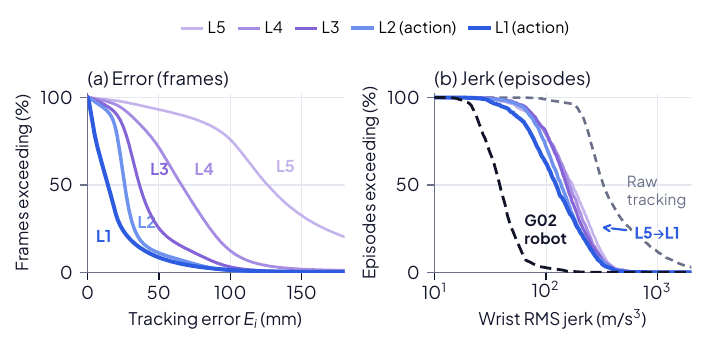}
  \caption{Motion quality across retargeting grades. (a) Fraction of frames above each retargeting error threshold. (b) Fraction of episodes above each root-mean-square (RMS) wrist-jerk threshold, comparing raw human tracking, grades L1--L5, and G02 teleoperation.}
  \label{fig:grade-filtering}
}{%
\textbf{Trajectory statistics across grades.} Fig.~\ref{fig:grade-filtering}(a) reports the distribution of frame-level retargeting errors for each grade. Panel~(b) describes temporal smoothness using root-mean-square (RMS) wrist jerk, where jerk is the rate of change of acceleration. It compares raw human tracking, graded trajectories, and G02 teleoperation. \S~\ref{sec:ablation-q4} evaluates the downstream effect of selecting high-grade trajectories for action supervision.
}

\textbf{Embodied VQA generation.} In parallel with action grading, we sample frames from valid skill segments to construct questions about the scene, objects, and hand position and motion.

Predefined templates cover nine question types in three groups. \emph{Scene understanding} covers object presence, relative depth, spatial relations, counting, and attributes such as color or open/closed state. \emph{Object grounding} asks for bounding boxes of category instances or a target specified by a referring expression. \emph{Hand position and motion} asks for the current wrist position and its instruction-conditioned motion direction over the next second.

Qwen3.5-35B-A3B~\cite{qwen35_2026} generates answers for \emph{scene understanding} and \emph{object grounding}, whereas answers for \emph{hand position and motion} are computed from the projected wrist trajectories. Generated pairs undergo model-based verification and question rewriting to improve visual consistency and question clarity. Appendix~\ref{app:vqa-examples} details frame selection, QA construction, and verification, and provides corpus statistics and visualizations.

\textbf{Future visual supervision.} Finally, we pair a current head-view frame with a target frame one second later to supervise how the visual scene evolves. These pairs are constructed from retained human recordings, robot demonstrations, and public or simulation videos. Since no action annotation is required, usable videos can contribute even when their motion labels are unreliable or unavailable.

The pipeline therefore produces three types of training samples: trajectories with action and visual targets, clips with visual targets only, and static embodied VQA pairs. The next section describes how EgoCraft jointly learns from these samples, including their routing to the corresponding training objectives (\S~\ref{sec:arch-routing}).

\section{EgoCraft Model Training}
\label{sec:model-pretrain}

To train one model across action-labeled trajectories, vision-only videos, and static VQA pairs without letting missing or noisy labels corrupt the action head, EgoCraft couples a multimodal conditioning backbone with a flow-matching Joint DiT (\S~\ref{sec:arch-model}), optimizes three joint objectives (\S~\ref{sec:arch-objectives}), and routes each sample inside mixed batches according to the signals it reliably provides (\S~\ref{sec:arch-routing}).

\begin{figure}[t]
  \centering
  \includegraphics[width=\linewidth]{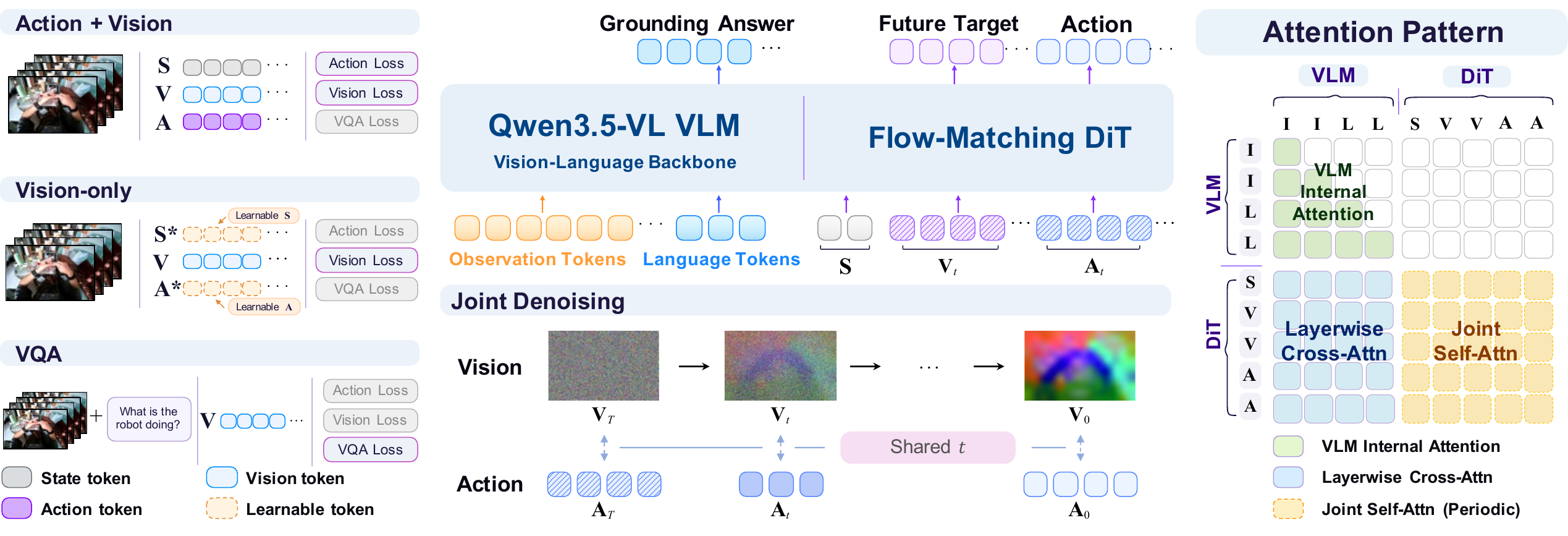}
  \caption{EgoCraft couples a Qwen3.5-VL backbone with a flow-matching Joint DiT under supervision-aware sample routing. Left: routing of action--vision, vision-only (via learnable state and action tokens), and VQA samples. Center: shared VLM conditioning paired with coupled visual and action denoising. Right: attention pattern combining VLM internal attention, layerwise cross-attention, and periodic joint self-attention.}
  \label{fig:model-arch}
\end{figure}

\subsection{Model Architecture}
\label{sec:arch-model}

EgoCraft combines three components (Fig.~\ref{fig:model-arch}): a vision--language conditioning backbone, a frozen visual target encoder, and a Joint DiT with approximately 300M parameters.

\textbf{Vision--language backbone and latent visual target.} Qwen3.5-VL-4B~\cite{qwen35_2026} serves as the shared conditioning backbone. At timestep $t$, it encodes the observation $\mathbf{o}_t = [\mathbf{I}^{h}_t, \mathbf{I}^{l}_t, \mathbf{I}^{r}_t]$ (head view plus optional synchronized wrist views) and language instruction $\ell_t$ into conditioning features $\mathbf{c}_t = f_\theta(\mathbf{o}_t, \ell_t)$, while retaining its native autoregressive language head for embodied VQA. Rather than reconstructing raw pixels, we encode the future head frame with a frozen DINOv3-ViT-S encoder~\cite{dinov3_2025} $\phi$ to form the latent visual target
\begin{equation}
\mathbf{z}_{t+\Delta} = \phi\big(\mathbf{I}^{h}_{t+\Delta}\big) \in \mathbb{R}^{N \times d_z},
\end{equation}
where $\Delta$ denotes a prediction offset of 1 second, $N = 196$ is the number of patch tokens, and $d_z = 384$ is the feature width.

\textbf{Joint Diffusion Transformer.} The Joint DiT~\cite{dit_2023} jointly denoises an action chunk $\mathbf{A}_t = [\mathbf{a}_t, \dots, \mathbf{a}_{t+H-1}] \in \mathbb{R}^{H \times 52}$ ($H = 30$) and the future visual features $\mathbf{z}_{t+\Delta}$ via flow matching~\cite{flowmatching_2023}. At flow time $\tau$, modality-specific encoders project the proprioceptive state $\mathbf{s}_t$, noisy visual features $\mathbf{z}_{t+\Delta}^{\tau}$, and noisy action chunk $\mathbf{A}_t^{\tau}$ into a shared width and concatenate them into one sequence $[\mathbf{s}_t; \mathbf{z}_{t+\Delta}^{\tau}; \mathbf{A}_t^{\tau}]$ of $1 + N + H$ tokens. The network stacks eight blocks, each comprising four cross-attention layers followed by one joint self-attention layer: successive cross-attention layers condition every token on successive layers of $\mathbf{c}_t$, while joint self-attention couples motor intent with predicted scene dynamics. Flow time $\tau$ modulates every layer via adaptive layer normalization.

\subsection{Training Objectives}
\label{sec:arch-objectives}

EgoCraft is trained end to end by combining conditional flow matching on temporal trajectories with autoregressive cross-entropy on static grounding samples. We partition the training corpus into three disjoint subsets by available supervision: action-labeled trajectories $\mathcal{D}_A$, vision-only video clips $\mathcal{D}_V$, and static embodied VQA pairs $\mathcal{D}_Q$ (routing details in \S~\ref{sec:arch-routing}). Given Gaussian noise $\boldsymbol{\epsilon}_a, \boldsymbol{\epsilon}_z \sim \mathcal{N}(\mathbf{0}, \mathbf{I})$ and a shared flow time $\tau \in [0, 1]$ sampled from a shifted Beta distribution favoring noisier states~\cite{pi0_2024,grootn1_2025}, we form linear interpolants
\begin{equation}
\mathbf{A}_t^{\tau} = \tau \mathbf{A}_t + (1 - \tau)\,\boldsymbol{\epsilon}_a, \qquad
\mathbf{z}_{t+\Delta}^{\tau} = \tau \mathbf{z}_{t+\Delta} + (1 - \tau)\,\boldsymbol{\epsilon}_z,
\end{equation}
so that $\tau = 0$ is pure noise and $\tau = 1$ is data. Conditioned on $\mathbf{c}_t$, the Joint DiT predicts velocities for both streams,
\begin{equation}
\big(\mathbf{v}^{a}_{\theta}, \mathbf{v}^{z}_{\theta}\big) = \mathbf{v}_{\theta}\big(\mathbf{A}_t^{\tau}, \mathbf{z}_{t+\Delta}^{\tau}, \mathbf{s}_t, \tau \mid \mathbf{c}_t\big),
\end{equation}
regressing against $\mathbf{A}_t - \boldsymbol{\epsilon}_a$ and $\mathbf{z}_{t+\Delta} - \boldsymbol{\epsilon}_z$:
\begin{align}
\mathcal{L}_{A} &= \mathbb{E}_{\mathcal{D}_A,\, \tau,\, \boldsymbol{\epsilon}_a} \big\| \mathbf{v}^{a}_{\theta} - (\mathbf{A}_t - \boldsymbol{\epsilon}_a) \big\|_2^2, \\
\mathcal{L}_{V} &= \mathbb{E}_{\mathcal{D}_A \cup \mathcal{D}_V,\, \tau,\, \boldsymbol{\epsilon}_z} \big\| \mathbf{v}^{z}_{\theta} - (\mathbf{z}_{t+\Delta} - \boldsymbol{\epsilon}_z) \big\|_2^2.
\end{align}
Action loss $\mathcal{L}_{A}$ averages strictly over valid embodiment channels and non-padded timesteps (\S~\ref{sec:corpus-unify}), so empty end-effector channels never produce gradients.

Static grounding examples bypass the Joint DiT and apply next-token cross-entropy over answer tokens $\mathbf{y} = (y_1, \dots, y_L)$ through the native Qwen3.5-VL-4B head:
\begin{equation}
\mathcal{L}_{Q} = \mathbb{E}_{\mathcal{D}_Q} \left[ -\frac{1}{L} \sum_{j=1}^{L} \log p_\theta\big(y_j \mid y_{<j}, \mathbf{o}_t, \ell_t\big) \right].
\end{equation}
The full training loss weights the three branches as
\begin{equation}
\mathcal{L} = \lambda_{A} \mathcal{L}_{A} + \lambda_{V} \mathcal{L}_{V} + \lambda_{Q} \mathcal{L}_{Q}.
\end{equation}

\subsection{Supervision-Aware Sample Routing}
\label{sec:arch-routing}

Because sources differ in which signals they provide reliably, every training sample is routed to exactly one subset: robot teleoperation and human L1--L2 episodes enter $\mathcal{D}_A$ (supervising both $\mathcal{L}_{A}$ and $\mathcal{L}_{V}$); human L3--L5 episodes and action-free open-source or simulation videos enter $\mathcal{D}_V$ (supervising $\mathcal{L}_{V}$ with $\mathcal{L}_{A}$ masked out); and static VQA examples enter $\mathcal{D}_Q$ (supervising $\mathcal{L}_{Q}$).

Samples from $\mathcal{D}_A$ and $\mathcal{D}_V$ are mixed within the same batches and must share the $1 + N + H$ token layout of the Joint DiT. Feeding dummy zeros for action-free samples would distort the shared state and action encoders; instead, every sample in $\mathcal{D}_V$ bypasses both encoders and populates the state slot and $H$ action slots with learnable placeholder embeddings, forming $[\tilde{\mathbf{s}}; \mathbf{z}_{t+\Delta}^{\tau}; \tilde{\mathbf{A}}]$. These tokens keep mixed batches aligned and participate in joint self-attention with visual tokens while reserving the state and action encoders strictly for verified trajectories. At inference time, the model always invokes the true state and action encoders.

\section{Effects of Pre-training Scale}
\label{sec:capabilities}
\label{sec:cap-taxonomy}
\label{sec:cap-zeroshot}
\label{sec:cap-scaling}

\sidefigure{.58}{
  \includegraphics[width=\linewidth]{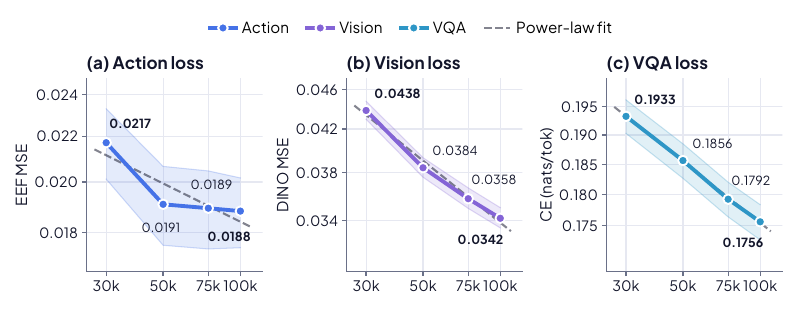}
  \caption{Held-out validation loss decreases monotonically across all three objectives from 30K to 100K pre-training hours. Validation losses on log--log axes for (a) action flow matching, (b) future visual prediction, and (c) embodied VQA; each point averages three neighboring checkpoints.}
  \vspace{-7mm}
  \label{fig:scaling-loss}
}
{%
In this section, we examine how scaling pre-training from 30K to 100K hours affects model performance. We evaluate three aspects: held-out prediction losses (\S~\ref{sec:scaling-loss}), zero-shot real-world manipulation (\S~\ref{sec:scaling-zeroshot}), and downstream adaptation through task-specific post-training (\S~\ref{sec:scaling-finetuning}).
}

\subsection{Held-Out Prediction Losses}
\label{sec:scaling-loss}

\textbf{Validation loss scales monotonically across all three objectives.} Prior to physical deployment, we evaluate checkpoints spanning 30K to 100K hours on a held-out validation set covering action flow matching, future DINOv3 visual prediction, and embodied VQA, averaging three neighboring checkpoints per scale under identical validation queries and fixed flow-matching noise to smooth optimization variance (Fig.~\ref{fig:scaling-loss}). Validation loss falls steadily across every branch, though at different rates. Future visual prediction exhibits the strongest scaling response, following a clean power law and dropping by 21.92\%.

Embodied VQA cross-entropy likewise follows a tight power law, falling by 9.16\% as the backbone absorbs broader grounding data. Action flow-matching loss drops sharpest between 30K and 50K hours before showing diminishing returns, suggesting that low-level wrist prediction saturates earlier than visual dynamics and semantic grounding under the same data growth.

\subsection{Zero-Shot Manipulation Performance}
\label{sec:scaling-zeroshot}

\definecolor{ZsCatA}{HTML}{2F4F9E}
\definecolor{ZsCatB}{HTML}{4572E7}
\definecolor{ZsCatC}{HTML}{6F8DEA}
\definecolor{ZsCatD}{HTML}{9FB4F0}
\definecolor{ZsCatE}{HTML}{C4B3ED}
\definecolor{ZsCatF}{HTML}{9C86D6}
\definecolor{ZsCatG}{HTML}{7E68C2}
\definecolor{ZsCatH}{HTML}{AAB6CD}
\definecolor{ZsFrame}{HTML}{DDE3F3}
\newlength{\zstw}\newlength{\zsth}
\newlength{\zsiw}\newlength{\zsih}\newlength{\zstih}


\begin{figure}[t]
  \centering
  \setlength{\zstw}{\dimexpr(\linewidth-24pt)/4\relax}%
  \setlength{\zsiw}{\zstw}%
  \setlength{\zsih}{\dimexpr(0.5\zsiw-0.9pt)*360/640\relax}%
  \setlength{\zsth}{\dimexpr\zsih+19.0pt\relax}%
  \begin{tikzpicture}
    \useasboundingbox (0,0) rectangle (\zstw,\zsth);
    \fill[ZsCatA, rounded corners=0.8pt] (0pt,{\zsth-7.2pt}) rectangle (5.4pt,{\zsth-1.8pt});
    \node[anchor=base west, inner sep=0, font=\sffamily\scriptsize\bfseries, text=ReportInk] at (8.2pt,{\zsth-6.8pt}) {Instruction grounding};
    \node[anchor=north west, inner sep=0, text width=\zstw, align=flush left,
          font=\sffamily\fontsize{5.8}{6.8}\selectfont, text=ReportMuted] at (0pt,{\zsth-10.0pt}) {Follow target attributes \& spatial cues.};
  \node[anchor=north west, inner sep=0] at (0pt,\zsih) {\includegraphics[width=\dimexpr0.5\zsiw-0.9pt\relax,height=\zsih]{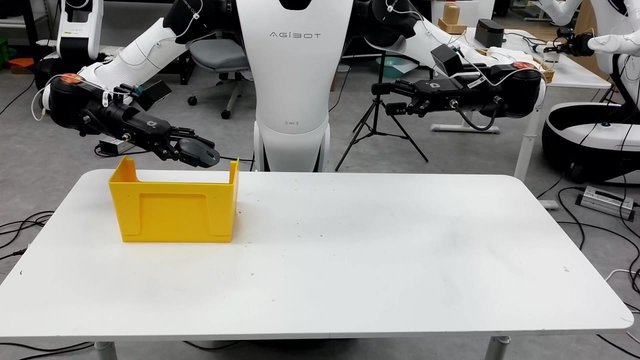}};
  \draw[ReportLine, line width=0.4pt] (0pt,\zsih) rectangle ({\dimexpr0pt+0.5\zsiw-0.9pt\relax},{\dimexpr\zsih-\zsih\relax});
  \node[anchor=north west, inner sep=0] at (0.5\zsiw+0.9pt,\zsih) {\includegraphics[width=\dimexpr0.5\zsiw-0.9pt\relax,height=\zsih]{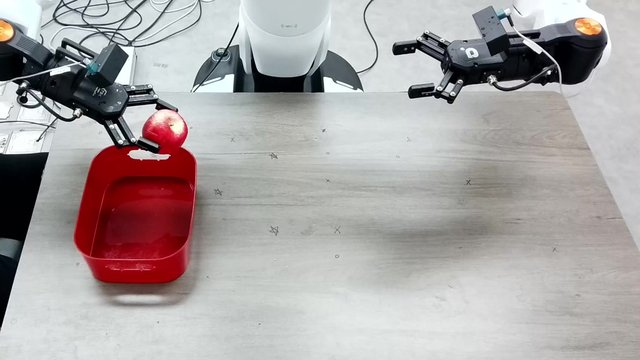}};
  \draw[ReportLine, line width=0.4pt] (0.5\zsiw+0.9pt,\zsih) rectangle ({\dimexpr0.5\zsiw+0.9pt+0.5\zsiw-0.9pt\relax},{\dimexpr\zsih-\zsih\relax});
  \end{tikzpicture}\hfill%
  \begin{tikzpicture}
    \useasboundingbox (0,0) rectangle (\zstw,\zsth);
    \fill[ZsCatB, rounded corners=0.8pt] (0pt,{\zsth-7.2pt}) rectangle (5.4pt,{\zsth-1.8pt});
    \node[anchor=base west, inner sep=0, font=\sffamily\scriptsize\bfseries, text=ReportInk] at (8.2pt,{\zsth-6.8pt}) {Object generalization};
    \node[anchor=north west, inner sep=0, text width=\zstw, align=flush left,
          font=\sffamily\fontsize{5.8}{6.8}\selectfont, text=ReportMuted] at (0pt,{\zsth-10.0pt}) {Grasp \& place novel shapes and items.};
  \node[anchor=north west, inner sep=0] at (0pt,\zsih) {\includegraphics[width=\dimexpr0.5\zsiw-0.9pt\relax,height=\zsih]{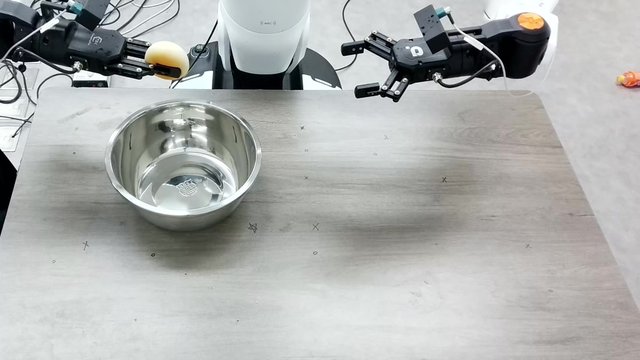}};
  \draw[ReportLine, line width=0.4pt] (0pt,\zsih) rectangle ({\dimexpr0pt+0.5\zsiw-0.9pt\relax},{\dimexpr\zsih-\zsih\relax});
  \node[anchor=north west, inner sep=0] at (0.5\zsiw+0.9pt,\zsih) {\includegraphics[width=\dimexpr0.5\zsiw-0.9pt\relax,height=\zsih]{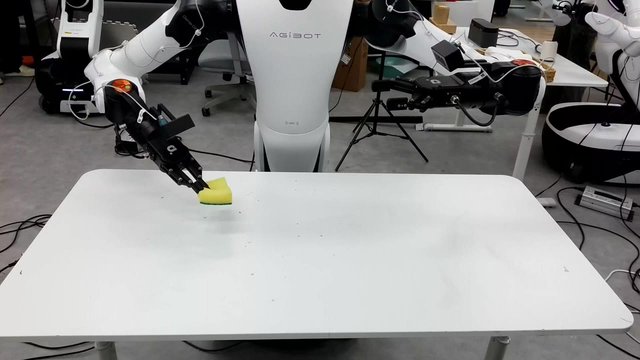}};
  \draw[ReportLine, line width=0.4pt] (0.5\zsiw+0.9pt,\zsih) rectangle ({\dimexpr0.5\zsiw+0.9pt+0.5\zsiw-0.9pt\relax},{\dimexpr\zsih-\zsih\relax});
  \end{tikzpicture}\hfill%
  \begin{tikzpicture}
    \useasboundingbox (0,0) rectangle (\zstw,\zsth);
    \fill[ZsCatC, rounded corners=0.8pt] (0pt,{\zsth-7.2pt}) rectangle (5.4pt,{\zsth-1.8pt});
    \node[anchor=base west, inner sep=0, font=\sffamily\scriptsize\bfseries, text=ReportInk] at (8.2pt,{\zsth-6.8pt}) {Tool use};
    \node[anchor=north west, inner sep=0, text width=\zstw, align=flush left,
          font=\sffamily\fontsize{5.8}{6.8}\selectfont, text=ReportMuted] at (0pt,{\zsth-10.0pt}) {Wipe, sweep, pour, scoop, or stir.};
  \node[anchor=north west, inner sep=0] at (0pt,\zsih) {\includegraphics[width=\dimexpr0.5\zsiw-0.9pt\relax,height=\zsih]{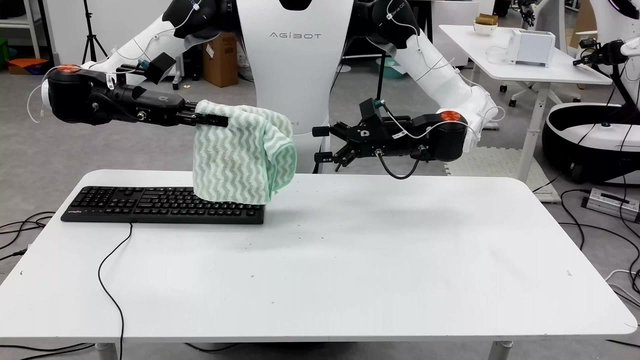}};
  \draw[ReportLine, line width=0.4pt] (0pt,\zsih) rectangle ({\dimexpr0pt+0.5\zsiw-0.9pt\relax},{\dimexpr\zsih-\zsih\relax});
  \node[anchor=north west, inner sep=0] at (0.5\zsiw+0.9pt,\zsih) {\includegraphics[width=\dimexpr0.5\zsiw-0.9pt\relax,height=\zsih]{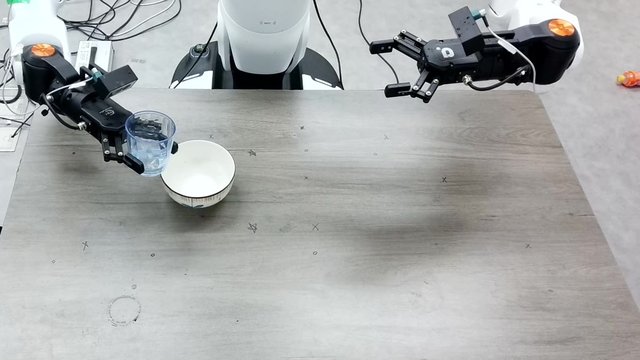}};
  \draw[ReportLine, line width=0.4pt] (0.5\zsiw+0.9pt,\zsih) rectangle ({\dimexpr0.5\zsiw+0.9pt+0.5\zsiw-0.9pt\relax},{\dimexpr\zsih-\zsih\relax});
  \end{tikzpicture}\hfill%
  \begin{tikzpicture}
    \useasboundingbox (0,0) rectangle (\zstw,\zsth);
    \fill[ZsCatD, rounded corners=0.8pt] (0pt,{\zsth-7.2pt}) rectangle (5.4pt,{\zsth-1.8pt});
    \node[anchor=base west, inner sep=0, font=\sffamily\scriptsize\bfseries, text=ReportInk] at (8.2pt,{\zsth-6.8pt}) {Non-rigid objects};
    \node[anchor=north west, inner sep=0, text width=\zstw, align=flush left,
          font=\sffamily\fontsize{5.8}{6.8}\selectfont, text=ReportMuted] at (0pt,{\zsth-10.0pt}) {Handle cloth, paper, rope, and socks.};
  \node[anchor=north west, inner sep=0] at (0pt,\zsih) {\includegraphics[width=\dimexpr0.5\zsiw-0.9pt\relax,height=\zsih]{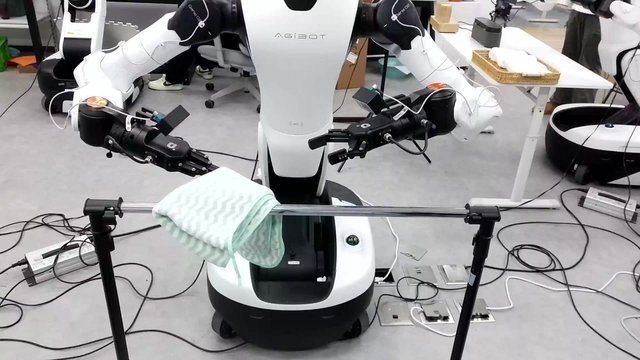}};
  \draw[ReportLine, line width=0.4pt] (0pt,\zsih) rectangle ({\dimexpr0pt+0.5\zsiw-0.9pt\relax},{\dimexpr\zsih-\zsih\relax});
  \node[anchor=north west, inner sep=0] at (0.5\zsiw+0.9pt,\zsih) {\includegraphics[width=\dimexpr0.5\zsiw-0.9pt\relax,height=\zsih]{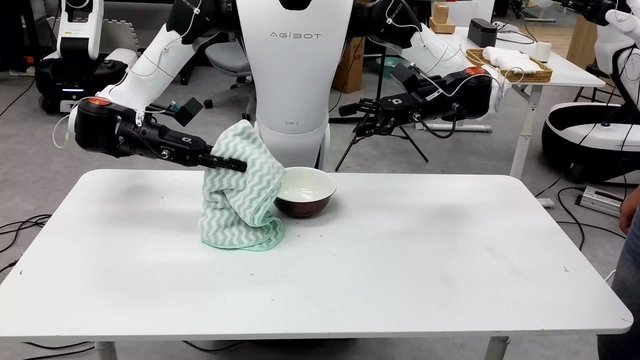}};
  \draw[ReportLine, line width=0.4pt] (0.5\zsiw+0.9pt,\zsih) rectangle ({\dimexpr0.5\zsiw+0.9pt+0.5\zsiw-0.9pt\relax},{\dimexpr\zsih-\zsih\relax});
  \end{tikzpicture}\\[10pt]
  \begin{tikzpicture}
    \useasboundingbox (0,0) rectangle (\zstw,\zsth);
    \fill[ZsCatE, rounded corners=0.8pt] (0pt,{\zsth-7.2pt}) rectangle (5.4pt,{\zsth-1.8pt});
    \node[anchor=base west, inner sep=0, font=\sffamily\scriptsize\bfseries, text=ReportInk] at (8.2pt,{\zsth-6.8pt}) {Stable placement};
    \node[anchor=north west, inner sep=0, text width=\zstw, align=flush left,
          font=\sffamily\fontsize{5.8}{6.8}\selectfont, text=ReportMuted] at (0pt,{\zsth-10.0pt}) {Stack, nest, or stand items upright.};
  \node[anchor=north west, inner sep=0] at (0pt,\zsih) {\includegraphics[width=\dimexpr0.5\zsiw-0.9pt\relax,height=\zsih]{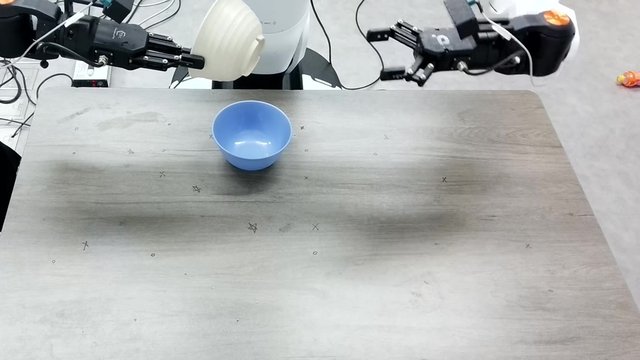}};
  \draw[ReportLine, line width=0.4pt] (0pt,\zsih) rectangle ({\dimexpr0pt+0.5\zsiw-0.9pt\relax},{\dimexpr\zsih-\zsih\relax});
  \node[anchor=north west, inner sep=0] at (0.5\zsiw+0.9pt,\zsih) {\includegraphics[width=\dimexpr0.5\zsiw-0.9pt\relax,height=\zsih]{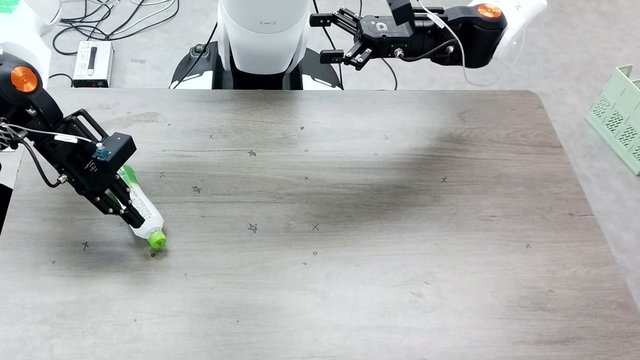}};
  \draw[ReportLine, line width=0.4pt] (0.5\zsiw+0.9pt,\zsih) rectangle ({\dimexpr0.5\zsiw+0.9pt+0.5\zsiw-0.9pt\relax},{\dimexpr\zsih-\zsih\relax});
  \end{tikzpicture}\hfill%
  \begin{tikzpicture}
    \useasboundingbox (0,0) rectangle (\zstw,\zsth);
    \fill[ZsCatF, rounded corners=0.8pt] (0pt,{\zsth-7.2pt}) rectangle (5.4pt,{\zsth-1.8pt});
    \node[anchor=base west, inner sep=0, font=\sffamily\scriptsize\bfseries, text=ReportInk] at (8.2pt,{\zsth-6.8pt}) {Insertion};
    \node[anchor=north west, inner sep=0, text width=\zstw, align=flush left,
          font=\sffamily\fontsize{5.8}{6.8}\selectfont, text=ReportMuted] at (0pt,{\zsth-10.0pt}) {Fit objects into tight slots or hooks.};
  \node[anchor=north west, inner sep=0] at (0pt,\zsih) {\includegraphics[width=\dimexpr0.5\zsiw-0.9pt\relax,height=\zsih]{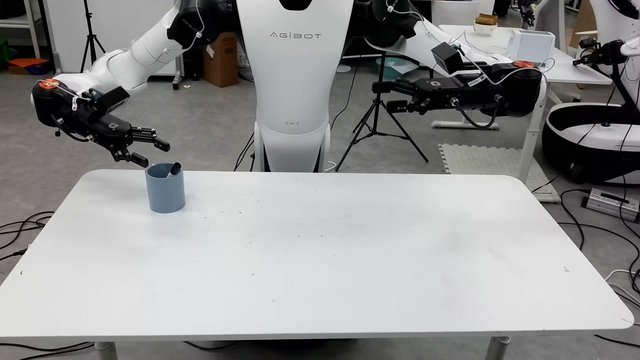}};
  \draw[ReportLine, line width=0.4pt] (0pt,\zsih) rectangle ({\dimexpr0pt+0.5\zsiw-0.9pt\relax},{\dimexpr\zsih-\zsih\relax});
  \node[anchor=north west, inner sep=0] at (0.5\zsiw+0.9pt,\zsih) {\includegraphics[width=\dimexpr0.5\zsiw-0.9pt\relax,height=\zsih]{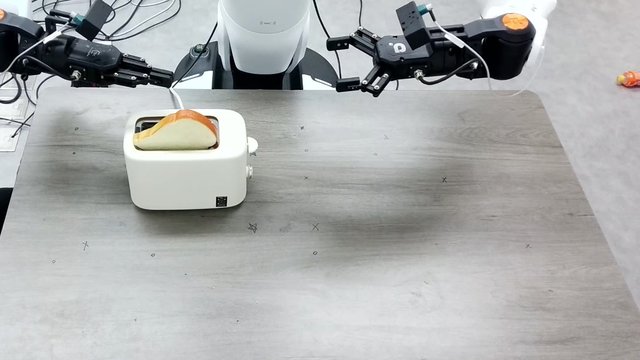}};
  \draw[ReportLine, line width=0.4pt] (0.5\zsiw+0.9pt,\zsih) rectangle ({\dimexpr0.5\zsiw+0.9pt+0.5\zsiw-0.9pt\relax},{\dimexpr\zsih-\zsih\relax});
  \end{tikzpicture}\hfill%
  \begin{tikzpicture}
    \useasboundingbox (0,0) rectangle (\zstw,\zsth);
    \fill[ZsCatG, rounded corners=0.8pt] (0pt,{\zsth-7.2pt}) rectangle (5.4pt,{\zsth-1.8pt});
    \node[anchor=base west, inner sep=0, font=\sffamily\scriptsize\bfseries, text=ReportInk] at (8.2pt,{\zsth-6.8pt}) {Articulated objects};
    \node[anchor=north west, inner sep=0, text width=\zstw, align=flush left,
          font=\sffamily\fontsize{5.8}{6.8}\selectfont, text=ReportMuted] at (0pt,{\zsth-10.0pt}) {Open lids, drawers, caps, and latches.};
  \node[anchor=north west, inner sep=0] at (0pt,\zsih) {\includegraphics[width=\dimexpr0.5\zsiw-0.9pt\relax,height=\zsih]{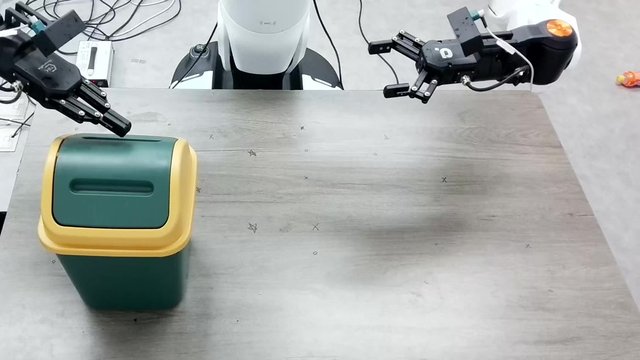}};
  \draw[ReportLine, line width=0.4pt] (0pt,\zsih) rectangle ({\dimexpr0pt+0.5\zsiw-0.9pt\relax},{\dimexpr\zsih-\zsih\relax});
  \node[anchor=north west, inner sep=0] at (0.5\zsiw+0.9pt,\zsih) {\includegraphics[width=\dimexpr0.5\zsiw-0.9pt\relax,height=\zsih]{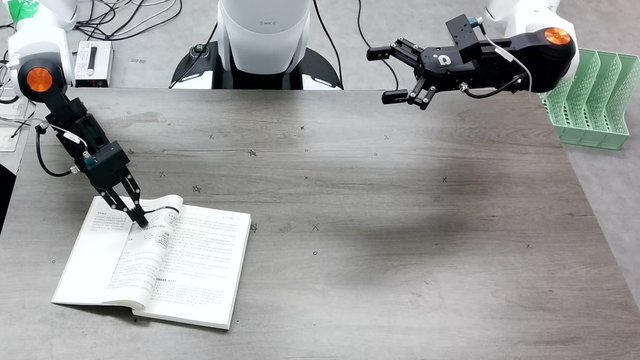}};
  \draw[ReportLine, line width=0.4pt] (0.5\zsiw+0.9pt,\zsih) rectangle ({\dimexpr0.5\zsiw+0.9pt+0.5\zsiw-0.9pt\relax},{\dimexpr\zsih-\zsih\relax});
  \end{tikzpicture}\hfill%
  \begin{tikzpicture}
    \useasboundingbox (0,0) rectangle (\zstw,\zsth);
    \fill[ZsCatH, rounded corners=0.8pt] (0pt,{\zsth-7.2pt}) rectangle (5.4pt,{\zsth-1.8pt});
    \node[anchor=base west, inner sep=0, font=\sffamily\scriptsize\bfseries, text=ReportInk] at (8.2pt,{\zsth-6.8pt}) {Retrieval};
    \node[anchor=north west, inner sep=0, text width=\zstw, align=flush left,
          font=\sffamily\fontsize{5.8}{6.8}\selectfont, text=ReportMuted] at (0pt,{\zsth-10.0pt}) {Take items from containers or covers.};
  \node[anchor=north west, inner sep=0] at (0pt,\zsih) {\includegraphics[width=\dimexpr0.5\zsiw-0.9pt\relax,height=\zsih]{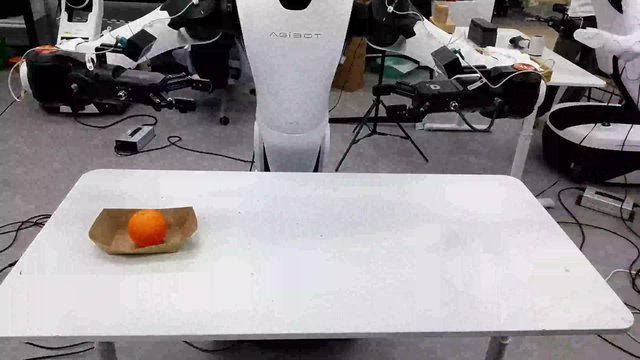}};
  \draw[ReportLine, line width=0.4pt] (0pt,\zsih) rectangle ({\dimexpr0pt+0.5\zsiw-0.9pt\relax},{\dimexpr\zsih-\zsih\relax});
  \node[anchor=north west, inner sep=0] at (0.5\zsiw+0.9pt,\zsih) {\includegraphics[width=\dimexpr0.5\zsiw-0.9pt\relax,height=\zsih]{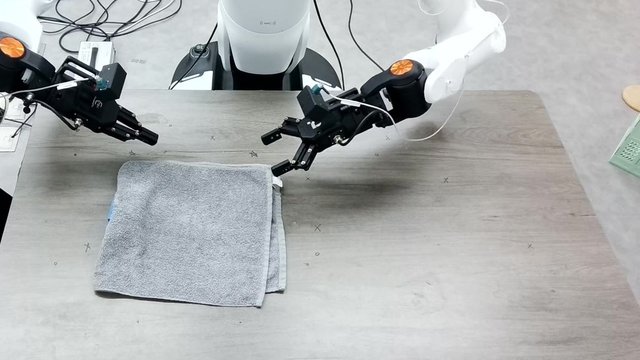}};
  \draw[ReportLine, line width=0.4pt] (0.5\zsiw+0.9pt,\zsih) rectangle ({\dimexpr0.5\zsiw+0.9pt+0.5\zsiw-0.9pt\relax},{\dimexpr\zsih-\zsih\relax});
  \end{tikzpicture}
  \caption{The 100-task zero-shot suite spans 8 manipulation capabilities on G02. Each group names one capability category and the skill tested, paired with uncropped mid-execution frames from 2 tasks at 100K hours.}
  \label{fig:zs-categories}
\end{figure}

\begin{figure}[t]
  \centering
  \includegraphics[width=\linewidth]{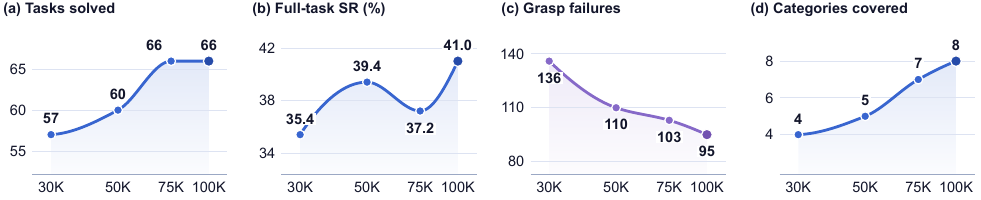}
  \caption{Zero-shot coverage and grasp reliability improve steadily from 30K to 100K pre-training hours. Points show measurements on 100 tasks at four pre-training scales (logarithmic x-axis). (a) tasks solved in at least one of five trials, (b) full-task success rate over 500 trials, (c) grasp failures such as empty grasp and unintended release, (d) capability categories with at least half of their tasks solved.}
  \label{fig:zeroshot-scaling}
\end{figure}

\textbf{Setup.} To test whether these validation gains translate to physical control, we deploy the pre-trained checkpoints directly on an AgiBot G02 with SP-90D parallel grippers across 100 language instructions outside task-specific training (88 single-arm and 12 dual-arm tasks). Each task runs five trials at each of four pre-training scales (30K, 50K, 75K, and 100K hours), totaling 500 trials per checkpoint, and we report full-task success rate (SR). We organize the 100 tasks into eight capability categories of 7 to 21 tasks each (Fig.~\ref{fig:zs-categories}): \emph{instruction grounding}, \emph{object generalization}, \emph{tool use}, \emph{non-rigid objects}, \emph{stable placement}, \emph{insertion}, \emph{articulated objects}, and \emph{retrieval}. Appendix~\ref{app:zs-tasks} lists all tasks, their instructions, and per-scale success rates.

\sidefigure{.59}{
  \includegraphics[width=\linewidth]{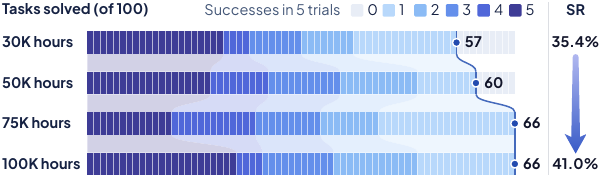}
  \caption{Larger pre-training scale first broadens task coverage and then improves five-for-five reliability. Each row corresponds to 30K, 50K, 75K, or 100K hours and ranks the 100 tasks by successes in five trials (top 66 shown; gray denotes zero); the arrow compares overall success rate across 500 trials.}
  \label{fig:zeroshot-wall}
}{%
\textbf{Zero-shot coverage and grasp reliability improve across every scale step.} From 30K to 100K pre-training hours, every aggregate metric in Fig.~\ref{fig:zeroshot-scaling} moves favorably. Solved tasks grow from 57 to 66 of 100 and overall full-task SR rises from 35.4\% to 41.0\% (Fig.~\ref{fig:zeroshot-scaling}(a, b)). The cleanest monotonic trends appear in low-level reliability and capability breadth: grasp failures fall at every step, from 136 to 95 of 500 trials (Fig.~\ref{fig:zeroshot-scaling}(c)), while covered capability categories grow from 4 to 5, 7, and all 8 (Fig.~\ref{fig:zeroshot-scaling}(d)). Between 30K and 100K hours, 17 previously unsolved tasks reach at least one success, spanning \emph{insertion}, \emph{retrieval}, \emph{tool use}, and \emph{articulated objects}, \eg \emph{placing a pen into a pen holder}, \emph{retrieving an apple from a basket}, \emph{scooping beans with a spoon}, and \emph{pulling open a drawer by its handle}. We present detailed performance for all zero-shot tasks in Appendix~\ref{app:zs-tasks}.

\begin{figure}[t]
  \centering
  \includegraphics[width=\linewidth]{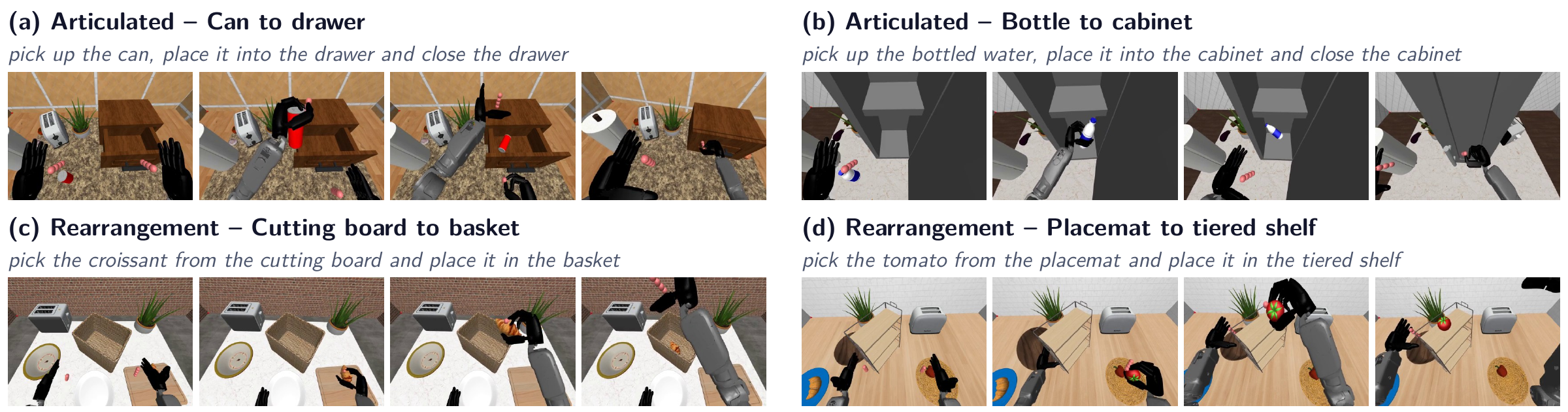}
  \caption{Representative RoboCasa-GR1-Tabletop tasks across the \emph{Articulated} and \emph{Rearrangement} suites. Each panel shows a four-frame rollout and language instruction for receptacle interaction (a--b) and object relocation (c--d).}
  \label{fig:gr1-training-tasks}
\end{figure}

\begin{table}[t]
\centering
\begingroup
\definecolor{GR1TableFill}{HTML}{EDF2FD}
\fontsize{9}{10.8}\selectfont
\setlength{\tabcolsep}{3.0pt}
\renewcommand{\arraystretch}{1.10}
\caption{Post-training success rates (\%) on RoboCasa-GR1-Tabletop. Rows give post-training steps; columns compare VLM and four pre-training scales in hours. Overall averages success across all 24 tasks. \textbf{Bold} marks the best result within each task group and step.}
\label{tab:gr1-scaling-detailed}
\label{tab:gr1-scaling-overall}
\begin{tabular*}{\linewidth}{@{\extracolsep{\fill}}c@{\hspace{6pt}}cccc>{\columncolor{GR1TableFill}}c@{\hspace{10pt}}cccc>{\columncolor{GR1TableFill}}c@{\hspace{10pt}}cccc>{\columncolor{GR1TableFill}}c@{}}
\ReportTopRule
\textbf{Steps} & \multicolumn{5}{c}{\textbf{Articulated}} & \multicolumn{5}{c}{\textbf{Rearrangement}} & \multicolumn{5}{c}{\textbf{Overall}} \\
\cmidrule(lr){2-6}\cmidrule(lr){7-11}\cmidrule(lr){12-16}
 & VLM & 30K & 50K & 75K & 100K & VLM & 30K & 50K & 75K & 100K & VLM & 30K & 50K & 75K & 100K \\
\ReportMidRule
10K & 54.00 & \textbf{56.67} & 51.00 & 40.33 & 49.00 & 62.78 & 64.89 & 65.33 & 71.78 & \textbf{74.00} & 60.58 & 62.83 & 61.75 & 63.92 & \textbf{67.75} \\
20K & 62.00 & 71.67 & 66.00 & 66.67 & \textbf{72.33} & 74.44 & 80.78 & 78.89 & 79.67 & \textbf{85.78} & 71.33 & 78.50 & 75.67 & 76.42 & \textbf{82.42} \\
30K & 67.67 & 70.67 & 69.33 & \textbf{72.67} & 69.67 & 80.11 & 84.33 & \textbf{86.33} & 83.89 & 83.67 & 77.00 & 80.92 & \textbf{82.08} & 81.08 & 80.17 \\
40K & 72.00 & 74.00 & 76.00 & 77.00 & \textbf{78.67} & 85.33 & 86.00 & 85.56 & \textbf{88.11} & \textbf{88.11} & 82.00 & 83.00 & 83.17 & 85.33 & \textbf{85.75} \\
50K & 72.67 & \textbf{80.00} & 79.33 & 79.33 & 78.67 & 86.56 & 86.11 & 87.11 & 88.44 & \textbf{89.89} & 83.08 & 84.58 & 85.17 & 86.17 & \textbf{87.08} \\
\bottomrule
\end{tabular*}
\endgroup
\end{table}

\textbf{Additional data first broadens task coverage and then sharpens trial-to-trial reliability.} Task-level outcomes reveal two complementary stages of scaling (Fig.~\ref{fig:zeroshot-wall}). From 30K to 75K hours, the primary gain is breadth, as the number of tasks solved at least once climbs from 57 to 66. From 75K to 100K hours, task coverage holds at 66 while trial-to-trial consistency rises sharply: tasks solved in all five trials increase from 13 to 23, with articulated and retrieval tasks such as \emph{covering a trash can with its lid} reaching 100\% (up from 20\% at 30K hours).
}

We next test whether these scaling gains persist after task-specific post-training (\S~\ref{sec:scaling-finetuning}).

\subsection{Post-training Performance}
\label{sec:scaling-finetuning}

We investigate how embodied pre-training benefits downstream tasks and whether increasing the pre-training data scale yields further gains. To this end, we use RoboCasa-GR1-Tabletop~\cite{grootn1_2025} for a controlled evaluation. This benchmark comprises 24 dexterous manipulation tasks on the GR-1 humanoid: six \emph{Articulated} tasks and 18 \emph{Rearrangement} tasks. As illustrated in Fig.~\ref{fig:gr1-training-tasks}, the two suites test receptacle interaction and object relocation, respectively.

\begin{figure}[!htbp]
  \centering
  \includegraphics[width=\linewidth]{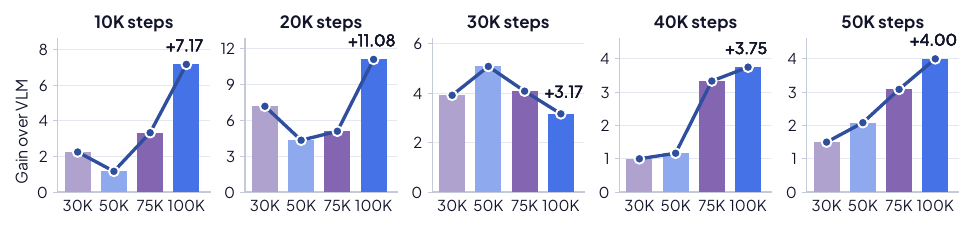}
  \caption{Overall RoboCasa-GR1-Tabletop success gains over VLM become monotonic with pre-training scale as post-training converges. Horizontal ticks indicate pre-training hours; vertical axes show success rate gains (\%) relative to VLM at the same post-training step.}
  \label{fig:gr1-posttrain-scaling}
\end{figure}

We utilize the original backbone with a new action head, \ie, without embodied pre-training as the baseline, which we denote as \textbf{VLM}. For comparison, we post-train four EgoCraft checkpoints corresponding to 30K, 50K, 75K, and 100K hours of pre-training data. All five models are post-trained on the same 24,000 demonstrations using action supervision only. We evaluate every 10K updates from 10K to 50K, using 50 episodes per task and totaling 1,200 per checkpoint. Tab.~\ref{tab:gr1-scaling-detailed} reports absolute success rates, while Fig.~\ref{fig:gr1-posttrain-scaling} shows the overall gains over VLM after the same number of post-training updates. The details the benchmark interfaces and training settings are introduced in Appendix~\ref{app:robocasa-gr1}.

\Needspace{4\baselineskip}
\textbf{Pre-training accelerates downstream convergence.}
We observe faster downstream convergence for all pre-trained models, which consistently outperform the VLM baseline at the same post-training steps, as shown in Tab.~\ref{tab:gr1-scaling-detailed}. For instance, the checkpoint pre-trained on 100K hours of data achieves 82.42\% overall success after 20K updates, compared with 71.33\% for VLM. VLM requires 40K updates to reach a comparable SR of 82.00\%, twice as many updates. The largest pre-training scale also yields the strongest early performance. At 10K and 20K post-training updates, this checkpoint reaches 67.75\% and 82.42\% overall success, respectively, compared with 62.83\% and 78.50\% for the checkpoint pre-trained on 30K hours of data.

\textbf{Increasing pre-training scale improves downstream success.}
Early in post-training, overall success does not increase consistently with pre-training scale. However, as post-training progresses toward convergence, a monotonic scaling trend emerges at both 40K and 50K updates, as shown in Fig.~\ref{fig:gr1-posttrain-scaling}. Specifically, at 50K updates, success rises from 84.58\% to 85.17\%, 86.17\%, and 87.08\% for checkpoints pre-trained on 30K, 50K, 75K, and 100K hours of data, respectively. Pre-training on 100K rather than 30K hours of data therefore improves success by 2.50\% under the same downstream training. These results suggest that larger-scale pre-training yields further, albeit modest, performance gains as post-training stabilizes.

\FloatBarrier

\section{Real-World Post-training Evaluation}
\label{sec:posttrain-eval}

Having shown that pre-training scale broadens zero-shot manipulation and accelerates downstream convergence in simulation, we next evaluate how well the EgoCraft checkpoint pre-trained on 100K hours of data transfers under task-specific post-training across 14 real-world tasks on G02, as shown in Fig.~\ref{fig:posttrain-map}.

\sidefigure{.56}{
  \includegraphics[width=\linewidth,trim=6bp 6bp 6bp 8bp,clip]{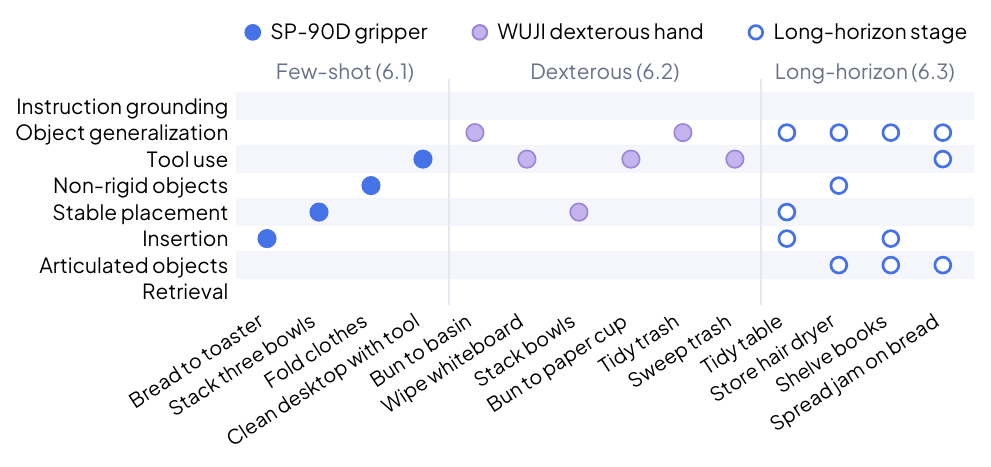}
  \caption{The 14 post-training tasks cover six of the eight capability categories across three evaluation regimes. Filled dots mark each few-shot or dexterous task's primary capability; open dots mark capabilities exercised across long-horizon stages.}
  \label{fig:posttrain-map}
}{%
The suite covers three regimes: few-shot adaptation on four SP-90D gripper tasks using 25 to 100 demonstrations (\S~\ref{sec:cap-fewshot}), dexterous manipulation on six tasks using 20-DoF WUJI Gen~1 and Gen~2 hands (\S~\ref{sec:cap-wuji}), and four long-horizon tasks that each chain three capabilities under one instruction, two of them in OOD scenes (\S~\ref{sec:cap-longhorizon}). Five dexterous tasks use WUJI Gen~1, while \emph{sweep trash} uses WUJI Gen~2. Complementary public simulation comparisons on RoboCasa-GR1-Tabletop and RoboCasa365 are reported in Appendix~\ref{app:public-simulation}.
}

We evaluate performance using full-task success rate (SR) and, where applicable, the \emph{task progress score} (\%), which captures progress through a task's required substeps. The success criteria and progress-scoring guidelines for each task are provided in Appendix~\ref{app:score-gradient}.

We summarize the evaluation settings and trial counts in Tab.~\ref{tab:eval-settings}. Within every comparison, all models share identical language instructions, test cases, initial robot poses, and total post-training step budgets.

\begin{table}[!htbp]
  \centering
  \caption{Post-training evaluations cover 14 real-world tasks across three regimes under matched step budgets. Trial counts are per model and task. Few-shot and dexterous tasks use five test cases each; long-horizon tasks use two. Each case is tested five times.}
  \label{tab:eval-settings}
  \setlength{\tabcolsep}{4pt}
  \begin{tabularx}{\linewidth}{@{}l c >{\raggedright\arraybackslash}X c c c@{}}
    \ReportTopRule
    \tablehead{Setting} & \tablehead{Sec.} & \tablehead{Embodiment} & \tablehead{Tasks} & \tablehead{Task-specific demonstrations} & \tablehead{Trials / task} \\
    \ReportMidRule
    Few-shot     & \S~\ref{sec:cap-fewshot}      & G02, SP-90D gripper            & 4     & 25 / 50 / 75 / 100 & 25 \\
    Dexterous    & \S~\ref{sec:cap-wuji}         & G02, WUJI Gen~1 / Gen~2 & 5 / 1 & $>$100             & 25 \\
    Long-horizon & \S~\ref{sec:cap-longhorizon}  & G02, SP-90D gripper            & 4     & $>$100             & 10 \\
    \bottomrule
  \end{tabularx}
\end{table}

\subsection{Few-Shot Adaptation}
\label{sec:cap-fewshot}

A central promise of egocentric pre-training is reducing the number of robot demonstrations needed to master a new task. We test whether EgoCraft adapts more sample-efficiently than strong baselines across distinct physical regimes, and find that 50 demonstrations already suffice to surpass baselines trained on 100.

\begin{figure}[t]
  \centering
  \input{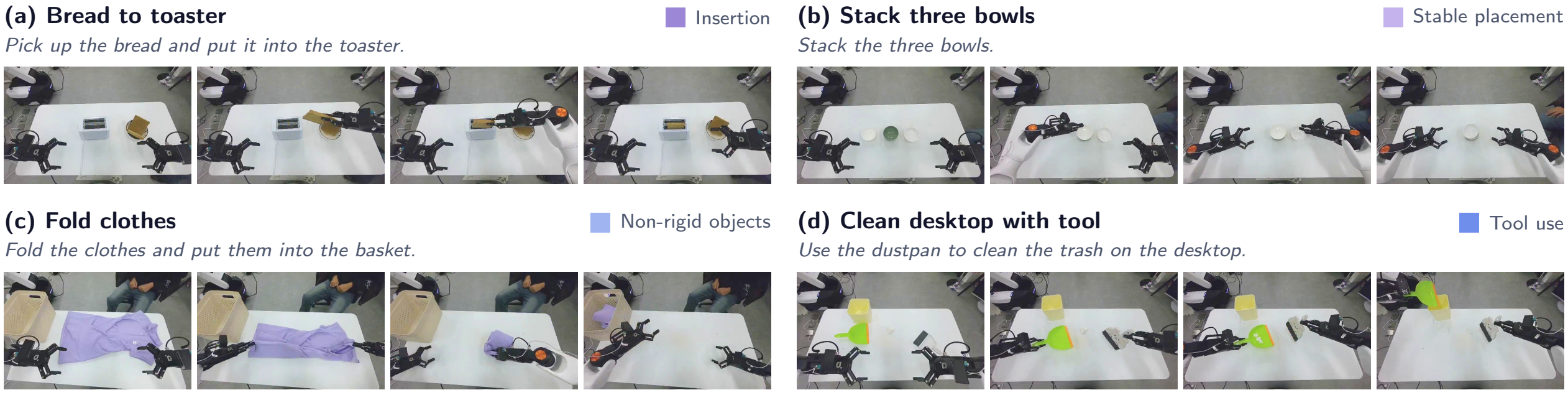}
  \vspace{-4mm}
  \caption{Representative test rollouts across the four few-shot adaptation tasks. Each row shows the initial tabletop state followed by three execution frames on G02 with SP-90D grippers.}
  \label{fig:fewshot-rollouts}
\end{figure}

\begin{figure}[t]
  \centering
  \includegraphics[width=\linewidth]{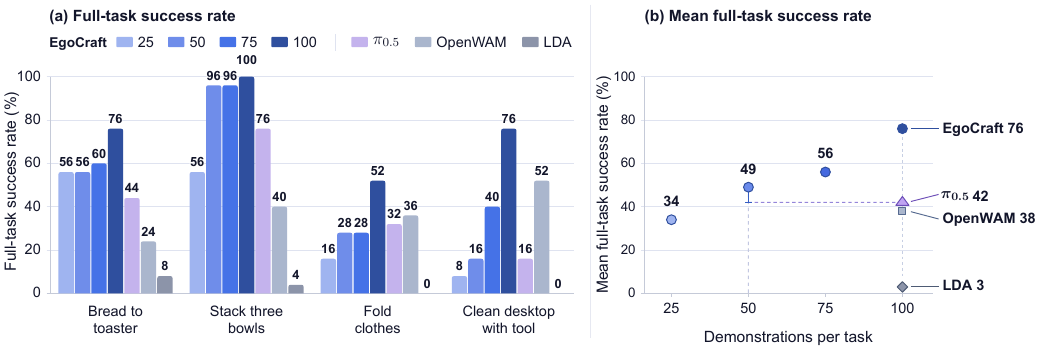}
  \vspace{-4mm}
  \caption{EgoCraft matches 100-demonstration baselines with 50 demonstrations and leads by +34\% at 100 demonstrations. (a) Full-task success rate over 25 trials per task under a fixed step budget. (b) Mean full-task success rate across the four tasks as demonstration count increases from 25 to 100.}
  \label{fig:fewshot}
\end{figure}

\textbf{Setup.} We benchmark EgoCraft against $\pi_{0.5}$~\cite{pi05_2025}, OpenWAM~\cite{wang2026openwam}, and the Latent Dynamics Action model (LDA-1B, denoted LDA)~\cite{lda1b_2026} on four G02 SP-90D gripper tasks. Fig.~\ref{fig:fewshot-rollouts} shows these tasks: \emph{bread to toaster} (narrow-slot insertion), \emph{stack three bowls} (bimanual alignment), \emph{fold clothes into the basket} (deformable manipulation), and \emph{clean the desktop with a tool} (multi-stage tool use). EgoCraft is post-trained on nested subsets of 25, 50, 75, and 100 demonstrations per task, whereas all baselines use the full 100 demonstrations; every model trains for the same fixed step budget and runs 25 trials per task.

\textbf{EgoCraft matches 100-demonstration baselines with half the demonstrations.} As shown in Fig.~\ref{fig:fewshot}(b), mean full-task SR improves monotonically with demonstration count, more than doubling from 34\% at 25 demonstrations to 76\% at 100 without saturating. At 50 demonstrations, EgoCraft reaches 49\% mean SR, already exceeding every 100-demonstration baseline ($\pi_{0.5}$ at 42\%, OpenWAM at 38\%, and LDA at 3\%). At matched 100 demonstrations, the margin widens to +34\% over $\pi_{0.5}$ and +38\% over OpenWAM, whereas LDA rarely completes any task.

\textbf{Gains hold across physical regimes where baselines split.} As shown in Fig.~\ref{fig:fewshot}(a), adaptation speed depends on the physical bottleneck of each task. Kinematics-dominated \emph{stack three bowls} nearly saturates by 50 demonstrations (96\%, reaching 100\% at 100), whereas tasks requiring tight-clearance insertion (\emph{bread to toaster}), multi-stage tool use (\emph{clean desktop with tool}), or deformable-cloth handling (\emph{fold clothes}) continue to benefit up to 100 demonstrations. The two stronger pre-trained baselines display opposing strengths: $\pi_{0.5}$ transfers well to rigid bowl stacking (76\%) yet drops to 16\% on tool-based cleaning, whereas OpenWAM reaches 52\% on cleaning yet trails on bread insertion and bowl stacking. EgoCraft is the only policy that maintains strong performance across all four regimes.

\subsection{Dexterous Manipulation}
\label{sec:cap-wuji}

\begin{figure}[t]
  \centering
  \input{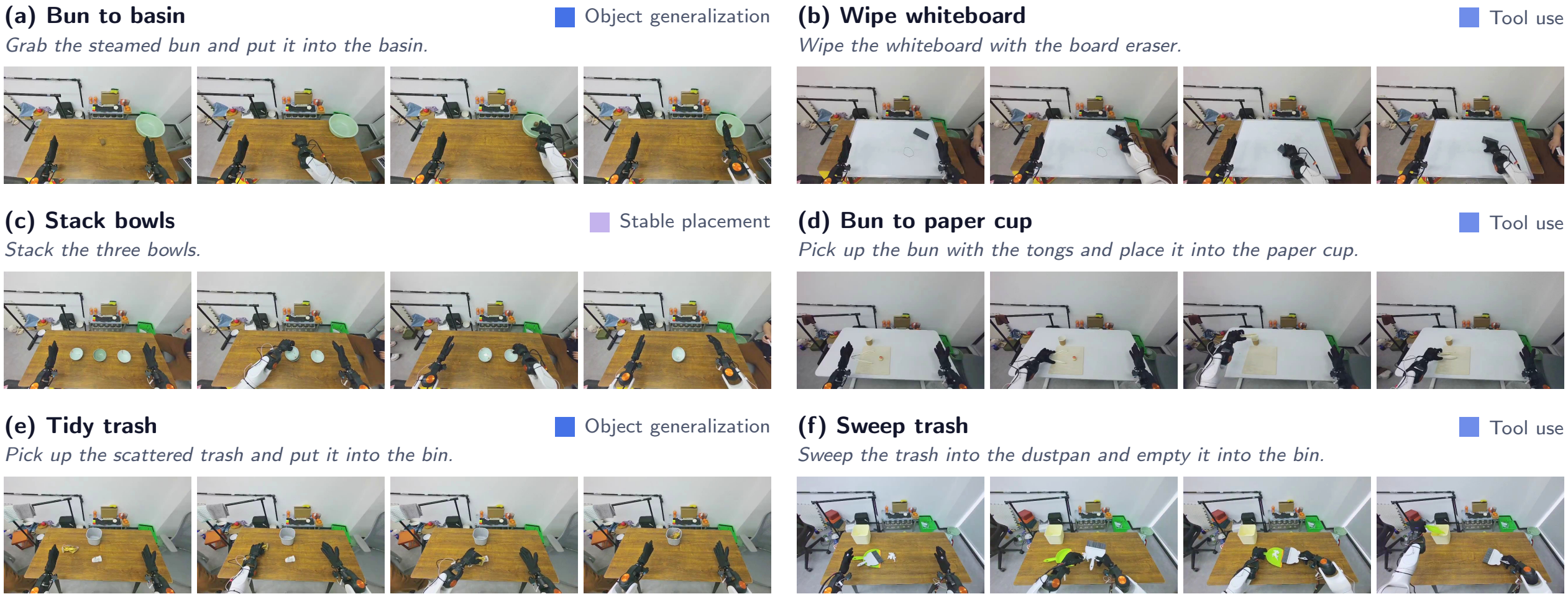}
  \vspace{-4mm}
  \caption{Representative test rollouts across the six 20-DoF dexterous manipulation tasks. Each row shows the initial scene and three execution frames using WUJI Gen~1 or Gen~2 dexterous hands on G02.}
  \label{fig:wuji-rollouts}
\end{figure}

Egocentric human videos naturally capture tool use and bimanual coordination, yet human hands and 20-DoF robotic hands differ substantially in actuation. We test whether pre-training on egocentric wrist motion and robot trajectories transfers to dexterous control after post-training, and find that EgoCraft outperforms $\pi_{0.5}$ on every task, with the widest gap in tool manipulation.

\textbf{Setup.} We evaluate six tasks spanning \emph{object generalization}, \emph{stable placement}, and \emph{tool use}, as shown in Fig.~\ref{fig:wuji-rollouts}, using WUJI Gen~2 dexterous hands for \emph{sweep trash} and WUJI Gen~1 dexterous hands for the other five tasks. EgoCraft and $\pi_{0.5}$~\cite{pi05_2025} are post-trained for the same number of steps and evaluated over 25 trials per task (150 trials total), reporting both full-task SR and task progress score.

\sidefigure{.60}{
  \resizebox{\linewidth}{!}{
\begingroup
\ifPDFTeX\renewcommand{\sfdefault}{reporttoc}\fi
\begin{tikzpicture}[x=1pt,y=1pt]
  \definecolor{DBlue}{HTML}{4C70DC}
  \definecolor{DBlueLight}{HTML}{B0C4F4}
  \definecolor{DPurple}{HTML}{B8ACE4}
  \definecolor{DPurpleLight}{HTML}{E0D8F4}
  \definecolor{DGrid}{HTML}{E6E8F0}
  \definecolor{DSpine}{HTML}{C5CAD8}
  \definecolor{DBand}{HTML}{F4F5FB}

  \tikzset{every node/.style={inner sep=0pt,outer sep=0pt,text=ReportInk,font=\sffamily}}
  \path[use as bounding box] (0,0) rectangle (462,194);
  \fill[white] (0,0) rectangle (462,194);
  \begin{scope}[xshift=14pt]
  \newcommand{\plotL}{46}
  \newcommand{\plotR}{436}
  \newcommand{\plotB}{40}
  \newcommand{\plotS}{1.28}
  \fill[DBand] (362,\plotB) rectangle (\plotR,{40+100*\plotS});
  \foreach \v in {0,20,...,100}{
    \draw[DGrid,line width=0.7pt] (\plotL,{40+\plotS*\v}) -- (\plotR,{40+\plotS*\v});
    \node[anchor=east,font=\sffamily\fontsize{11.5}{13}\selectfont] at (42,{40+\plotS*\v}) {\v};
  }
  \draw[DSpine,line width=0.7pt] (\plotL,{40+100*\plotS}) -- (\plotL,\plotB) -- (\plotR,\plotB);
  \node[rotate=90,anchor=center,font=\sffamily\fontsize{11.2}{13}\selectfont] at (12,{40+50*\plotS}) {Full-task SR / task progress score (\%)};

  \newcommand{\droundedbar}[3]{%
    \pgfmathsetmacro{\dCornerR}{min(3.0,(#2-\plotB)/2)}%
    \fill[#3] (#1,\plotB)
      -- ({#1+18},\plotB)
      -- ({#1+18},{#2-\dCornerR})
      arc[start angle=0,end angle=90,radius=\dCornerR pt]
      -- ({#1+\dCornerR},#2)
      arc[start angle=90,end angle=180,radius=\dCornerR pt]
      -- cycle;
  }
  \newcommand{\dbar}[5]{%
    \pgfmathsetmacro{\topY}{40+\plotS*#3}%
    \pgfmathsetmacro{\midY}{40+\plotS*#2/2}%
    \droundedbar{#1}{\topY}{#5}%
    \ifdim#2pt>0pt
      \droundedbar{#1}{40+\plotS*#2}{#4}%
    \fi
    \ifdim#2pt=#3pt
      \ifdim#2pt<14pt
        \node[anchor=south,text=ReportInk,font=\sffamily\bfseries\fontsize{8.6}{10}\selectfont] at (#1+9,\topY+1.4) {#2};
      \else
        \node[anchor=north,text=white,font=\sffamily\bfseries\fontsize{8.6}{10}\selectfont] at (#1+9,\topY-2.4) {#2};
      \fi
    \else
      \ifdim#2pt>0pt
        \node[anchor=center,text=white,font=\sffamily\bfseries\fontsize{8.6}{10}\selectfont] at (#1+9,\midY) {#2};
      \else
        \node[anchor=base,text=white,font=\sffamily\bfseries\fontsize{8.6}{10}\selectfont] at (#1+9,42) {0};
      \fi
      \node[anchor=south,text=ReportInk,font=\sffamily\bfseries\fontsize{8.6}{10}\selectfont] at (#1+9,\topY+1.4) {#3};
    \fi
  }
  \foreach \x/\sr/\sc/\dark/\light in {
    52/88/88/DBlue/DBlueLight,72/40/40/DPurple/DPurpleLight,
    106/80/90/DBlue/DBlueLight,126/8/16/DPurple/DPurpleLight,
    160/84/84/DBlue/DBlueLight,180/72/74/DPurple/DPurpleLight,
    214/60/72/DBlue/DBlueLight,234/0/38/DPurple/DPurpleLight,
    268/68/72/DBlue/DBlueLight,288/60/62/DPurple/DPurpleLight,
    322/48/50/DBlue/DBlueLight,342/8/8/DPurple/DPurpleLight,
    376/71.3/76.0/DBlue/DBlueLight,396/31.3/39.7/DPurple/DPurpleLight}{
    \dbar{\x}{\sr}{\sc}{\dark}{\light}
  }
  \foreach \x/\task in {71/{Bun to\\basin},125/{Wipe\\whiteboard},179/{Stack\\bowls},233/{Bun to\\paper cup},287/{Tidy\\trash},341/{Sweep\\trash},395/{\bfseries Overall}}{
    \node[anchor=north,align=center,font=\sffamily\fontsize{11}{12.6}\selectfont] at (\x,36) {\task};
  }
  \end{scope}
  \node[anchor=center,font=\sffamily\fontsize{11}{12.6}\selectfont] at (255,182) {%
    \raisebox{0.4pt}{\color{DBlue}\rule{8.5pt}{8.5pt}}\hspace{3pt}EgoCraft\hspace{10pt}%
    \raisebox{0.4pt}{\color{DPurple}\rule{8.5pt}{8.5pt}}\hspace{3pt}\raisebox{2.96851pt}[0pt][0pt]{\scalebox{1.156123}{$\pi_{0.5}$}}\hspace{10pt}%
    \raisebox{0.4pt}{\color{DBlueLight}\rule{4.25pt}{8.5pt}\color{DPurpleLight}\rule{4.25pt}{8.5pt}}\hspace{3pt}Task progress score (full height)};
\end{tikzpicture}
\endgroup
}
  \caption{EgoCraft outperforms $\pi_{0.5}$ on all six dexterous tasks, more than doubling overall full-task success (71.3\% versus 31.3\%). We use WUJI Gen~2 dexterous hands for \emph{sweep trash} and WUJI Gen~1 dexterous hands for the other five tasks (25 trials per task under matched step budgets). Dark segments show the full-task success rate and full bars show task progress score.}
  \label{fig:wuji-results}
}{%
\textbf{EgoCraft leads on all six dexterous tasks, driven largely by tool manipulation.} Under matched post-training steps, EgoCraft reaches 71.3\% overall full-task SR and 76.0\% task progress score, compared with $\pi_{0.5}$ at 31.3\% SR and 39.7\% task progress score, as shown in Fig.~\ref{fig:wuji-results}. Of EgoCraft's 60 additional full successes, 43 come from the three tool-use tasks (\emph{wipe whiteboard}, \emph{bun to paper cup}, and \emph{sweep trash}).
}

\textbf{The advantage emerges after the initial grasp, during handover and tool execution.} Per-stage outcomes show that both policies acquire the tool at similar rates, then diverge during downstream coordination. On \emph{sweep trash}, EgoCraft and $\pi_{0.5}$ grasp the broom in nearly identical trial counts (23 versus 22), yet 87\% of EgoCraft's grasps convert into a successful bimanual handover (20/23) compared with 41\% for $\pi_{0.5}$ (9/22). On \emph{bun to paper cup}, $\pi_{0.5}$ grasps the tongs in 19 trials but never lifts the bun into the cup, whereas EgoCraft completes the full placement in 15 trials.

\subsection{Long-Horizon Manipulation}
\label{sec:cap-longhorizon}

In multi-stage tasks, small execution errors compound and leave objects in poses absent from demonstrations. Because EgoCraft pre-trains on future visual outcomes of hand--object interactions, we test whether it chains skills more reliably over 8- to 9-stage horizons and in unseen scenes; it triples the overall task progress score and raises full-task success sixfold over $\pi_{0.5}$.

\begin{figure}[!htbp]
  \centering
  \input{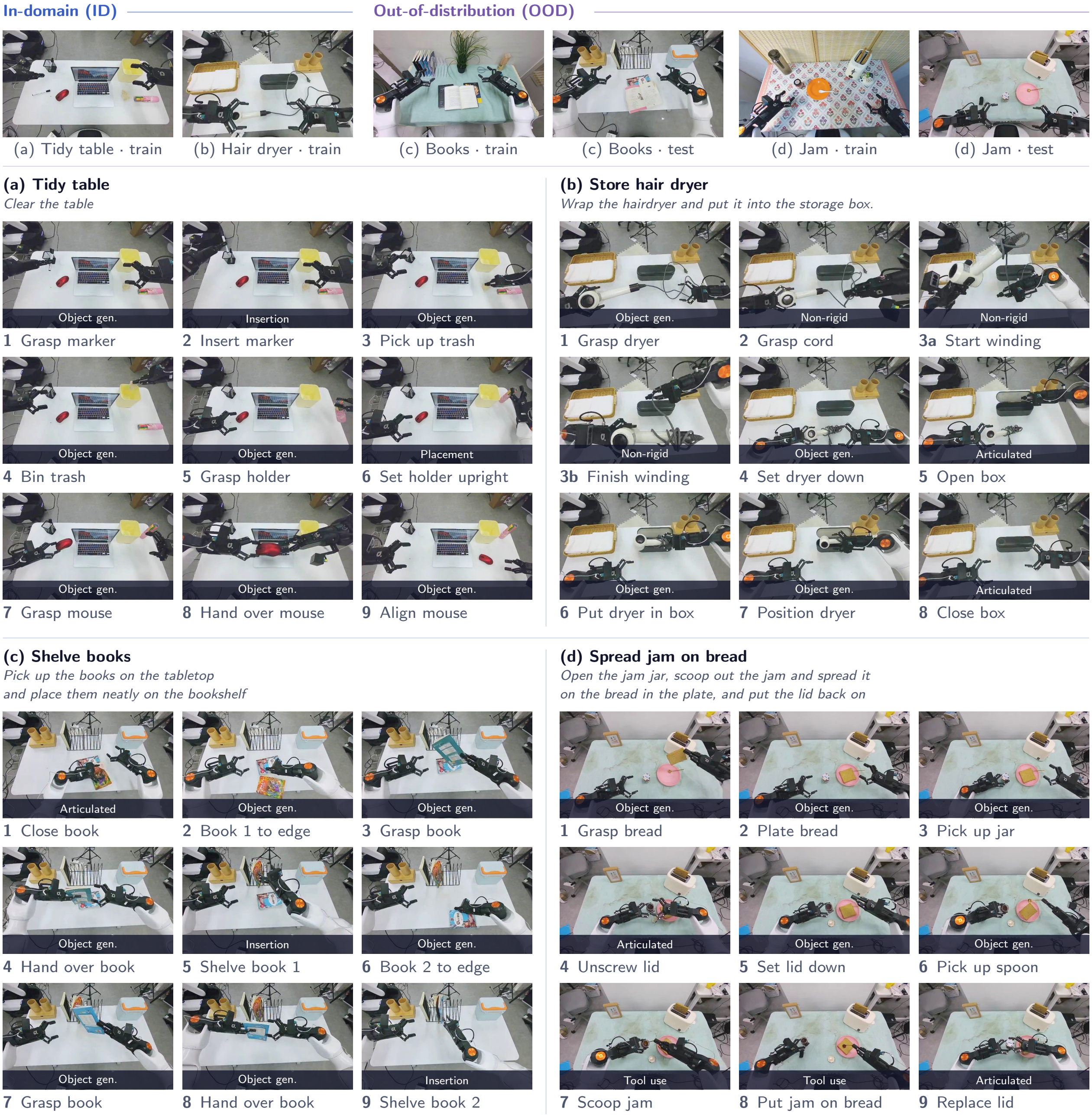}
  \caption{Scored stages across the four 8- to 9-stage long-horizon tasks. Grids show chronological test frames on G02 with SP-90D grippers for two in-distribution and two OOD tasks; each frame is labeled with its capability type.}
  \label{fig:longhorizon-rollouts}
\end{figure}

\textbf{Setup.} On G02 with SP-90D grippers, we evaluate four single-instruction tasks spanning 8 or 9 scored stages each. Fig.~\ref{fig:longhorizon-rollouts} shows these tasks: \emph{tidy table} and \emph{store hair dryer} in training scenes, plus \emph{shelve books} and \emph{spread jam on bread} in OOD scenes. Each policy trains for the same step budget and runs five trials on each of two test cases per task (10 trials per task).

\begin{figure}[!htbp]
  \centering
  \includegraphics[width=0.95\linewidth]{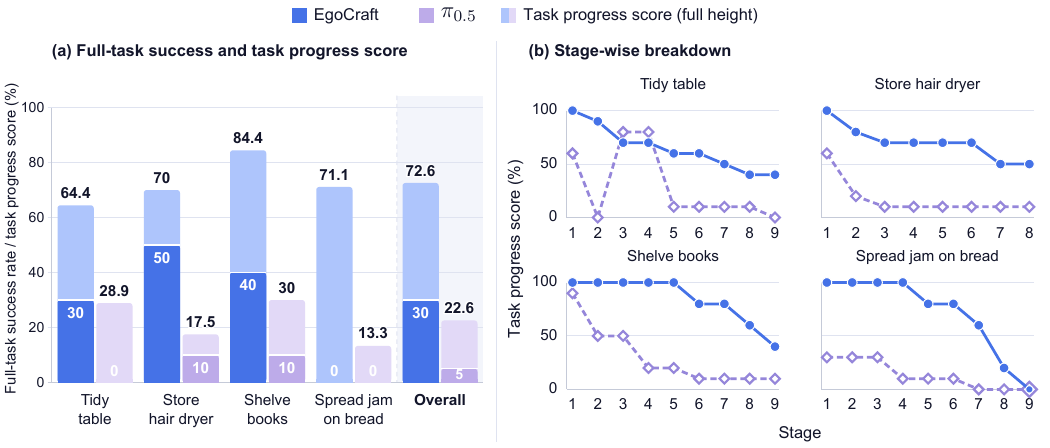}
  \caption{EgoCraft triples the task progress score (72.6\% versus 22.6\%) and increases full-task success sixfold over $\pi_{0.5}$ across four long-horizon tasks. (a) Dark bars show full-task success rate over 10 trials per task; full bars show the task progress score (\%), with Overall pooling all 35 stages across trials. (b) Stage-wise breakdown of the task progress score; stage indices follow Fig.~\ref{fig:longhorizon-rollouts}.}
  \label{fig:longhorizon-stages}
\end{figure}

\textbf{EgoCraft triples the task progress score and raises full-task success sixfold over $\pi_{0.5}$.} Under matched post-training steps, EgoCraft achieves a higher task progress score on all four tasks and higher full-task SR on three. The overall task progress score reaches 72.6\% versus 22.6\% for $\pi_{0.5}$, while full-task SR rises from 5\% (2/40) to 30\% (12/40), as shown in Fig.~\ref{fig:longhorizon-stages}(a). Counting consecutive stages completed before the first failure, EgoCraft sustains 6.1 consecutive stages on average versus 1.5 for $\pi_{0.5}$.

\Needspace{5\baselineskip}
\textbf{Longer stage continuity holds in every test case, even on failed trials.} EgoCraft completes more consecutive stages than $\pi_{0.5}$ in all eight test cases and achieves at least one full-task success in six cases versus two for $\pi_{0.5}$. Even when restricting the comparison to unsuccessful trials, EgoCraft still progresses further before its first failure in every test case.

\textbf{Skill chaining persists in out-of-distribution scenes, though fine terminal stages remain a boundary.} As shown in Fig.~\ref{fig:longhorizon-stages}(b), across the 20 OOD trials, EgoCraft completes all stages four times compared with once for $\pi_{0.5}$. On \emph{shelve books}, EgoCraft shelves the first book in all 10 trials and both books in four, whereas $\pi_{0.5}$ shelves the first book only twice. On \emph{spread jam on bread}, EgoCraft reliably completes the first four stages through opening the jar in every trial (10/10 versus 1/10 for $\pi_{0.5}$), scoops jam in six trials, and spreads it onto the bread in two, though neither policy finishes replacing the lid on the jar.

\FloatBarrier
\section{Ablations}
\label{sec:ablations}

\S~\ref{sec:capabilities} and \S~\ref{sec:posttrain-eval} evaluate the complete EgoCraft recipe. To isolate which design choices drive those gains, we next run six controlled ablations testing hand representation granularity (\S~\ref{sec:ablation-q3}), future visual prediction (\S~\ref{sec:ablation-q1}), embodied VQA co-training (\S~\ref{sec:ablation-q2}), retargeting-based action grading (\S~\ref{sec:ablation-q4}), human--robot pre-training schedule (\S~\ref{sec:ablation-q5}), and ego-mixed post-training (\S~\ref{sec:ablation-posttrain}).

\begin{figure}[!htbp]
  \centering
  \input{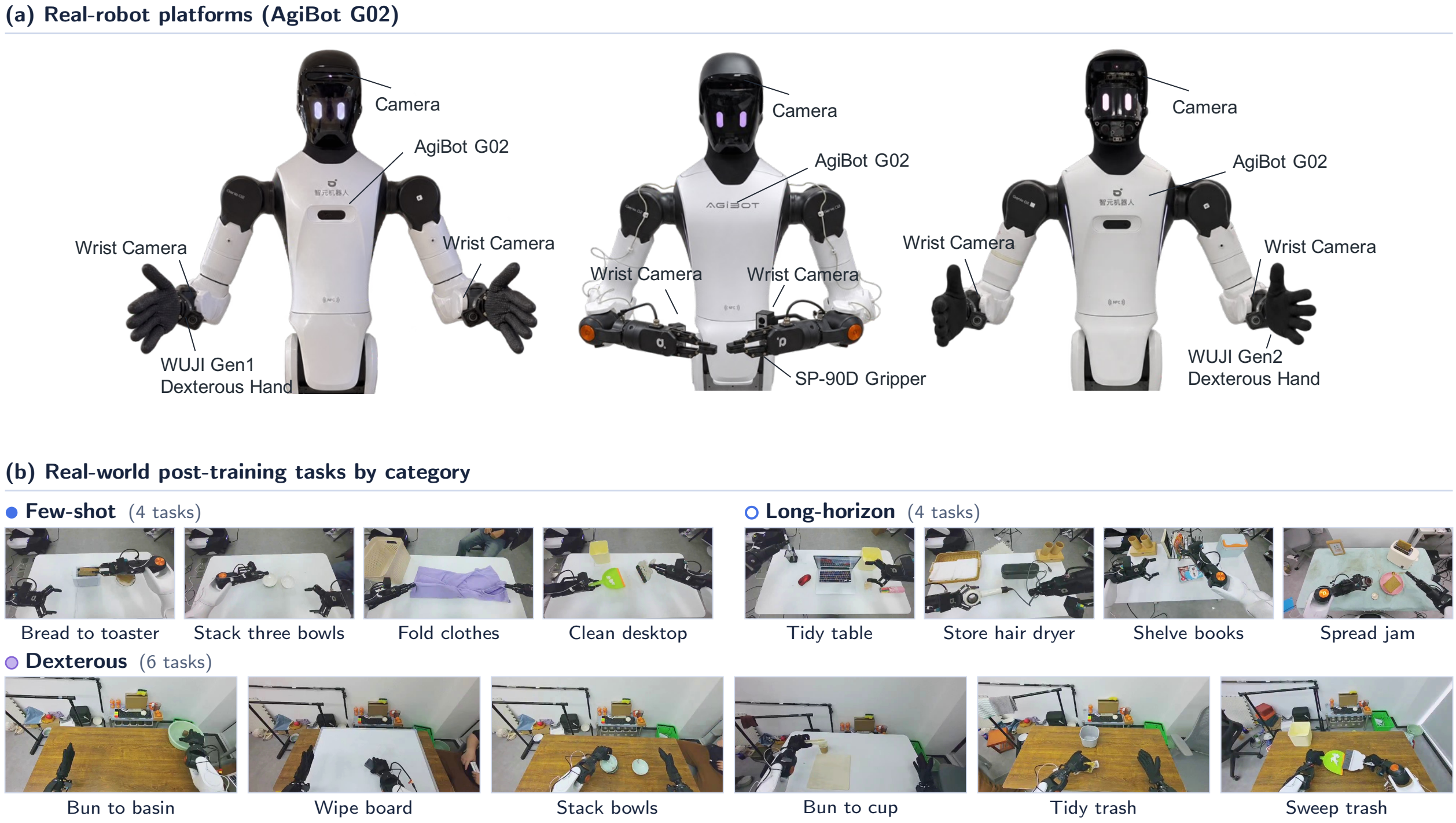}
  \vspace{-4mm}
  \caption{Real-world evaluations share one G02 platform across three end-effector configurations and 14 tabletop tasks. (a) AgiBot G02 equipped with 20-DoF WUJI Gen~1 dexterous hands (left), SP-90D parallel grippers (center), and 20-DoF WUJI Gen~2 dexterous hands (right). (b) Representative tabletop scenes for few-shot adaptation (4 SP-90D tasks), long-horizon execution (4 SP-90D tasks), and dexterous manipulation (5 WUJI Gen~1 tasks and 1 Gen~2 task).}
  \label{fig:ablation-setup}
\end{figure}

\textbf{Shared hardware and protocol.}
All real-world evaluations in \S~\ref{sec:capabilities}--\S~\ref{sec:ablations} run on one AgiBot G02 humanoid platform. As shown in Fig.~\ref{fig:ablation-setup}(a), the platform uses three end-effector configurations: bimanual SP-90D parallel grippers, 20-DoF WUJI Gen~1 dexterous hands, and 20-DoF WUJI Gen~2 dexterous hands, sharing the same head RGB camera, torso kinematics, and dual-arm control interface. Fig.~\ref{fig:ablation-setup}(b) summarizes the 14 real-world tasks across the few-shot, dexterous, and long-horizon suites; real-world ablations use these hardware configurations, with tasks and trial counts specified in each subsection. The task-specific success criteria and progress scoring are illustrated in Appendix~\ref{app:score-gradient}.

\begin{figure}[t]
  \centering
  \captionsetup{font=footnotesize,skip=3pt}
  \resizebox{\linewidth}{!}{\input{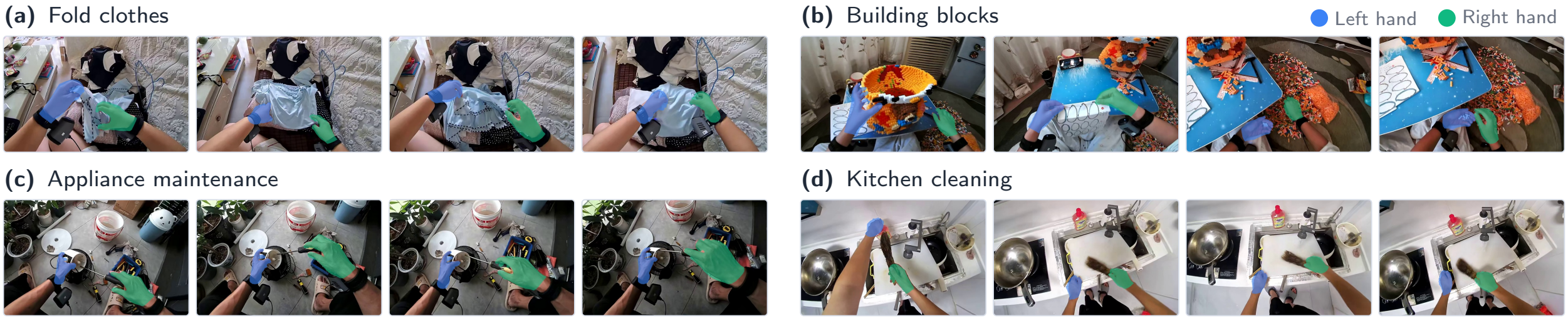}}
  \caption{Per-frame MANO hand meshes projected onto egocentric RGB trajectories. Four representative episodes across diverse tasks (\emph{Fold clothes}, \emph{Building blocks}, \emph{Appliance maintenance}, and \emph{Kitchen cleaning}), each shown at four timesteps. The fitted MANO surface (blue: left hand; green: right hand) follows the articulated hand along each trajectory.}
  \label{fig:mano-hand-examples}
\end{figure}

\subsection{Can a Hand Representation Improve Dexterous Manipulation?}
\label{sec:ablation-q3}

In EgoCraft, action supervision from egocentric data uses only the wrist poses of both hands. Many dexterous skills, however, require coordinated motion of the wrist and the fingers. When grasping objects of different shapes, for example, similar wrist trajectories can still call for very different hand postures. Because egocentric video records rich hand motion, a natural question is whether adding a human-hand representation during pre-training helps the robot learn more complex dexterous skills.

To answer this, we recover hand pose throughout each human manipulation with a per-frame MANO hand model~\cite{egovla_2025}, as shown in Fig.~\ref{fig:mano-hand-examples}. We then compare two pre-training recipes that share the same configuration and visual-prediction target: one that supervises wrist poses alone, and one that additionally supervises a representation of hand-joint motion. Both checkpoints are then post-trained for the same number of steps on four manipulation tasks on G02 with 20-DoF WUJI Gen~1 dexterous hands, and each task is evaluated over 25 trials.

\FloatBarrier
\sidefigure{.53}{
  \includegraphics[width=\linewidth]{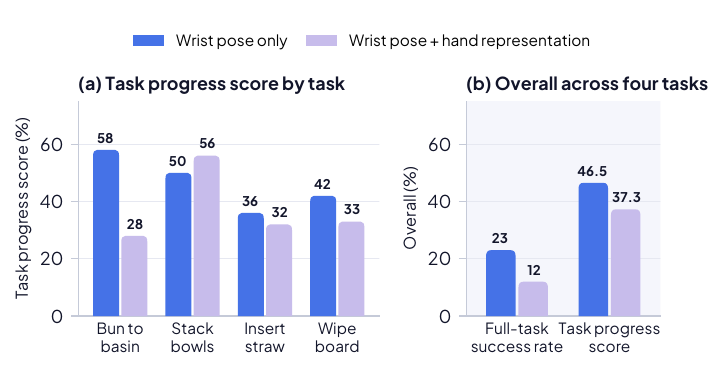}
  \caption{Wrist-only supervision outperforms finer hand supervision on 20-DoF dexterous tasks. Evaluations over 25 trials per task on G02 with WUJI Gen~1 dexterous hands: (a) task progress score by task and (b) overall full-task success rate and task progress score.}
  \label{fig:ablation-hand}
}{%
\textbf{A finer human-hand representation does not improve downstream dexterous manipulation.}
Contrary to our expectation, as shown in Fig.~\ref{fig:ablation-hand}, the wrist-only model reaches a mean full-task success rate of 23.0\% across the four tasks, whereas adding the hand representation lowers it to 12.0\%. The mean task progress score likewise falls from 46.5\% to 37.3\%, with decreases on three of the four tasks. On \emph{stack bowls}, the hand representation raises the task progress score from 50\% to 56\%, but this gain does not become a higher full-task success rate, which instead falls from 44\% to 24\%.
}

We attribute this result to the difficulty of recovering hand motion from egocentric video and to the embodiment gap between human hands and robotic dexterous hands. During manipulation, fingers are frequently occluded by the object, which makes accurate hand-pose estimation difficult. Even if the human motion were recovered exactly, differences in hand structure and kinematic constraints may still require the robot to use a different posture for the same operation. By contrast, human and robot wrist motion in the head frame is much more consistent (\S~\ref{sec:corpus-unify}). We therefore use only wrist poses as the action supervision for egocentric data in EgoCraft pre-training, and learn control of the corresponding end effector from robot data.

\subsection{Can Visual Prediction Effectively Leverage Action-Free Video Data?}
\label{sec:ablation-q1}

\begin{figure}[t]
  \centering
  \input{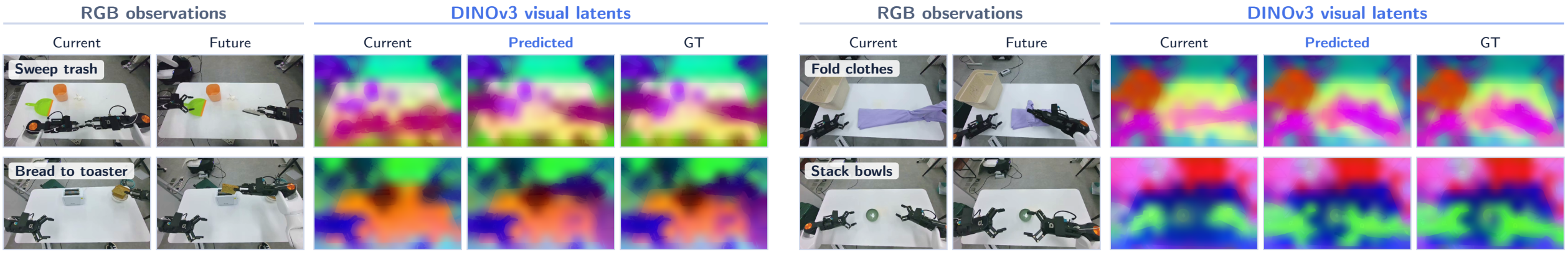}
  \vspace{-4mm}
  \caption{Predicted DINOv3 visual latents one second ahead closely track ground-truth scene dynamics across four real-world tasks. For each task, we compare the current visual latent, the Joint DiT future prediction, and the ground-truth future latent alongside the corresponding current and future RGB frames.}
  \label{fig:Visual_Latent}
\end{figure}

Unlike robot teleoperation, egocentric human video does not come with action labels. Motion tracking and retargeting recover some human actions, but accurate trajectories remain difficult under occlusion, fast motion, or tracking loss. Even when the action cannot be recovered, the video still shows how the person interacts with the scene and how objects change during the manipulation. We therefore ask whether predicting future visual state lets these videos, which lack reliable action labels, improve robot manipulation. Fig.~\ref{fig:Visual_Latent} shows the future visual features predicted by EgoCraft on several manipulation tasks.

\begin{figure}[t]
  \centering
  \input{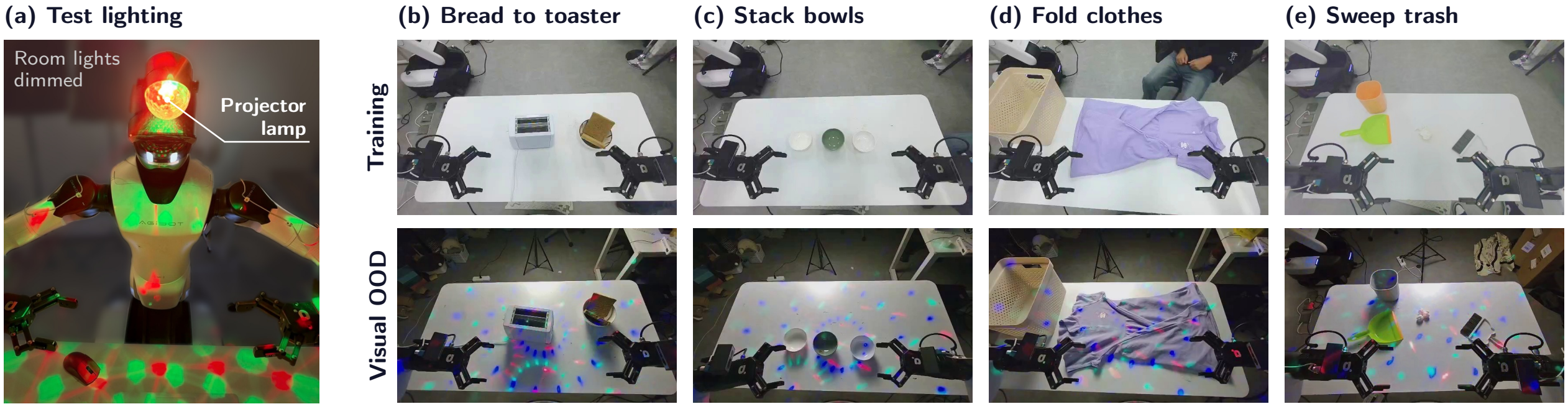}
  \vspace{-6mm}
  \caption{Visual OOD tests change lighting and background relative to training. (a) During testing, room lights are dimmed and a projector lamp on the G02 head casts moving colored spots. (b--e) Training scenes under standard lighting (top) and the corresponding visual OOD test scenes (bottom).}
  \vspace{-2mm}
  \label{fig:visual-ood-setup}
\end{figure}

In EgoCraft, future visual prediction can help policy learning in two ways. Predicting the future visual state that corresponds to an action supplies an additional supervisory signal on data that already have action labels. Visual prediction also lets pre-training take in more action-free video. To separate these two factors, we compare four training recipes: action prediction alone for both pre-training and post-training; visual prediction added only during post-training; joint action and visual pre-training on the same action-labeled data; and that joint recipe further co-trained with action-free videos.

We are especially interested in whether visual prediction helps the policy generalize under visual OOD shifts. All models are post-trained on robot demonstrations collected under normal lighting and tested on four real-world tasks (\emph{bread to toaster}, \emph{stack bowls}, \emph{sweep trash}, and \emph{fold clothes}). At test time the room lights are dimmed, and a rotating projector lamp on the robot head casts moving colored spots over the table, the objects, and the grippers, while extra background clutter is added to the scene, as shown in Fig.~\ref{fig:visual-ood-setup}. Each model is evaluated for 25 trials per task.

\begin{figure}[!htbp]
  \centering
  \vspace{-2mm}
  \includegraphics[width=\linewidth]{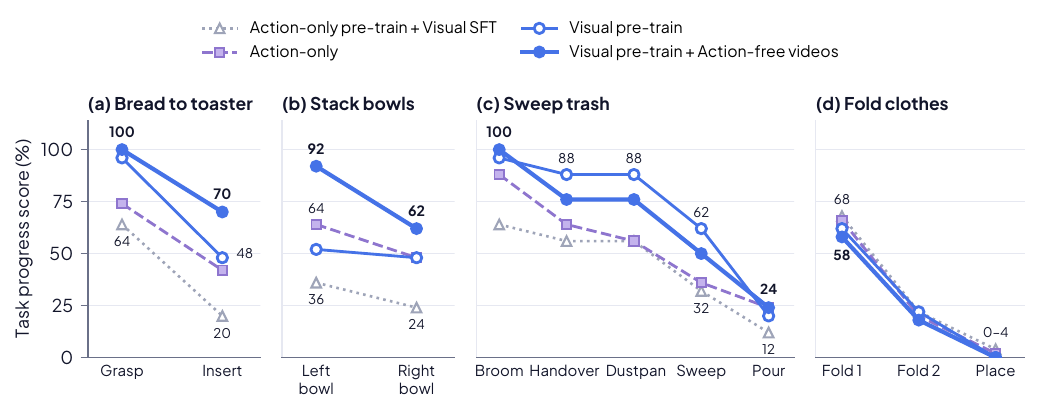}
  \vspace{-5mm}
  \caption{Visual prediction alone offers limited end-to-end OOD gains on fixed labeled data. Points break down task progress score (\%) into mean substep scores over 25 trials per task.}
  \vspace{-2mm}
  \label{fig:ablation-vis-pretrain}
\end{figure}

\begin{figure}[t]
  \centering
  \includegraphics[width=\linewidth]{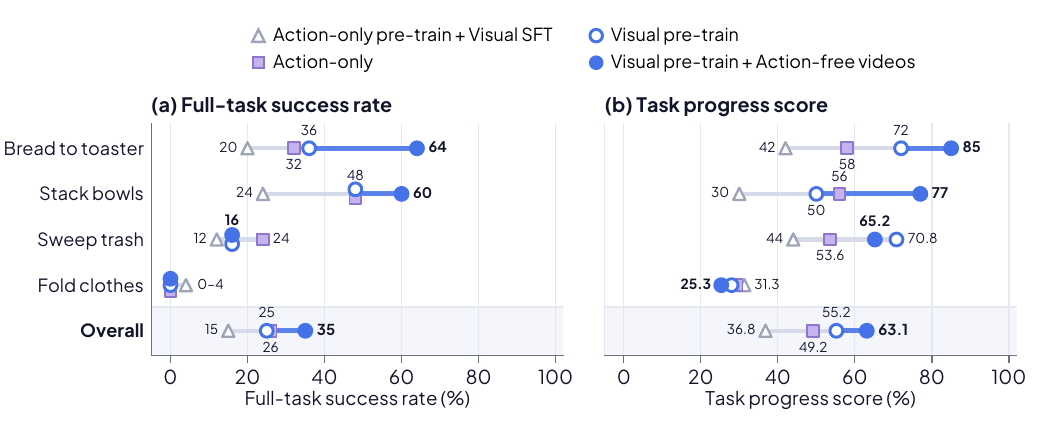}
  \caption{Co-training with extra action-free videos improves overall performance under visual distribution shifts. Each task was evaluated over 25 trials per training setting. Panels (a) and (b) show full-task SR and mean task progress score, respectively. Adding action-free videos to visual pre-training raises overall full-task success from 25\% to 35\% and task progress score from 55.2\% to 63.1\%.}
  \label{fig:ablation-action-free}
\end{figure}

\FloatBarrier
\suppressfloats[t]
\textbf{Visual prediction during post-training alone does not improve generalization.}
As shown in Figs.~\ref{fig:ablation-vis-pretrain} and~\ref{fig:ablation-action-free}, adding visual prediction only during post-training does not improve generalization: mean full-task success falls from 26\% to 15\%. Joint action and visual pre-training on the same labeled data raises task progress score on some tasks, but the mean full-task success rate is 25\%, comparable to action-only pre-training.

\textbf{The main gain comes from action-free videos.}
As shown in Fig.~\ref{fig:ablation-action-free}, bringing these videos into pre-training raises mean full-task success from 25\% to 35\% and mean task progress score from 55.2\% to 63.1\%. The improvement is clearest on \emph{bread to toaster} and \emph{stack bowls}, where success rises from 36\% and 48\% to 64\% and 60\%. On \emph{fold clothes}, every model still rarely completes the final placement.

In this setting, adding a visual-prediction objective only on data that already have action labels gives a limited improvement in full-task success. The more important role of visual prediction is to widen the data that policy pre-training can use, so action-free egocentric videos can still take part in learning the robot policy.

\subsection{Does Embodied Question Answering Help?}
\label{sec:ablation-q2}

Egocentric videos carry rich spatial and semantic context, yet action-only pre-training never requires the VLM backbone to verbalize it. Adding embodied VQA supervision could sharpen instruction grounding, or it could compete with action prediction under a fixed step budget. We evaluate both possibilities in controlled simulation and find that VQA co-training improves instruction following across all fine-tuning budgets, with the largest gains when demonstrations are scarce.

\textbf{Setup.} We systematically compare three pre-training strategies for the same policy architecture: using the pre-trained \textbf{VLM} without embodied pre-training, action-only embodied pre-training (\textbf{Action Only}), and joint action--VQA pre-training (\textbf{Action+VQA}). Both embodied variants pre-train for 30,000 steps using the same data pool of 10,000 hours.

To evaluate the contribution of VQA co-training under controlled conditions, we leverage GenieSim 3.0~\cite{geniesim_2026}, a simulation benchmark designed to assess language-conditioned manipulation. It comprises three suites: \emph{Instruction} tests object selection and manipulation according to attributes, categories, and logical conditions; \emph{Spatial} evaluates spatial reasoning; and \emph{Robust} tests robustness to visual perturbations, instruction paraphrases, and changes in the robot's initial pose.

\begin{figure}[!htbp]
  \centering
  \includegraphics[width=\linewidth]{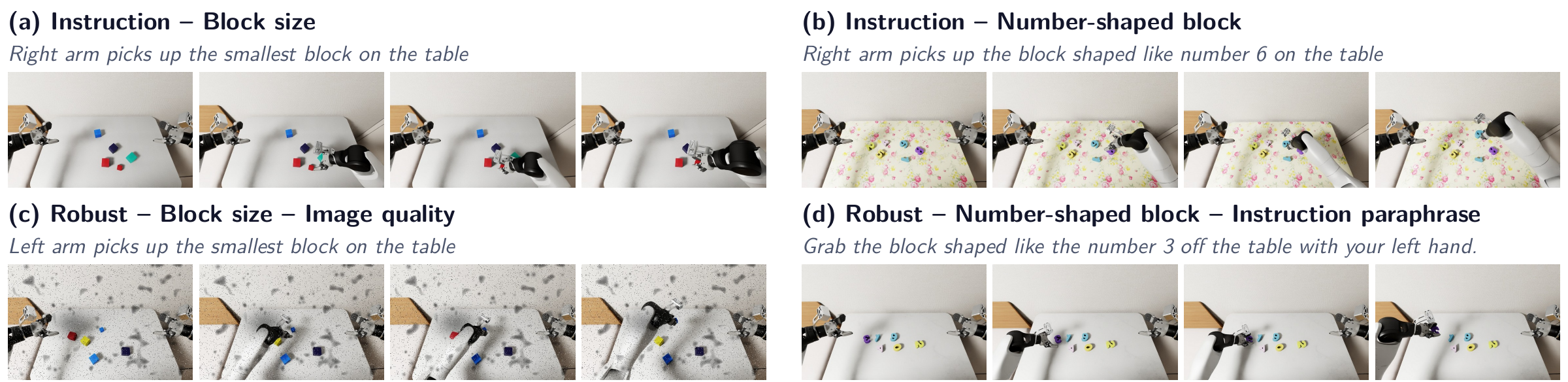}
  \caption{Visualization of tasks in GenieSim 3.0.}
  \label{fig:geniesim-examples}
\end{figure}

On the \emph{Instruction} and \emph{Robust} suites, illustrated in Fig.~\ref{fig:geniesim-examples}, we fine-tune each model for three epochs with action supervision only on shared, nested, task-balanced subsets of 10\%, 30\%, 50\%, 70\%, and 90\% of 5,000 demonstrations, reporting end-to-end success on both suites, as shown in Tab.~\ref{tab:ablation-grounding}.

\begin{table}[!htbp]
  \begingroup
\centering
\definecolor{QATableLine}{HTML}{CFD8EE}
\definecolor{QATableFill}{HTML}{EDF2FD}
\newcolumntype{Q}{>{\columncolor{QATableFill}}c}
\newcolumntype{G}{!{\color{QATableLine}\vrule width 0.3pt\hspace{2pt}}}
\newcolumntype{H}{!{\hspace{7.3pt}}}
\newcommand{\valuecell}[1]{\makebox[20.5pt][r]{#1}}
\newcommand{\centeredvaluecell}[1]{\makebox[20.5pt][c]{#1}}
\linespread{1}\selectfont
\caption{End-to-end success rates (\%) on GenieSim 3.0 after three epochs of action-only fine-tuning across five nested data fractions. Upper block: \emph{Instruction} tasks; lower block: \emph{Robust} perturbations. \emph{Overall} reports success across tasks in each dimension. A: VLM; B: Action Only; C: Action+VQA. \textbf{Bold} marks the best performance.}
\fontsize{9}{11}\selectfont
\setlength{\tabcolsep}{1.1pt}
\renewcommand{\arraystretch}{1.12}
\begin{tabular*}{\linewidth}{@{\extracolsep{\fill}}l@{\hspace{4pt}}GrrQHrrQHrrQHrrQHrrQ@{}}
\ReportTopRule
\textbf{Task / perturbation} & \multicolumn{3}{c}{\textbf{10\%}} & \multicolumn{3}{c}{\textbf{30\%}} & \multicolumn{3}{c}{\textbf{50\%}} & \multicolumn{3}{c}{\textbf{70\%}} & \multicolumn{3}{c}{\textbf{90\%}} \\
\cmidrule(lr){2-4}\cmidrule(lr){5-7}\cmidrule(lr){8-10}\cmidrule(lr){11-13}\cmidrule(lr){14-16}
 & \multicolumn{1}{c}{A} & \multicolumn{1}{c}{B} & \makebox[20.5pt][c]{C} & \multicolumn{1}{c}{A} & \multicolumn{1}{c}{B} & \makebox[20.5pt][c]{C} & \multicolumn{1}{c}{A} & \multicolumn{1}{c}{B} & \makebox[20.5pt][c]{C} & \multicolumn{1}{c}{A} & \multicolumn{1}{c}{B} & \makebox[20.5pt][c]{C} & \multicolumn{1}{c}{A} & \multicolumn{1}{c}{B} & \makebox[20.5pt][c]{C} \\
\specialrule{0.5pt}{3pt}{0pt}

Billiard color & \valuecell{10.0} & \valuecell{47.0} & \centeredvaluecell{73.0} & \valuecell{36.0} & \valuecell{73.0} & \centeredvaluecell{79.0} & \valuecell{57.0} & \valuecell{92.0} & \centeredvaluecell{89.0} & \valuecell{79.0} & \valuecell{82.0} & \centeredvaluecell{85.0} & \valuecell{76.0} & \valuecell{88.0} & \centeredvaluecell{92.0} \\
Block color & \valuecell{21.0} & \valuecell{64.0} & \centeredvaluecell{79.0} & \valuecell{43.0} & \valuecell{74.0} & \centeredvaluecell{78.0} & \valuecell{49.0} & \valuecell{67.0} & \centeredvaluecell{86.0} & \valuecell{74.0} & \valuecell{76.0} & \centeredvaluecell{88.0} & \valuecell{77.0} & \valuecell{86.0} & \centeredvaluecell{89.0} \\
Number-shaped block & \valuecell{14.0} & \valuecell{29.9} & \centeredvaluecell{43.0} & \valuecell{33.6} & \valuecell{70.1} & \centeredvaluecell{68.2} & \valuecell{26.2} & \valuecell{56.1} & \centeredvaluecell{62.6} & \valuecell{52.3} & \valuecell{78.5} & \centeredvaluecell{63.6} & \valuecell{60.7} & \valuecell{66.4} & \centeredvaluecell{72.0} \\
Block shape & \valuecell{11.0} & \valuecell{16.0} & \centeredvaluecell{30.0} & \valuecell{19.0} & \valuecell{33.0} & \centeredvaluecell{41.0} & \valuecell{20.0} & \valuecell{29.0} & \centeredvaluecell{32.0} & \valuecell{30.0} & \valuecell{39.0} & \centeredvaluecell{46.0} & \valuecell{38.0} & \valuecell{41.0} & \centeredvaluecell{38.0} \\
Block size & \valuecell{12.0} & \valuecell{46.0} & \centeredvaluecell{70.0} & \valuecell{48.0} & \valuecell{76.0} & \centeredvaluecell{74.0} & \valuecell{44.0} & \valuecell{72.0} & \centeredvaluecell{78.0} & \valuecell{78.0} & \valuecell{80.0} & \centeredvaluecell{88.0} & \valuecell{82.0} & \valuecell{82.0} & \centeredvaluecell{84.0} \\
Common sense & \valuecell{4.0} & \valuecell{24.0} & \centeredvaluecell{33.0} & \valuecell{22.0} & \valuecell{52.0} & \centeredvaluecell{46.0} & \valuecell{37.0} & \valuecell{50.0} & \centeredvaluecell{46.0} & \valuecell{41.0} & \valuecell{41.0} & \centeredvaluecell{44.0} & \valuecell{49.0} & \valuecell{49.0} & \centeredvaluecell{46.0} \\
Logical OR & \valuecell{16.0} & \valuecell{44.0} & \centeredvaluecell{59.0} & \valuecell{44.0} & \valuecell{69.0} & \centeredvaluecell{69.0} & \valuecell{48.0} & \valuecell{69.0} & \centeredvaluecell{68.0} & \valuecell{68.0} & \valuecell{76.0} & \centeredvaluecell{70.0} & \valuecell{70.0} & \valuecell{72.0} & \centeredvaluecell{67.0} \\
Object category & \valuecell{18.0} & \valuecell{35.0} & \centeredvaluecell{46.0} & \valuecell{41.0} & \valuecell{63.0} & \centeredvaluecell{55.0} & \valuecell{49.0} & \valuecell{56.0} & \centeredvaluecell{58.0} & \valuecell{62.0} & \valuecell{57.0} & \centeredvaluecell{62.0} & \valuecell{58.0} & \valuecell{59.0} & \centeredvaluecell{54.0} \\
Specific object & \valuecell{15.0} & \valuecell{55.0} & \centeredvaluecell{63.0} & \valuecell{35.0} & \valuecell{79.0} & \centeredvaluecell{83.0} & \valuecell{57.0} & \valuecell{72.0} & \centeredvaluecell{66.0} & \valuecell{69.0} & \valuecell{76.0} & \centeredvaluecell{75.0} & \valuecell{68.0} & \valuecell{70.0} & \centeredvaluecell{78.0} \\
Object straightening & \valuecell{0.0} & \valuecell{0.0} & \centeredvaluecell{0.0} & \valuecell{4.0} & \valuecell{0.0} & \centeredvaluecell{2.0} & \valuecell{2.0} & \valuecell{0.0} & \centeredvaluecell{0.0} & \valuecell{4.0} & \valuecell{2.0} & \centeredvaluecell{0.0} & \valuecell{10.0} & \valuecell{0.0} & \centeredvaluecell{0.0} \\
\noalign{\vskip -0.175pt}\specialrule{0.35pt}{0pt}{0pt}\noalign{\vskip 0.825pt}
\textbf{Overall} & \valuecell{12.8} & \valuecell{37.5} & \centeredvaluecell{\textbf{51.2}} & \valuecell{33.3} & \valuecell{61.3} & \centeredvaluecell{\textbf{62.0}} & \valuecell{40.6} & \valuecell{58.5} & \centeredvaluecell{\textbf{60.7}} & \valuecell{57.3} & \valuecell{63.1} & \centeredvaluecell{\textbf{64.2}} & \valuecell{60.3} & \valuecell{63.6} & \centeredvaluecell{\textbf{64.3}} \\
\noalign{\vskip 1pt}\specialrule{0.45pt}{0pt}{0pt}
\specialrule{0.45pt}{3pt}{1.5pt}
Background & \valuecell{12.8} & \valuecell{33.2} & \centeredvaluecell{46.9} & \valuecell{36.4} & \valuecell{61.1} & \centeredvaluecell{54.8} & \valuecell{37.5} & \valuecell{55.4} & \centeredvaluecell{55.1} & \valuecell{52.3} & \valuecell{58.2} & \centeredvaluecell{58.0} & \valuecell{56.8} & \valuecell{61.1} & \centeredvaluecell{60.5} \\
Camera pose & \valuecell{2.0} & \valuecell{12.5} & \centeredvaluecell{25.6} & \valuecell{7.1} & \valuecell{31.5} & \centeredvaluecell{32.7} & \valuecell{7.7} & \valuecell{25.9} & \centeredvaluecell{31.0} & \valuecell{25.3} & \valuecell{26.7} & \centeredvaluecell{31.8} & \valuecell{24.1} & \valuecell{26.1} & \centeredvaluecell{31.2} \\
Image quality & \valuecell{3.1} & \valuecell{18.2} & \centeredvaluecell{23.9} & \valuecell{13.9} & \valuecell{28.1} & \centeredvaluecell{34.7} & \valuecell{9.9} & \valuecell{29.5} & \centeredvaluecell{27.6} & \valuecell{16.5} & \valuecell{33.8} & \centeredvaluecell{31.5} & \valuecell{21.3} & \valuecell{28.4} & \centeredvaluecell{33.2} \\
Instruction paraphrase & \valuecell{8.5} & \valuecell{31.5} & \centeredvaluecell{48.3} & \valuecell{27.6} & \valuecell{64.8} & \centeredvaluecell{63.9} & \valuecell{36.6} & \valuecell{59.7} & \centeredvaluecell{62.2} & \valuecell{51.1} & \valuecell{58.5} & \centeredvaluecell{68.2} & \valuecell{54.0} & \valuecell{63.1} & \centeredvaluecell{69.0} \\
Initial robot pose & \valuecell{4.0} & \valuecell{13.9} & \centeredvaluecell{22.7} & \valuecell{10.5} & \valuecell{30.4} & \centeredvaluecell{27.6} & \valuecell{13.1} & \valuecell{31.0} & \centeredvaluecell{28.1} & \valuecell{25.3} & \valuecell{31.5} & \centeredvaluecell{32.4} & \valuecell{27.8} & \valuecell{33.8} & \centeredvaluecell{31.2} \\
\noalign{\vskip -0.175pt}\specialrule{0.35pt}{0pt}{0pt}\noalign{\vskip 0.825pt}
\textbf{Overall} & \valuecell{6.1} & \valuecell{21.9} & \centeredvaluecell{\textbf{33.5}} & \valuecell{19.1} & \valuecell{\textbf{43.2}} & \centeredvaluecell{42.7} & \valuecell{21.0} & \valuecell{40.3} & \centeredvaluecell{\textbf{40.8}} & \valuecell{34.1} & \valuecell{41.8} & \centeredvaluecell{\textbf{44.4}} & \valuecell{36.8} & \valuecell{42.5} & \centeredvaluecell{\textbf{45.1}} \\
\noalign{\vskip 1pt}\specialrule{0.8pt}{0pt}{0pt}
\end{tabular*}
\label{tab:ablation-grounding}
\endgroup
\end{table}

\textbf{Visual question answering co-training improves instruction following across all fine-tuning budgets.}
As shown in Tab.~\ref{tab:ablation-grounding}, Action+VQA exceeds Action Only on overall \emph{Instruction} success at every data fraction and leads on \emph{Robust} at four of five fractions. Gains concentrate on tasks that depend on attribute grounding and linguistic variation: at 10\% fine-tuning data, \emph{Billiard color} rises from 47.0\% to 73.0\%, \emph{Block size} from 46.0\% to 70.0\%, and \emph{Instruction paraphrase} from 31.5\% to 48.3\%.

\textbf{Gains are widest when downstream demonstrations are scarce.}
With only 500 demonstrations (10\% data), Action+VQA raises \emph{Instruction} success from 37.5\% to 51.2\% (+13.7\%) and \emph{Robust} success from 21.9\% to 33.5\% (+11.6\%), as shown in Tab.~\ref{tab:ablation-grounding}. As demonstration volume grows from 30\% to 90\%, Action Only catches up and the margin narrows to roughly 2--3\%. Embodied VQA co-training therefore serves primarily as a low-data prior that accelerates instruction grounding when task demonstrations are limited.

\subsection{Can Action Grading Improve Post-training Positioning and Manipulation?}
\label{sec:ablation-q4}

When action trajectories can be recovered from human video but their quality varies widely, should as many of them as possible be used for action learning? Keeping more trajectories supplies a richer set of manipulation demonstrations. Recovered actions, however, do not always describe the manipulation accurately, because of occlusion, tracking error, and the embodiment gap between human and robot. For operations that require precise positioning and object alignment, even a small trajectory error can keep the robot from finishing the task. We therefore ask whether, with the amount of human video held fixed, higher-quality action supervision improves downstream manipulation.

We compare two uses of the human action labels on exactly the same videos and pre-training configuration. The first uses every recovered trajectory for both action and visual prediction. The second follows the action-quality grading in \S~\ref{sec:corpus-pipeline}: only L1 and L2 trajectories supervise action and visual prediction, while L3--L5 trajectories supervise visual prediction alone. The two models therefore see the same video content; they differ only in which trajectories enter action supervision.

Both checkpoints are post-trained for the same number of steps on G02 with SP-90D parallel grippers, on \emph{block to basin}, \emph{stack bowls}, \emph{bread to toaster}, and \emph{hang mug}. Each task uses 5 initial object positions, tested 5 times each (25 trials).

\sidefigure{.52}{
  \resizebox{\linewidth}{!}{
\begingroup
\ifPDFTeX\renewcommand{\sfdefault}{reporttoc}\fi
\begin{tikzpicture}[x=1pt,y=1pt]
  \definecolor{QBlue}{HTML}{4C70DC}
  \definecolor{QBlueLight}{HTML}{B0C4F4}
  \definecolor{QPurple}{HTML}{B8ACE4}
  \definecolor{QPurpleLight}{HTML}{E0D8F4}
  \definecolor{QGrid}{HTML}{E6E8F0}
  \definecolor{QSpine}{HTML}{C5CAD8}
  \definecolor{QBand}{HTML}{F4F5FB}

  \tikzset{every node/.style={inner sep=0pt,outer sep=0pt,text=ReportInk,font=\sffamily}}
  \path[use as bounding box] (0,0) rectangle (354,210);
  \fill[white] (0,0) rectangle (354,210);
  \begin{scope}[xshift=6pt]
  \newcommand{\plotL}{42}
  \newcommand{\plotR}{336}
  \newcommand{\plotB}{40}
  \newcommand{\plotS}{1.28}
  \fill[QBand] (258,\plotB) rectangle (\plotR,{40+100*\plotS});
  \foreach \v in {0,20,...,100}{
    \draw[QGrid,line width=0.7pt] (\plotL,{40+\plotS*\v}) -- (\plotR,{40+\plotS*\v});
    \node[anchor=east,font=\sffamily\fontsize{10.8}{12.4}\selectfont] at (38,{40+\plotS*\v}) {\v};
  }
  \draw[QSpine,line width=0.7pt] (\plotL,{40+100*\plotS}) -- (\plotL,\plotB) -- (\plotR,\plotB);
  \node[rotate=90,anchor=center,font=\sffamily\fontsize{10.8}{12.4}\selectfont] at (13,{40+50*\plotS}) {Full-task SR / task progress score (\%)};

  \newcommand{\qroundedbar}[3]{%
    \pgfmathsetmacro{\qCornerR}{min(3.0,(#2-\plotB)/2)}%
    \fill[#3] (#1,\plotB)
      -- ({#1+16},\plotB)
      -- ({#1+16},{#2-\qCornerR})
      arc[start angle=0,end angle=90,radius=\qCornerR pt]
      -- ({#1+\qCornerR},#2)
      arc[start angle=90,end angle=180,radius=\qCornerR pt]
      -- cycle;
  }
  \newcommand{\qbar}[5]{%
    \pgfmathsetmacro{\topY}{40+\plotS*#3}%
    \pgfmathsetmacro{\midY}{40+\plotS*#2/2}%
    \qroundedbar{#1}{\topY}{#5}%
    \ifdim#2pt>0pt
      \qroundedbar{#1}{40+\plotS*#2}{#4}%
    \fi
    \ifdim#2pt=#3pt
      \ifdim#2pt<14pt
        \node[anchor=south,text=ReportInk,font=\sffamily\bfseries\fontsize{9}{10.4}\selectfont] at (#1+8,\topY+1.2) {#2};
      \else
        \node[anchor=north,text=white,font=\sffamily\bfseries\fontsize{9}{10.4}\selectfont] at (#1+8,\topY-2.2) {#2};
      \fi
    \else
      \ifdim#2pt>0pt
        \node[anchor=center,text=white,font=\sffamily\bfseries\fontsize{9}{10.4}\selectfont] at (#1+8,\midY) {#2};
      \else
        \node[anchor=base,text=white,font=\sffamily\bfseries\fontsize{9}{10.4}\selectfont] at (#1+8,42) {0};
      \fi
      \node[anchor=south,text=ReportInk,font=\sffamily\bfseries\fontsize{9}{10.4}\selectfont] at (#1+8,\topY+1.2) {#3};
    \fi
  }
  \foreach \x/\sr/\sc/\dark/\light in {
    56/60/60/QBlue/QBlueLight,76/36/36/QPurple/QPurpleLight,
    108/60/60/QBlue/QBlueLight,128/36/36/QPurple/QPurpleLight,
    160/64/72/QBlue/QBlueLight,180/12/32/QPurple/QPurpleLight,
    212/16/16/QBlue/QBlueLight,232/4/4/QPurple/QPurpleLight,
    270/50/52/QBlue/QBlueLight,290/22/27/QPurple/QPurpleLight}{
    \qbar{\x}{\sr}{\sc}{\dark}{\light}
  }
  \foreach \x/\task in {74/{Block to\\basin},126/{Stack\\bowls},178/{Bread to\\toaster},230/{Hang\\mug},288/{\bfseries Overall}}{
    \node[anchor=north,align=center,font=\sffamily\fontsize{10.8}{12.4}\selectfont] at (\x,36) {\task};
  }
  \end{scope}
  \node[anchor=center,font=\sffamily\fontsize{10.8}{12.4}\selectfont] at (195,198) {%
    \raisebox{0.4pt}{\color{QBlue}\rule{8pt}{8pt}}\hspace{3pt}With action quality grading\hspace{12pt}%
    \raisebox{0.4pt}{\color{QPurple}\rule{8pt}{8pt}}\hspace{3pt}Without action quality grading};
  \node[anchor=center,font=\sffamily\fontsize{10.8}{12.4}\selectfont] at (195,182) {%
    \raisebox{0.4pt}{\color{QBlueLight}\rule{4pt}{8pt}\color{QPurpleLight}\rule{4pt}{8pt}}\hspace{3pt}Task progress score (full height)};
\end{tikzpicture}
\endgroup}
  \vspace{-3mm}
  \caption{Routing low-quality human actions out of the action branch more than doubles full-task success. Full bars show task progress score and dark segments show the full-task success rate over 25 trials per task on G02 with SP-90D grippers.}
  \vspace{-3mm}
  \label{fig:ablation-quality}
}{%
\textbf{Fewer action labels, selected by quality, raise success on every task.}
Although fewer human trajectories enter action supervision, the graded model attains a higher success rate on all four tasks. As shown in Fig.~\ref{fig:ablation-quality}, mean full-task success rises from 22\% to 50\%. The largest gain is on \emph{bread to toaster}, which requires the robot to align the bread with the narrow toaster slot and insert it. The ungraded model completes the task in 12\% of trials; the graded model reaches 64\%.
}

Using more action labels does not, by itself, produce better manipulation. Together with \S~\ref{sec:ablation-q1}, these results show that videos whose recovered actions are low quality can still supervise visual prediction. In EgoCraft we therefore select the human trajectories used for action learning by retargeting quality, and keep the remaining usable video for visual prediction.

\subsection{Should Egocentric and Robot Data Be Pre-trained Jointly?}
\label{sec:ablation-q5}

Egocentric human video provides a wide range of manipulation scenes and behavioral demonstrations, while robot data directly records the control signals required for a robot to complete a manipulation. When both sources are available, a natural question is how to order their training. One schedule pre-trains on egocentric data and then uses robot data to learn manipulation for the corresponding embodiment. Another uses both sources throughout pre-training, so that the model learns manipulation knowledge shared by humans and robots from the start.

To study this question, we compare four pre-training recipes under matched step budgets: egocentric data only, robot data only, egocentric data followed by robot data, and a joint mixture of the two at a 1:1 ratio. We then evaluate on G02 with SP-90D parallel grippers, on \emph{bread to toaster}, \emph{stack bowls}, \emph{sweep trash}, and \emph{fold clothes}. Each task uses 5 initial object positions, with 5 trials per position (100 trials per model).

\begin{figure}[!htbp]
  \centering
  \vspace{-2mm}
  \includegraphics[width=0.84\linewidth]{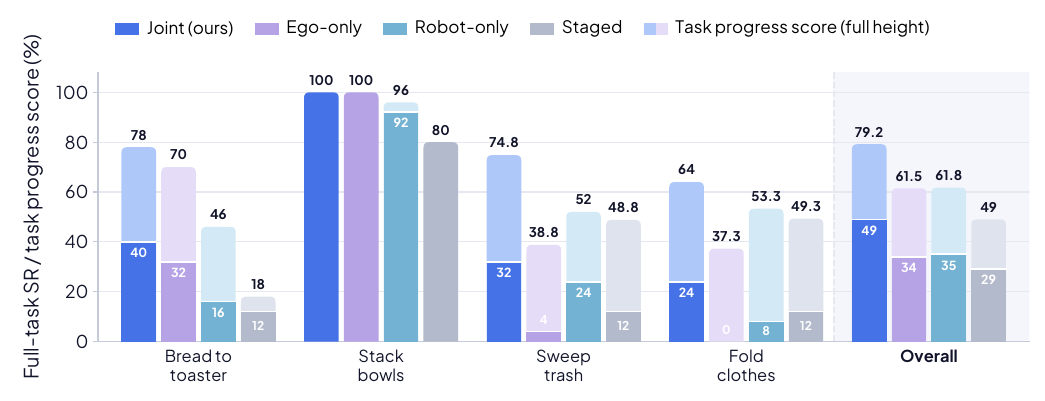}
  \vspace{-1mm}
  \caption{Single-stage joint human--robot pre-training outperforms single-source and staged recipes on every task. Full bars show task progress score (\%) and dark segments show full-task success rate (\%) over 25 trials per task on G02 with SP-90D grippers; \textbf{Joint} (blue) mixes ego and robot data equally in one stage.}
  \label{fig:ablation-joint}
  \vspace{-6pt}
\end{figure}

As shown in Fig.~\ref{fig:ablation-joint}, joint pre-training attains a higher success rate than the other recipes on all four tasks, with a mean full-task success rate of 49.0\% and a mean task progress score of 79.2\%. The two single-source models show different strengths. The model pre-trained only on egocentric data performs better on \emph{bread to toaster} and \emph{stack bowls}, while the model pre-trained only on robot data has an advantage on \emph{sweep trash} and \emph{fold clothes}. Joint pre-training improves on both groups of tasks, indicating that using the two sources together improves downstream manipulation.

\begin{figure}[t]
  \centering
  \input{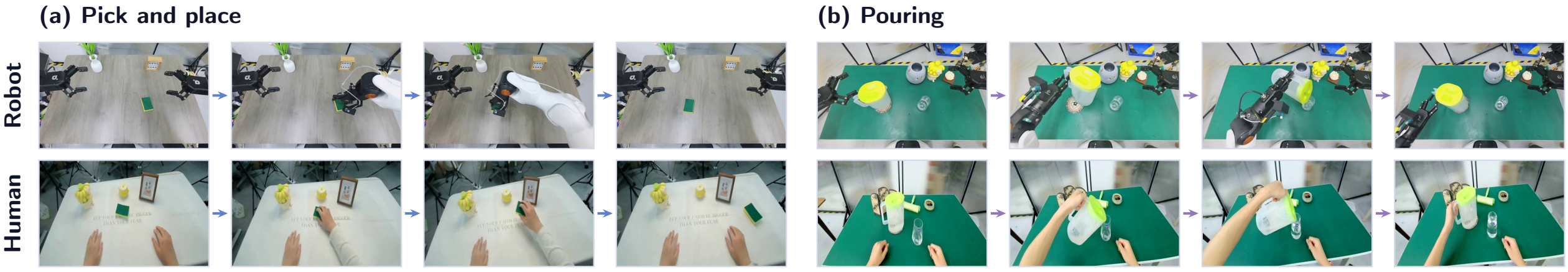}
  \vspace{-4mm}
  \caption{Ego-mixed post-training pairs robot demonstrations with task-matched egocentric human recordings. Matched scenes, objects, and action phases for (a) \emph{pick and place} and (b) \emph{pouring} across G02 robot demonstrations (top) and egocentric human recordings (bottom).}
  \label{fig:ego-posttrain-pairs}
\end{figure}

\begin{figure}[t]
  \centering
  \input{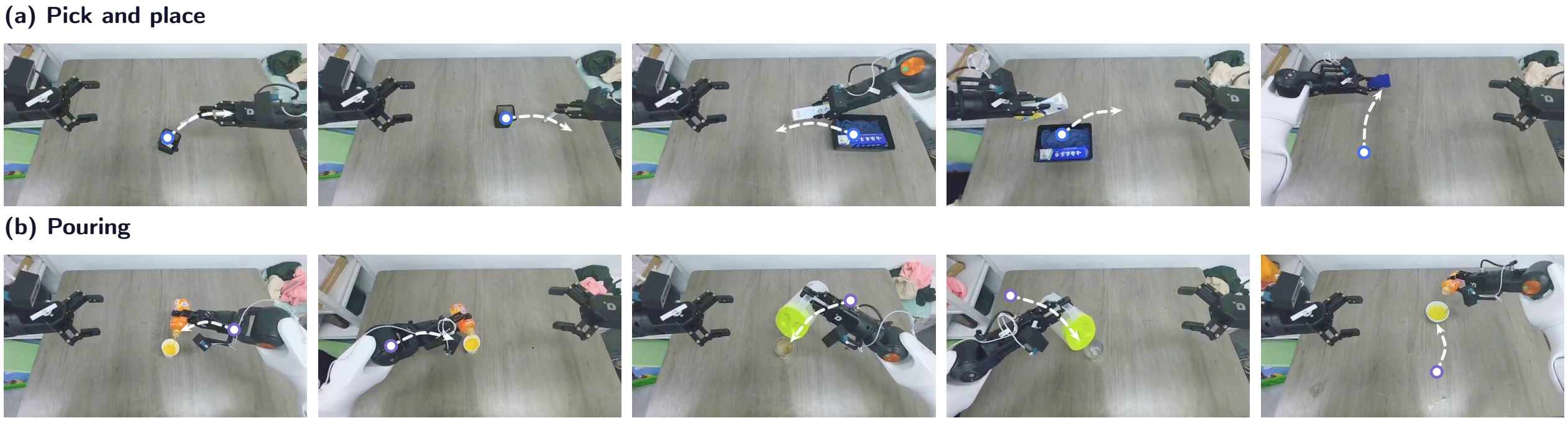}
  \vspace{-4mm}
  \caption{Ego-mixed post-training is evaluated across five spatial object--position setups per task. Five setups (five trials each; 25 trials per task) for (a) \emph{pick and place} and (b) \emph{pouring}; white dots mark initial object locations and dashed arrows mark transfer or pouring paths.}
  \vspace{-2mm}
  \label{fig:eval-setup-posttrain}
\end{figure}

By comparison, staged training that uses egocentric data first and robot data afterward reaches only 29.0\% mean full-task success, below joint training and below both single-source models. The drop is especially clear on \emph{bread to toaster}, where the model often fails to begin the manipulation. One possible explanation is that the later stage, trained only on robot data, weakens capabilities the model had learned from egocentric data, though the present experiments do not directly verify this mechanism. On the basis of these results, EgoCraft uses egocentric and robot data jointly during pre-training.

\subsection{Do We Still Need Egocentric Data in Post-training?}
\label{sec:ablation-posttrain}
The previous section shows that jointly using egocentric and robot data during pre-training improves downstream performance. When the model begins to learn a specific robot task, however, it is still open whether egocentric data continues to help. Post-training usually uses robot demonstrations of that task, so the policy adapts to the particular robot, objects, and scene. Egocentric videos that correspond to those demonstrations may also supply additional information about the same task. We therefore study whether continuing to include related egocentric demonstrations during robot post-training improves the policy.

\sidefigure{.5}{
  \includegraphics[width=\linewidth,trim=0 4 0 8,clip]{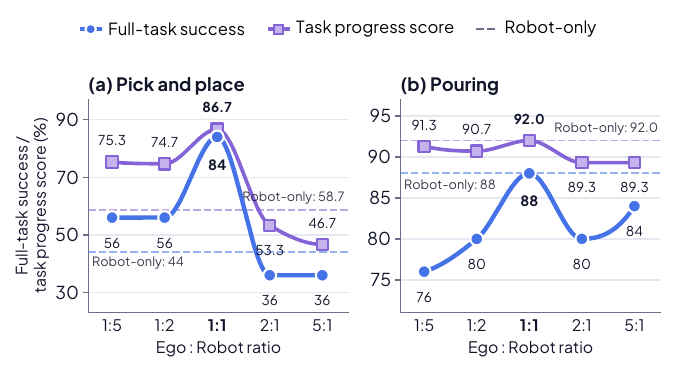}
  \caption{Ego-mixed post-training follows an inverted-U curve that peaks at a 1:1 ego-to-robot ratio. Full-task success rate and task progress score over 25 trials per task; dashed lines denote robot-only fine-tuning.}
  \label{fig:ablation-posttrain}
}{%
We run the study on pick-and-place and pouring. For each task family, we collect egocentric videos corresponding to the robot demonstrations, so the two sources share the same goals, objects, and action phases, as shown in Fig.~\ref{fig:ego-posttrain-pairs}. With the robot demonstration set held fixed, we compare post-training on robot data alone with ego-mixed post-training at egocentric-to-robot ratios from 1:5 to 5:1. Each task family uses five object-and-position configurations, with five trials per configuration, for 50 trials per model. Fig.~\ref{fig:eval-setup-posttrain} shows these configurations.
}

\begin{figure}[t]
  \centering
  \begin{minipage}[b]{0.26\linewidth}
    \centering
    {\sffamily\bfseries\fontsize{8.0}{9.6}\selectfont (a) Perturbation setup\par}
    \vspace{1pt}
    \resizebox{\linewidth}{!}{%
      \begin{tikzpicture}[x=1pt,y=-1pt,every node/.style={inner sep=0pt,outer sep=0pt,font=\sffamily\fontsize{6.2}{7.4}\selectfont,text=ReportInk}]
        \node[anchor=north west] at (0,0) {\includegraphics[width=120pt,trim=6 0 0 0,clip]{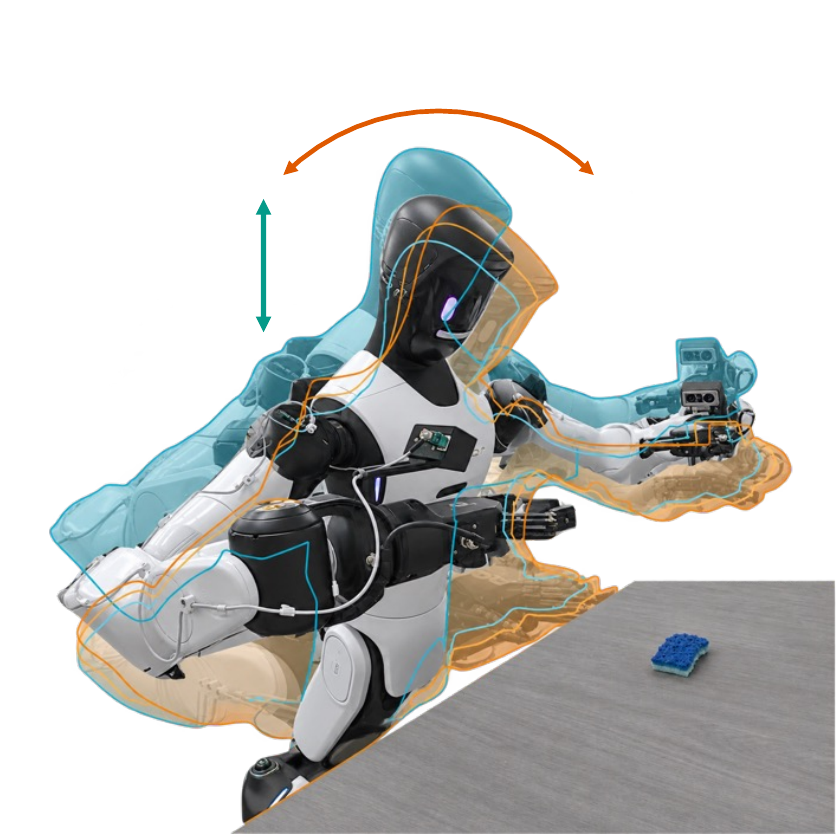}};
        \node[anchor=base west] at (50.1,11.5) {$\Delta\theta = \pm 7^\circ$};
        \node[anchor=base west] at (3.6,41.0) {$\Delta h = \pm 7\,\mathrm{cm}$};
      \end{tikzpicture}%
    }
    \vspace{2pt}
  \end{minipage}\hfill
  \begin{minipage}[b]{0.72\linewidth}
    \centering
    \includegraphics[width=\linewidth]{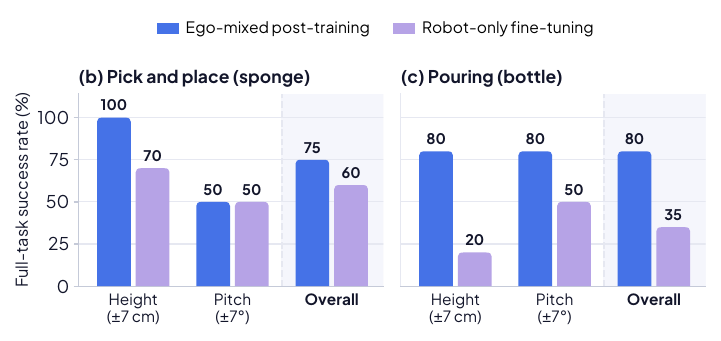}
  \end{minipage}
  \vspace{-2mm}
  \caption{Balanced ego-mixed post-training strengthens robustness to initial torso height and pitch perturbations. (a) Height ($\Delta h = \pm 7\,\text{centimeters}$) and pitch ($\Delta\theta = \pm 7^\circ$) shifts applied to the initial robot pose. (b, c) Full-task success rate (\%) by perturbation axis (10 trials per axis, 20 per task) on \emph{sponge pick-and-place} and \emph{bottle pouring}; combined success rises from 47.5\% to 77.5\%.}
  \label{fig:pose-perturb}
\end{figure}

\textbf{A 1:1 mixture gives the highest success among the ratios tested.}
As shown in Fig.~\ref{fig:ablation-posttrain}, continuing to use egocentric data improves the post-trained policy, and the gain varies with the mixture ratio. Among the ratios tested, both task families reach their highest success rate at 1:1. On \emph{pick and place}, success rises from 44\% with robot data alone to 84\%. Raising the share of egocentric data further does not bring additional gain. At 5:1, \emph{pick and place} success falls to 36\%, below the robot-only baseline. Introducing egocentric demonstrations during post-training therefore still requires enough robot data for the policy to learn the control of the specific embodiment.

To see whether this improvement extends to different initial robot poses, we further vary the initial torso height by $\pm 7\,\text{centimeters}$ and the pitch by $\pm 7^\circ$ on \emph{sponge pick-and-place} and \emph{bottle pouring}. These perturbations change both the camera viewpoint and the relative position of the robot and the manipulated objects. We compare the model post-trained with a 1:1 ego-mixed ratio against the model post-trained on robot data alone, with ten trials per task under each type of perturbation.

As shown in Fig.~\ref{fig:pose-perturb}, under these pose perturbations, ego-mixed post-training raises overall task success from 47.5\% to 77.5\%. \emph{Pick and place} rises from 60\% to 75\%, and \emph{pouring} rises from 35\% to 80\%. These results show that the role of egocentric data extends into task post-training. For the egocentric videos in this experiment that match the robot demonstrations, a suitable mixture improves task performance in the standard setting and makes the policy more robust to changes in the initial pose.
\section{Discussion and Future Work}
\label{sec:conclusion}

In this work, we investigated how large-scale egocentric human data can be used to train vision-language-action models. We introduced EgoCraft, which pre-trains on more than 100K hours of egocentric human data by jointly learning action prediction, future visual prediction, and embodied question answering. As the pre-training scale grows, EgoCraft completes a more diverse set of zero-shot manipulation tasks and, after post-training, shows higher data efficiency together with stronger dexterous manipulation and long-horizon execution.

Egocentric human video provides several complementary supervisory signals for robot learning. Recovering accurate action trajectories from human video remains challenging, yet future visual prediction lets the model use the large body of video that lacks reliable action labels, and embodied question answering further improves instruction following when robot demonstrations are scarce. The value of human data also extends beyond pre-training. When fine-tuning on a specific task, continuing to include related human demonstrations further raises success rate and robustness to changes in the initial pose.

Several limitations remain. Embodiment differences between humans and robots still make fine manipulation skills difficult to transfer. In our experiments, for example, a finer-grained human-hand representation reduced downstream dexterous manipulation performance. How much of this effect comes from errors in human hand-pose estimation, and how much from kinematic differences between human hands and robotic dexterous hands, is still unclear. More accurate action recovery, and action representations that better describe hand--object interaction, may improve the transfer of these skills. How to balance data scale, diversity, and supervision quality, and how these factors interact as model scale and the amount of robot data change, remain open questions. We hope this work offers a reference for further study of robot pre-training from large-scale human experience.

\Needspace{265pt}
\MakeReportContributors
\clearpage
\addtolength{\bibsep}{1.2pt}
\bibliographystyle{unsrtnat}
\bibliography{references}

@inproceedings{rt1_2023,
  title     = {{RT-1}: Robotics Transformer for Real-World Control at Scale},
  author    = {Anthony Brohan and Noah Brown and Justice Carbajal and Yevgen Chebotar and Joseph Dabis and Chelsea Finn and Keerthana Gopalakrishnan and Karol Hausman and Alex Herzog and Jasmine Hsu and others},
  booktitle = {Robotics: Science and Systems (RSS)},
  year      = {2023},
  eprint    = {2212.06817},
  archivePrefix = {arXiv},
  url       = {https://arxiv.org/abs/2212.06817}
}

@inproceedings{oxe_2024,
  title     = {Open {X}-Embodiment: Robotic Learning Datasets and {RT-X} Models},
  author    = {{Open X-Embodiment Collaboration} and Abby O'Neill and Abdul Rehman and Abhinav Gupta and Abhiram Maddukuri and Abhishek Gupta and Abhishek Padalkar and Abraham Lee and Acorn Pooley and Agrim Gupta and others},
  booktitle = {IEEE International Conference on Robotics and Automation (ICRA)},
  year      = {2024},
  eprint    = {2310.08864},
  archivePrefix = {arXiv},
  url       = {https://arxiv.org/abs/2310.08864}
}

@inproceedings{droid_2024,
  title     = {{DROID}: A Large-Scale In-The-Wild Robot Manipulation Dataset},
  author    = {Alexander Khazatsky and Karl Pertsch and Suraj Nair and Ashwin Balakrishna and Sudeep Dasari and Siddharth Karamcheti and Soroush Nasiriany and Mohan Kumar Srirama and Lawrence Yunliang Chen and Kirsty Ellis and others},
  booktitle = {Robotics: Science and Systems (RSS)},
  year      = {2024},
  eprint    = {2403.12945},
  archivePrefix = {arXiv},
  url       = {https://arxiv.org/abs/2403.12945}
}

@inproceedings{octo_2024,
  title     = {Octo: An Open-Source Generalist Robot Policy},
  author    = {{Octo Model Team} and Dibya Ghosh and Homer Walke and Karl Pertsch and Kevin Black and Oier Mees and Sudeep Dasari and Joey Hejna and Tobias Kreiman and Charles Xu and others},
  booktitle = {Robotics: Science and Systems (RSS)},
  year      = {2024},
  eprint    = {2405.12213},
  archivePrefix = {arXiv},
  url       = {https://arxiv.org/abs/2405.12213}
}

@inproceedings{diffusion_policy_2023,
  title     = {Diffusion Policy: Visuomotor Policy Learning via Action Diffusion},
  author    = {Cheng Chi and Siyuan Feng and Yilun Du and Zhenjia Xu and Eric Cousineau and Benjamin CM Burchfiel and Shuran Song},
  booktitle = {Robotics: Science and Systems (RSS)},
  year      = {2023},
  eprint    = {2303.04137},
  archivePrefix = {arXiv},
  url       = {https://www.roboticsproceedings.org/rss19/p026.html},
  doi       = {10.15607/RSS.2023.XIX.026}
}

@inproceedings{rdt1b_2025,
  title     = {{RDT-1B}: a Diffusion Foundation Model for Bimanual Manipulation},
  author    = {Liu, Songming and Wu, Lingxuan and Li, Bangguo and Tan, Hengkai and Chen, Huayu and Wang, Zhengyi and Xu, Ke and Su, Hang and Zhu, Jun},
  booktitle = {International Conference on Learning Representations (ICLR)},
  year      = {2025}
}

@article{pi0_2024,
  title   = {$\pi_0$: A Vision-Language-Action Flow Model for General Robot Control},
  author    = {Kevin Black and Noah Brown and Danny Driess and Adnan Esmail and Michael Equi and Chelsea Finn and Niccolo Fusai and Lachy Groom and Karol Hausman and Brian Ichter and others},
  journal = {arXiv preprint arXiv:2410.24164},
  year    = {2024},
  eprint    = {2410.24164},
  archivePrefix = {arXiv},
  url       = {https://arxiv.org/abs/2410.24164}
}

@article{grootn1_2025,
  title   = {{GR00T N1}: An Open Foundation Model for Generalist Humanoid Robots},
  author    = {{NVIDIA} and Johan Bjorck and Fernando Casta{\~n}eda and Nikita Cherniadev and Xingye Da and Runyu Ding and Linxi "Jim" Fan and Yu Fang and Dieter Fox and Fengyuan Hu and others},
  journal = {arXiv preprint arXiv:2503.14734},
  year    = {2025},
  eprint    = {2503.14734},
  archivePrefix = {arXiv},
  url       = {https://arxiv.org/abs/2503.14734}
}

@article{pi05_2025,
  title   = {$\pi_{0.5}$: a Vision-Language-Action Model with Open-World Generalization},
  author    = {{Physical Intelligence} and Kevin Black and Noah Brown and James Darpinian and Karan Dhabalia and Danny Driess and Adnan Esmail and Michael Equi and Chelsea Finn and Niccolo Fusai and others},
  journal = {arXiv preprint arXiv:2504.16054},
  year    = {2025},
  eprint    = {2504.16054},
  archivePrefix = {arXiv},
  url       = {https://arxiv.org/abs/2504.16054}
}

@inproceedings{gr1_2024,
  title     = {Unleashing Large-Scale Video Generative Pre-training for Visual Robot Manipulation},
  author    = {Hongtao Wu and Ya Jing and Chilam Cheang and Guangzeng Chen and Jiafeng Xu and Xinghang Li and Minghuan Liu and Hang Li and Tao Kong},
  booktitle = {International Conference on Learning Representations (ICLR)},
  year      = {2024},
  eprint    = {2312.13139},
  archivePrefix = {arXiv},
  url       = {https://arxiv.org/abs/2312.13139}
}

@article{gr2_2024,
  title   = {{GR-2}: A Generative Video-Language-Action Model with Web-Scale Knowledge for Robot Manipulation},
  author    = {Chi-Lam Cheang and Guangzeng Chen and Ya Jing and Tao Kong and Hang Li and Yifeng Li and Yuxiao Liu and Hongtao Wu and Jiafeng Xu and Yichu Yang and others},
  journal = {arXiv preprint arXiv:2410.06158},
  year    = {2024},
  eprint    = {2410.06158},
  archivePrefix = {arXiv},
  url       = {https://arxiv.org/abs/2410.06158}
}

@article{epickitchens_2022,
  title   = {Rescaling Egocentric Vision: Collection, Pipeline and Challenges for {EPIC-KITCHENS-100}},
  author    = {Dima Damen and Hazel Doughty and Giovanni Maria Farinella and Antonino Furnari and Evangelos Kazakos and Jian Ma and Davide Moltisanti and Jonathan Munro and Toby Perrett and Will Price and others},
  journal = {International Journal of Computer Vision (IJCV)},
  volume  = {130},
  pages   = {33--55},
  year    = {2022},
  eprint    = {2006.13256},
  archivePrefix = {arXiv},
  url       = {https://arxiv.org/abs/2006.13256}
}

@inproceedings{ego4d_2022,
  title     = {{Ego4D}: Around the World in 3,000 Hours of Egocentric Video},
  author    = {Kristen Grauman and Andrew Westbury and Eugene Byrne and Zachary Chavis and Antonino Furnari and Rohit Girdhar and Jackson Hamburger and Hao Jiang and Miao Liu and Xingyu Liu and others},
  booktitle = {IEEE/CVF Conference on Computer Vision and Pattern Recognition (CVPR)},
  year      = {2022},
  eprint    = {2110.07058},
  archivePrefix = {arXiv},
  url       = {https://arxiv.org/abs/2110.07058}
}

@inproceedings{egoexo4d_2024,
  title     = {{Ego-Exo4D}: Understanding Skilled Human Activity from First- and Third-Person Perspectives},
  author    = {Kristen Grauman and Andrew Westbury and Lorenzo Torresani and Kris Kitani and Jitendra Malik and Triantafyllos Afouras and Kumar Ashutosh and Vijay Baiyya and Siddhant Bansal and Bikram Boote and others},
  booktitle = {IEEE/CVF Conference on Computer Vision and Pattern Recognition (CVPR)},
  year      = {2024},
  eprint    = {2311.18259},
  archivePrefix = {arXiv},
  url       = {https://arxiv.org/abs/2311.18259}
}

@inproceedings{r3m_2022,
  title     = {{R3M}: A Universal Visual Representation for Robot Manipulation},
  author    = {Suraj Nair and Aravind Rajeswaran and Vikash Kumar and Chelsea Finn and Abhinav Gupta},
  booktitle = {Conference on Robot Learning (CoRL)},
  year      = {2022},
  eprint    = {2203.12601},
  archivePrefix = {arXiv},
  url       = {https://arxiv.org/abs/2203.12601}
}

@inproceedings{vip_2023,
  title     = {{VIP}: Towards Universal Visual Reward and Representation via Value-Implicit Pre-Training},
  author    = {Yecheng Jason Ma and Shagun Sodhani and Dinesh Jayaraman and Osbert Bastani and Vikash Kumar and Amy Zhang},
  booktitle = {International Conference on Learning Representations (ICLR)},
  year      = {2023},
  eprint    = {2210.00030},
  archivePrefix = {arXiv},
  url       = {https://arxiv.org/abs/2210.00030}
}

@article{lapa2024,
  title   = {Latent Action Pretraining from Videos},
  author    = {Seonghyeon Ye and Joel Jang and Byeongguk Jeon and Sejune Joo and Jianwei Yang and Baolin Peng and Ajay Mandlekar and Reuben Tan and Yu-Wei Chao and Bill Yuchen Lin and others},
  journal = {arXiv preprint arXiv:2410.11758},
  year    = {2024},
  eprint    = {2410.11758},
  archivePrefix = {arXiv},
  url       = {https://arxiv.org/abs/2410.11758}
}

@article{egomimic2024,
  title   = {{EgoMimic}: Scaling Imitation Learning via Egocentric Video},
  author    = {Simar Kareer and Dhruv Patel and Ryan Punamiya and Pranay Mathur and Shuo Cheng and Chen Wang and Judy Hoffman and Danfei Xu},
  journal = {arXiv preprint arXiv:2410.24221},
  year    = {2024},
  eprint    = {2410.24221},
  archivePrefix = {arXiv},
  url       = {https://arxiv.org/abs/2410.24221}
}

@article{egoscale2026,
  title   = {{EgoScale}: Scaling Dexterous Manipulation with Diverse Egocentric Human Data},
  author    = {Ruijie Zheng and Dantong Niu and Yuqi Xie and Jing Wang and Mengda Xu and Yunfan Jiang and Fernando Casta{\~n}eda and Fengyuan Hu and You Liang Tan and Letian Fu and others},
  journal = {arXiv preprint arXiv:2602.16710},
  year    = {2026},
  eprint    = {2602.16710},
  archivePrefix = {arXiv},
  url       = {https://arxiv.org/abs/2602.16710}
}

@article{openhumanwam2026,
  title   = {{Open-HumanWAM}: An Open Recipe for Scaling Human and Robot Experience for Embodied Foundation Models},
  author    = {Juncheng Ma and Jiaxin Li and Jiankai Tu and Bo Liang and Guodong Lv and Yufan Deng and Junzhe Tang and Liangzhu Yang and Chen Bian and Shukai Gong and others},
  journal = {arXiv preprint arXiv:2611.06817},
  year    = {2026},
  eprint    = {2611.06817},
  archivePrefix = {arXiv},
  url       = {https://arxiv.org/abs/2611.06817}
}

@article{geniesim_2026,
  title     = {{Genie Sim 3.0}: A High-Fidelity Comprehensive Simulation Platform for Humanoid Robot},
  author    = {Chenghao Yin and Da Huang and Di Yang and Jichao Wang and Nanshu Zhao and Chen Xu and Wenjun Sun and Linjie Hou and Zhijun Li and Junhui Wu and Zhaobo Liu and Zhen Xiao and Sheng Zhang and Lei Bao and Rui Feng and Zhenquan Pang and Jiayu Li and Qian Wang and Maoqing Yao},
  journal   = {arXiv preprint arXiv:2601.02078},
  year      = {2026},
  eprint    = {2601.02078},
  archivePrefix = {arXiv},
  url       = {https://arxiv.org/abs/2601.02078}
}

@article{wang2026openwam,
  title = {{OpenWAM}: An Open, Modular Exploration Towards Systematic World-Action Model Pretraining},
  author = {Yuran Wang and Siqiao Huang and Mingleyang Li and Chenhao Zhang and Jiaqi Liang and Weiyang Jin and Yue Chen and Xuemin Chi and Donghao Zhou and Qize Yu and Yu-Kai Wang and Yuhan Rui and Shenzhe Yao and Zhen Yuan and Zhenhao Shen and Kefei Zhu and Zijie Zhu and Ning Gao and Xiaowei Chi and Guanqi He and Shanghang Zhang and Hao Dong and Lin Shao and Hang Zhao},
  journal = {arXiv preprint arXiv:2609.07398},
  year = {2026},
  eprint = {2609.07398},
  archivePrefix = {arXiv},
  url = {https://arxiv.org/abs/2609.07398}
}

@inproceedings{robocasa365_2026,
  title = {{RoboCasa365: A Large-Scale Simulation Framework for Training and Benchmarking Generalist Robots}},
  author = {Nasiriany, Soroush and Nasiriany, Sep and Maddukuri, Abhiram and Zhu, Yuke},
  booktitle = {International Conference on Learning Representations},
  volume = {2026},
  pages = {98643--98667},
  year = {2026},
  eprint = {2603.04356},
  archivePrefix = {arXiv},
  primaryClass = {cs.RO},
  url = {https://proceedings.iclr.cc/paper_files/paper/2026/hash/a05003fdb1e9562ab0c0a9719ea4de10-Abstract-Conference.html},
}

@inproceedings{soma_2026,
  title = {{Spatial Memory for Out-of-Vision Manipulation in Vision-Language-Action}},
  author = {Li, Pengteng and Guo, Weiyu and Zhang, He and Cai, Tiefu and He, Xiao and Guo, Yandong and Xiong, Hui},
  booktitle = {Proceedings of the 43rd International Conference on Machine Learning},
  volume = {306},
  series = {Proceedings of Machine Learning Research},
  pages = {67119--67142},
  year = {2026},
  publisher = {PMLR},
  eprint = {2605.22283},
  archivePrefix = {arXiv},
  primaryClass = {cs.RO},
  url = {https://proceedings.mlr.press/v306/li26ay.html},
}

@inproceedings{lda1b_2026,
  title = {{LDA-1B: Scaling Latent Dynamics Action Model via Universal Embodied Data Ingestion}},
  author = {Jiangran Lyu and Kai Liu and Xuheng Zhang and Haoran Liao and Yusen Feng and Wenxuan Zhu and Tingrui Shen and Jiayi Chen and Jiazhao Zhang and Yifei Dong and Wenbo Cui and Senmao Qi and Shuo Wang and Yixin Zheng and Mi Yan and Xuesong Shi and Haoran Li and Dongbin Zhao and Ming-Yu Liu and Zhizheng Zhang and Li Yi and Yizhou Wang and He Wang},
  booktitle = {Proceedings of Robotics: Science and Systems},
  year = {2026},
  address = {Sydney, Australia},
  month = {July},
  doi = {10.15607/RSS.2026.XXII.210},
  eprint = {2602.12215},
  archivePrefix = {arXiv},
  primaryClass = {cs.RO},
  url = {https://roboticsproceedings.org/rss22/p210.html},
}

@inproceedings{corevla_2026,
  title = {{CoRE-VLA: Towards Scalable and Robust Vision-Language-Action Modeling via Conditional Routing of Experts}},
  author = {Haozhe Zhang and Sixian Li and Yifei Zhang and Zezheng Huai and Hao Chen and Chunhua Shen and Jingjing Gong and Xipeng Qiu},
  booktitle = {Conference on Robot Learning},
  year = {2026},
  eprint = {2607.03693},
  archivePrefix = {arXiv},
  primaryClass = {cs.RO},
  url = {https://arxiv.org/abs/2607.03693},
}

@inproceedings{intentvla_2026,
  title = {{IntentVLA: Short-Horizon Intent Modeling for Aliased Robot Manipulation}},
  author = {Lian, Shijie and Yu, Bin and Lin, Xiaopeng and Shen, Zhaolong and Yang, Laurence Tianruo and Jin, Yurun and Liu, Haishan and Wu, Changti and Yuan, Hang and Huang, Cong and Chen, Kai},
  booktitle = {Proceedings of the 2026 Conference on Empirical Methods in Natural Language Processing},
  pages = {5292--5310},
  year = {2026},
  publisher = {Association for Computational Linguistics},
  address = {Budapest, Hungary},
  month = {October},
  doi = {10.18653/2026.emnlp-main.230},
  eprint = {2605.14712},
  archivePrefix = {arXiv},
  primaryClass = {cs.RO},
  url = {https://aclanthology.org/2026.emnlp-main.230/},
}

@article{abotm0_2026,
  title = {{ABot-M0: VLA Foundation Model for Robotic Manipulation with Action Manifold Learning}},
  author = {Yandan Yang and Shuang Zeng and Tong Lin and Xinyuan Chang and Dekang Qi and Junjin Xiao and Haoyun Liu and Ronghan Chen and Yuzhi Chen and Dongjie Huo and Feng Xiong and Xing Wei and Zhiheng Ma and Mu Xu},
  journal = {arXiv preprint arXiv:2602.11236},
  year = {2026},
  eprint = {2602.11236},
  archivePrefix = {arXiv},
  primaryClass = {cs.CV},
  url = {https://arxiv.org/abs/2602.11236},
}

@article{joyaira_2026,
  title = {{JoyAI-RA 0.1: A Foundation Model for Robotic Autonomy}},
  author = {Tianle Zhang and Zhihao Yuan and Dafeng Chi and Peidong Liu and Dongwei Li and Kejun Hu and Likui Zhang and Junnan Nie and Ziming Wei and Zengjue Chen and Yili Tang and Jiayi Li and Zhiyuan Xiang and Mingyang Li and Tianci Luo and Hanwen Wan and Ao Li and Linbo Zhai and Zhihao Zhan and Xiaodong Bai and Jiakun Cai and Peng Cao and Kangliang Chen and Siang Chen and Yixiang Dai and Shuai Di and Yicheng Gong and Chenguang Gui and Yucheng Guo and Peng Hao and Qingrong He and Haoyang Huang and Kunrui Huang and Zhixuan Huang and Shibo Jin and Yixiang Jin and Anson Li and Dongjiang Li and Jiawei Li and Ruodai Li and Yihang Li and Yuzhen Li and Jiaming Liang and Fangsheng Liu and Jing Long and Mingxi Luo and Xing Pan and Hui Shen and Xiaomeng Tian and Daming Wang and Song Wang and Junwu Xiong and Hang Xu and Wanting Xu and Zhengcheng Yu and He Zhang and Jiyao Zhang and Lin Zhao and Chen Zhou and Nan Duan and Yuzheng Zhuang and Liang Lin},
  journal = {arXiv preprint arXiv:2604.20100},
  year = {2026},
  eprint = {2604.20100},
  archivePrefix = {arXiv},
  primaryClass = {cs.RO},
  url = {https://arxiv.org/abs/2604.20100},
}

@article{aceego_2026,
  title = {{ACE-Ego-0: Unifying Egocentric Human and Robotic Data for VLA Pretraining}},
  author = {Hao Li and Ganlong Zhao and Yufei Liu and Haotian Hou and Guoquan Ye and Tongyan Fang and Chunxiao Liu and Siyuan Huang and Jianbo Liu and Xiaogang Wang and Hongsheng Li},
  journal = {arXiv preprint arXiv:2606.17200},
  year = {2026},
  eprint = {2606.17200},
  archivePrefix = {arXiv},
  primaryClass = {cs.RO},
  url = {https://arxiv.org/abs/2606.17200},
}

@article{wala_2026,
  title = {{WALA Learning Executable Latent Actions from Action-Labeled Demonstrations and Action-Free Videos}},
  author = {Jiahao Liu and Yupeng Zheng and Zhongpu Xia and Shuai Tian and Huangrui Li and Yuhang Zheng and Ning Ma and ShangQing Zhou and Xiaotian Liu and Jing Li and Yixian Li and Haoran Li and Dongbin Zhao},
  journal = {arXiv preprint arXiv:2607.11397},
  year = {2026},
  eprint = {2607.11397},
  archivePrefix = {arXiv},
  primaryClass = {cs.RO},
  url = {https://arxiv.org/abs/2607.11397},
}

@article{cfwam_2026,
  title = {{From World Models to World Action Models: Rethinking Next-State Prediction}},
  author = {Tingyu Yuan and Ziming Ji and Biaoliang Guan and Wen Ye and Wenrui Tian and Zhaopeng Gu and Feihong Zhang and Xu Yang and Yan Huang and Zhaowen Li and Chaoyang Zhao and Jinqiao Wang},
  journal = {arXiv preprint arXiv:2609.34414},
  year = {2026},
  eprint = {2609.34414},
  archivePrefix = {arXiv},
  primaryClass = {cs.RO},
  url = {https://arxiv.org/abs/2609.34414},
}

@article{worldbridge_2026,
  title = {{WorldBridge: Bridging Video and Action for Task Generalization in World Action Models}},
  author = {Jun Cen and Yubo Guo and Hao Li and Liangkai Li and Yaoxu Lyu and Meng Wei and Zeqi Xiao and Sizhe Yang and Yuqiang Yang and Yifan Ye and Shanghang Zhang and Duo Zheng},
  journal = {arXiv preprint arXiv:2610.40748},
  year = {2026},
  eprint = {2610.40748},
  archivePrefix = {arXiv},
  primaryClass = {cs.RO},
  url = {https://arxiv.org/abs/2610.40748},
}

@article{r2wam_2026,
  title = {{What Visual Representations Do World Action Models Need?}},
  author = {Kai Liu and Jiangran Lyu and Tingyu Deng and Yixin Zheng and Jingtian Wan and Wenbo Cui and Mi Yan and Yizhou Zhou and Haoran Li and Dongbin Zhao and Zhizheng Zhang and He Wang},
  journal = {arXiv preprint arXiv:2610.13024},
  year = {2026},
  eprint = {2610.13024},
  archivePrefix = {arXiv},
  primaryClass = {cs.CV},
  url = {https://arxiv.org/abs/2610.13024},
}

@inproceedings{gigaworldpolicy_2026,
  title = {{GigaWorld-Policy: An Efficient Action-Centered World--Action Model}},
  author = {Ni, Chaojun and Zhou, Xinyu and Zhou, Yukun and Liu, Jingyu and Wang, Xiaofeng and Zhu, Zheng and Wang, Yang and Deng, Qiuping and Ye, Yun and Li, Hao and Liu, Zhichao and Lv, Jindi and Wang, Boyuan and Zhao, Guosheng and Huang, Guan and Cao, Min and Mei, Wenjun},
  booktitle = {European Conference on Computer Vision},
  pages = {315--333},
  year = {2026},
  organization = {Springer},
  doi = {10.1007/978-3-032-37553-7_18},
  eprint = {2603.17240},
  archivePrefix = {arXiv},
  primaryClass = {cs.CV},
  url = {https://link.springer.com/chapter/10.1007/978-3-032-37553-7_18},
}

@article{abotm05_2026,
  title = {{ABot-M0.5: Unified Mobility-and-Manipulation World Action Model}},
  author = {Ronghan Chen and Yandan Yang and Zuojin Tang and Dongjie Huo and Tong Lin and Haoning Wu and Haoyun Liu and Yuzhi Chen and Lulu Zheng and Botai Yuan and Tianlun Li and Mingxin Wang and Dekang Qi and Bin Hu and Wei Mei and Yuze Xuan and Haolong Yang and Yanqing Zhu and Mu Xu and Zhiheng Ma and Xinyuan Chang},
  journal = {arXiv preprint arXiv:2607.00678},
  year = {2026},
  eprint = {2607.00678},
  archivePrefix = {arXiv},
  primaryClass = {cs.CV},
  url = {https://arxiv.org/abs/2607.00678},
}

@article{patchwam_2026,
  title = {{An Action Is Worth One Patch: Unified World-Action Modeling with PatchWAM}},
  author = {Tianheng Wang and Zhou Xie and Heng Jia and Jianhua Xu and Tong Zhang and Kaicheng Yu},
  journal = {arXiv preprint arXiv:2609.25961},
  year = {2026},
  eprint = {2609.25961},
  archivePrefix = {arXiv},
  primaryClass = {cs.RO},
  url = {https://arxiv.org/abs/2609.25961},
}

@article{prowam_2026,
  title = {{World Action Modeling with Progressive Visual Planning}},
  author = {Fei Zhang and Zhaochong An and Duncan Frost and Yikai Wang and Pengfei Liu and Ya Zhang and Michal Drozdzal and Amir Bar},
  journal = {arXiv preprint arXiv:2610.02508},
  year = {2026},
  eprint = {2610.02508},
  archivePrefix = {arXiv},
  primaryClass = {cs.AI},
  url = {https://arxiv.org/abs/2610.02508},
}

@article{meituanrobotics_2026,
  title = {{Meituan-Robotics-0: A Vision-Language-Action Foundation Model for Desktop Manipulation}},
  author = {{Meituan Robotics Team} and Caicheng Wang and Chen Zhao and Chengpeng Jin and Duo Xu and Fengjiao Chen and Guanglu Wan and Heqing Yang and Jia Wang and Jiacong Zhou and Jie Hu and Jiyuan Ru and Lingfeng Zhang and Linjiang Huang and Manyuan Zhang and Ningchu Liu and Shijie Zhou and Si Liu and Shuo Li and Tianyi Zhang and Xi Zhang and Xin Chen and Xuezhi Cao and Xunliang Cai and Yanbin Zeng and Yang Yang and Yang Yi and Yanli Tan and Yifu Xu and Yimeng Jia and Yuchen Tang and Yuchen Xie and Yuxiang Zheng and Zerwei Chng and Zilong Huang and Zipeng Ye and Ziyuan Qin and Ziqin Wang},
  journal = {arXiv preprint arXiv:2611.08577},
  year = {2026},
  eprint = {2611.08577},
  archivePrefix = {arXiv},
  primaryClass = {cs.RO},
  url = {https://arxiv.org/abs/2611.08577},
}

@article{xiaomirobotics_2026,
  title = {{Xiaomi-Robotics-1: Scaling Vision-Language-Action Models with over 100K Hours of Real-World Trajectories}},
  author = {{Xiaomi Robotics Team} and Jun Guo and Piaopiao Jin and Jason Li and Peiyan Li and Yingyan Li and Futeng Liu and Wanli Peng and Optimus Qin and Yifei Su and Nan Sun and Qiao Sun and Runze Suo and Heyun Wang and Yunhong Wang and Rujie Wu and Caoyu Xia and Lina Zhang and Jack Zhao and Guoliang Chen and Wenlong Chen and Xinze He and Bin Li and Qing Li and Zhuorong Li and Heng Qu and Wenxuan Song and Diyun Xiang and Yifan Xie and Peiran Xu and Hangjun Ye and Wen Ye and Han Zhao and Quanyun Zhou},
  journal = {arXiv preprint arXiv:2607.15330},
  year = {2026},
  eprint = {2607.15330},
  archivePrefix = {arXiv},
  primaryClass = {cs.RO},
  url = {https://arxiv.org/abs/2607.15330},
}

@inproceedings{egodex_2025,
  title = {{EgoDex: Learning Dexterous Manipulation from Large-Scale Egocentric Video}},
  author = {Hoque, Ryan and Huang, Peide and Yoon, David and Sivapurapu, Mouli and Zhang, Jian},
  booktitle = {International Conference on Learning Representations},
  volume = {2026},
  pages = {4218--4237},
  year = {2026},
  eprint = {2505.11709},
  archivePrefix = {arXiv},
  primaryClass = {cs.CV},
  url = {https://proceedings.iclr.cc/paper_files/paper/2026/hash/07fcc6e2b89439d3ee5ab60939aaa6a0-Abstract-Conference.html},
}

@inproceedings{bridgev2_2023,
  title = {{BridgeData V2: A Dataset for Robot Learning at Scale}},
  author = {Walke, Homer Rich and Black, Kevin and Zhao, Tony Z. and Vuong, Quan and Zheng, Chongyi and Hansen-Estruch, Philippe and He, Andre Wang and Myers, Vivek and Kim, Moo Jin and Du, Max and Lee, Abraham and Fang, Kuan and Finn, Chelsea and Levine, Sergey},
  booktitle = {Proceedings of The 7th Conference on Robot Learning},
  volume = {229},
  series = {Proceedings of Machine Learning Research},
  pages = {1723--1736},
  year = {2023},
  publisher = {PMLR},
  eprint = {2308.12952},
  archivePrefix = {arXiv},
  primaryClass = {cs.RO},
  url = {https://proceedings.mlr.press/v229/walke23a.html},
}

@inproceedings{libero_2023,
  title = {{LIBERO: Benchmarking Knowledge Transfer for Lifelong Robot Learning}},
  author = {Liu, Bo and Zhu, Yifeng and Gao, Chongkai and Feng, Yihao and Liu, Qiang and Zhu, Yuke and Stone, Peter},
  booktitle = {Advances in Neural Information Processing Systems},
  volume = {36},
  pages = {44776--44791},
  year = {2023},
  publisher = {Curran Associates, Inc.},
  doi = {10.52202/075280-1939},
  eprint = {2306.03310},
  archivePrefix = {arXiv},
  primaryClass = {cs.AI},
  url = {https://proceedings.neurips.cc/paper_files/paper/2023/file/8c3c666820ea055a77726d66fc7d447f-Paper-Datasets_and_Benchmarks.pdf},
}

@inproceedings{robocasa_2024,
  title = {{RoboCasa: Large-Scale Simulation of Household Tasks for Generalist Robots}},
  author = {Soroush Nasiriany AND Abhiram Maddukuri AND Lance Zhang AND Adeet Parikh AND Aaron Lo AND Abhishek Joshi AND Ajay Mandlekar AND Yuke Zhu},
  booktitle = {Proceedings of Robotics: Science and Systems},
  year = {2024},
  address = {Delft, Netherlands},
  month = {July},
  doi = {10.15607/RSS.2024.XX.050},
  url = {https://roboticsproceedings.org/rss20/p050.html},
}

@article{agibotworld2025,
  title   = {{AgiBot World Colosseo}: A Large-Scale Manipulation Platform for Scalable and Intelligent Embodied Systems},
  author  = {{AgiBot World Contributors}},
  journal = {arXiv preprint arXiv:2503.06669},
  year    = {2025},
  eprint  = {2503.06669},
  archivePrefix = {arXiv},
  url     = {https://arxiv.org/abs/2503.06669}
}

@inproceedings{umi_2024,
  title     = {Universal Manipulation Interface: In-The-Wild Robot Teaching Without In-The-Wild Robots},
  author    = {Cheng Chi and Zhenjia Xu and Chuer Pan and Eric Cousineau and Benjamin Burchfiel and Siyuan Feng and Russ Tedrake and Shuran Song},
  booktitle = {Robotics: Science and Systems (RSS)},
  year      = {2024},
  eprint    = {2402.10329},
  archivePrefix = {arXiv},
  url       = {https://arxiv.org/abs/2402.10329}
}

@article{humannet2026,
  title   = {{HumanNet}: Scaling Human-Centric Video Learning to One Million Hours},
  author  = {Yufan Deng and Daquan Zhou},
  journal = {arXiv preprint arXiv:2605.06747},
  year    = {2026},
  eprint  = {2605.06747},
  archivePrefix = {arXiv},
  url     = {https://arxiv.org/abs/2605.06747}
}

@article{egovla_2025,
  title   = {{EgoVLA}: Learning Vision-Language-Action Models from Egocentric Human Videos},
  author  = {R. Yang and Q. Yu and Y. Wu and R. Yan and B. Li and A.-C. Cheng and X. Zou and Y. Fang and X. Cheng and R.-Z. Qiu and others},
  journal = {arXiv preprint arXiv:2507.12440},
  year    = {2025},
  eprint  = {2507.12440},
  archivePrefix = {arXiv},
  url     = {https://arxiv.org/abs/2507.12440}
}

@article{physbrain_2025,
  title   = {{PhysBrain}: Human Egocentric Data as a Bridge from Vision Language Models to Physical Intelligence},
  author  = {Xiaopeng Lin and Shijie Lian and Bin Yu and Ruoqi Yang and Zhaolong Shen and Changti Wu and Yuzhuo Miao and Yurun Jin and Yukun Shi and Jiyan He and Cong Huang and Bojun Cheng and Kai Chen},
  journal = {arXiv preprint arXiv:2512.16793},
  year    = {2025},
  eprint  = {2512.16793},
  archivePrefix = {arXiv},
  url     = {https://arxiv.org/abs/2512.16793}
}

@article{physbrain15_2026,
  title   = {{PhysBrain 1.5}: From Vision-Language Models to Physical Foundation Models},
  author  = {{DeepCybo Team} and others},
  journal = {arXiv preprint arXiv:2609.14973},
  year    = {2026},
  eprint  = {2609.14973},
  archivePrefix = {arXiv},
  url     = {https://arxiv.org/abs/2609.14973}
}

@article{humanego_2026,
  title   = {{HumanEgo}: Zero-Shot Robot Learning from Minutes of Human Egocentric Videos},
  author  = {Zhi Wang and Botao He and Kelin Yu and Seungjae Lee and Ruohan Gao and Furong Huang and Yiannis Aloimonos},
  journal = {arXiv preprint arXiv:2605.24934},
  year    = {2026},
  eprint  = {2605.24934},
  archivePrefix = {arXiv},
  url     = {https://arxiv.org/abs/2605.24934}
}

@article{humanscale2026,
  title   = {{HumanScale}: Egocentric Human Video Can Outperform Real-Robot Data for Embodied Pretraining},
  author  = {Juncheng Ma and Jianxin Bi and Yufan Deng and Xuanran Zhai and Kewei Zhang and Ye Huang and Bo Liang and Shukai Gong and Jiankai Tu and Xiaotian Tang and others},
  journal = {arXiv preprint arXiv:2606.20521},
  year    = {2026},
  eprint  = {2606.20521},
  archivePrefix = {arXiv},
  url     = {https://arxiv.org/abs/2606.20521}
}

@misc{dyna2_2026,
  title        = {{Dyna-2}: A 1-Million-Hour Scaling Law for World-Action Models},
  author       = {{Dyna Robotics}},
  year         = {2026},
  howpublished = {Technical Report},
  url          = {https://www.dyna.co/dyna-2}
}

@article{ego4wam2026,
  title   = {{Ego4WAM}: What Matters When Scaling Egocentric Human Data for Robot Learning?},
  author  = {Zhihao Sun and Liu Liu and Xinjiang Wang and Haoyi Jiang and Wei Feng and Huiqiang Zhang and Xiaosong Jia and Zhizhong Su and Zuxuan Wu},
  journal = {arXiv preprint arXiv:2609.40341},
  year    = {2026},
  eprint  = {2609.40341},
  archivePrefix = {arXiv},
  url     = {https://arxiv.org/abs/2609.40341}
}

@article{orbslam3_2021,
  title   = {{ORB-SLAM3}: An Accurate Open-Source Library for Visual, Visual-Inertial, and Multi-Map {SLAM}},
  author  = {Carlos Campos and Richard Elvira and Juan J. G{\'o}mez Rodr{\'i}guez and Jos{\'e} M. M. Montiel and Juan D. Tard{\'o}s},
  journal = {IEEE Transactions on Robotics},
  volume  = {37},
  number  = {6},
  pages   = {1874--1890},
  year    = {2021},
  url     = {https://arxiv.org/abs/2007.11898}
}

@inproceedings{oneeuro_2012,
  title     = {1 {Euro} Filter: A Simple Speed-Based Low-Pass Filter for Noisy Input in Interactive Systems},
  author    = {G{\'e}ry Casiez and Nicolas Roussel and Daniel Vogel},
  booktitle = {Proceedings of the SIGCHI Conference on Human Factors in Computing Systems (CHI)},
  pages     = {2527--2530},
  year      = {2012},
  doi       = {10.1145/2207676.2208639}
}

@article{dinov3_2025,
  title   = {{DINOv3}},
  author  = {Oriane Sim{\'e}oni and Huy V. Vo and Maximilian Seitzer and Federico Baldassarre and Maxime Oquab and Cijo Jose and Vasil Khalidov and Marc Szafraniec and Seungeun Yi and Micha{\"e}l Ramamonjisoa and others},
  journal = {arXiv preprint arXiv:2508.10104},
  year    = {2025},
  eprint  = {2508.10104},
  archivePrefix = {arXiv},
  url     = {https://arxiv.org/abs/2508.10104}
}

@misc{qwen35_2026,
  title        = {{Qwen3.5}: Towards Native Multimodal Agents},
  author       = {{Qwen Team}},
  year         = {2026},
  month        = feb,
  howpublished = {Technical Report},
  url          = {https://qwen.ai/blog?id=qwen3.5}
}

@inproceedings{dit_2023,
  title     = {Scalable Diffusion Models with Transformers},
  author    = {William Peebles and Saining Xie},
  booktitle = {IEEE/CVF International Conference on Computer Vision (ICCV)},
  pages     = {4195--4205},
  year      = {2023},
  eprint    = {2212.09748},
  archivePrefix = {arXiv},
  url       = {https://arxiv.org/abs/2212.09748}
}

@inproceedings{flowmatching_2023,
  title     = {Flow Matching for Generative Modeling},
  author    = {Yaron Lipman and Ricky T. Q. Chen and Heli Ben-Hamu and Maximilian Nickel and Matt Le},
  booktitle = {International Conference on Learning Representations (ICLR)},
  year      = {2023},
  eprint    = {2210.02747},
  archivePrefix = {arXiv},
  url       = {https://arxiv.org/abs/2210.02747}
}

@article{egomint_2026,
  title   = {{Ego-MINT}: Learning Generalist Manipulation Policies from Ego-Centric Human and Robot Data},
  author  = {Renming Huang and Junxi Lai and Cewu Lu and Panpan Cai},
  journal = {arXiv preprint arXiv:2612.19892},
  year    = {2026},
  eprint  = {2612.19892},
  archivePrefix = {arXiv},
  url     = {https://arxiv.org/abs/2612.19892}
}

@article{hwm0_2026,
  title   = {{HWM-0} Technical Report: Scaling Robot Learning through Unified World Modeling},
  author  = {Xinjiang Wang and Xia Chen and Zhihao Sun and Taojun Ding and Wenhao Hu and Tingyang Xiao and Wei Feng and Yuhan Guo and Haoyi Jiang and Yu Zhong and Wenkang Hu and Jiawei Li and Yiwei Jin and Sicheng Yu and Mengao Zhao and Ziang Li and Chaodong Huang and Hongyu Xie and Xinjie Wang and Sen Wang and Mengchen Ma and Zihao Chen and Zhengmao Sun and Kun Wu and Haoran Wang and Jinchuan Zhang and Wei Xu and Ruigang Yang and Liu Liu and Zhizhong Su},
  journal = {arXiv preprint arXiv:2612.24933},
  year    = {2026},
  eprint  = {2612.24933},
  archivePrefix = {arXiv},
  url     = {https://arxiv.org/abs/2612.24933}
}

@article{lendhands_2026,
  title   = {Lend Me Your Hands: Exploring Egocentric-Only Pretraining of World Action Models},
  author  = {Kaiwen Song and Tenghui Wang and Kerui Ren and Yuping He and Jinkai Cui and Haoyu Guo and Chunhua Shen and Tao Lu and Junting Dong and Mulin Yu and Juyong Zhang},
  journal = {arXiv preprint arXiv:2612.15069},
  year    = {2026},
  eprint  = {2612.15069},
  archivePrefix = {arXiv},
  url     = {https://arxiv.org/abs/2612.15069}
}
\FloatBarrier
\appendix
\clearpage
\section{Embodied VQA Construction and Visualization}
\label{app:vqa-examples}

In this section, we detail the design, construction, and visualization of our embodied VQA corpus. We first motivate the question types through the perceptual requirements of manipulation, then detail the automated construction pipeline introduced in Sec.~\ref{sec:corpus-pipeline}. Finally, we report the corpus composition and present visualizations of all question types in Fig.~\ref{fig:vqa-scene-examples}--\ref{fig:vqa-motion-examples}.

\subsection{Designing Questions around Manipulation}
\label{app:vqa-design}

Intuitively, predicting even a short action chunk requires understanding the scene, identifying the intended interaction target, locating the acting hand, and determining its movement. To provide explicit supervision for these related judgments, we organize VQA into three complementary groups: \emph{scene understanding}, \emph{object grounding}, and \emph{hand position and motion}. Scene understanding establishes the visual context, object grounding resolves object descriptions to image locations, and the final group locates the hands and specifies their task-conditioned movement. Together, these groups cover 9 question types, with 5, 2, and 2 types, respectively.

\textbf{Scene understanding: what is present, and how is the scene organized?}
As shown in Fig.~\ref{fig:vqa-scene-examples}, \emph{object presence} lists visible object categories, descriptions, and counts, prioritizing objects being manipulated or lying close to the hands. This inventory provides the object references for four further types: \emph{relative depth} asks which of two objects is closer to the camera; \emph{spatial relations} asks where one object lies relative to another; \emph{counting} asks for the number of instances of a category; and \emph{attributes} asks about a visible property such as color or state. Therefore, these questions connect object recognition with the properties and relations needed to interpret a manipulation scene.

\textbf{Object grounding: which visible instance is the target?}
Knowing which objects are present does not yet specify where a referenced target lies in the image. Hence, we construct two grounding types that resolve object descriptions to bounding boxes. As shown in Fig.~\ref{fig:vqa-localization-examples}, \emph{category-level localization} asks for all visible instances of a named category, whereas \emph{referring localization} identifies instances through spatial or attribute descriptions. Together, these questions connect semantic recognition to the image locations of possible interaction targets.

\textbf{Hand position and motion: where is the hand, and how should it move?}
Beyond locating objects, manipulation requires relating the intended interaction to the acting hand. Accordingly, \emph{wrist position} asks for the current left and right wrist centers, visualized in Fig.~\ref{fig:vqa-motion-examples}(a). Building on this spatial reference, as presented in Fig.~\ref{fig:vqa-motion-examples}(b), \emph{instruction-conditioned wrist direction} asks which candidate arrow matches a specified wrist's net displacement over the next second, given the current view and a subtask instruction. Thus, these questions connect current hand localization with instruction-conditioned motion prediction.

\subsection{Automated Construction Pipeline}
\label{app:vqa-construction}

\begin{figure}[t]
  \centering
  \includegraphics[width=\linewidth]{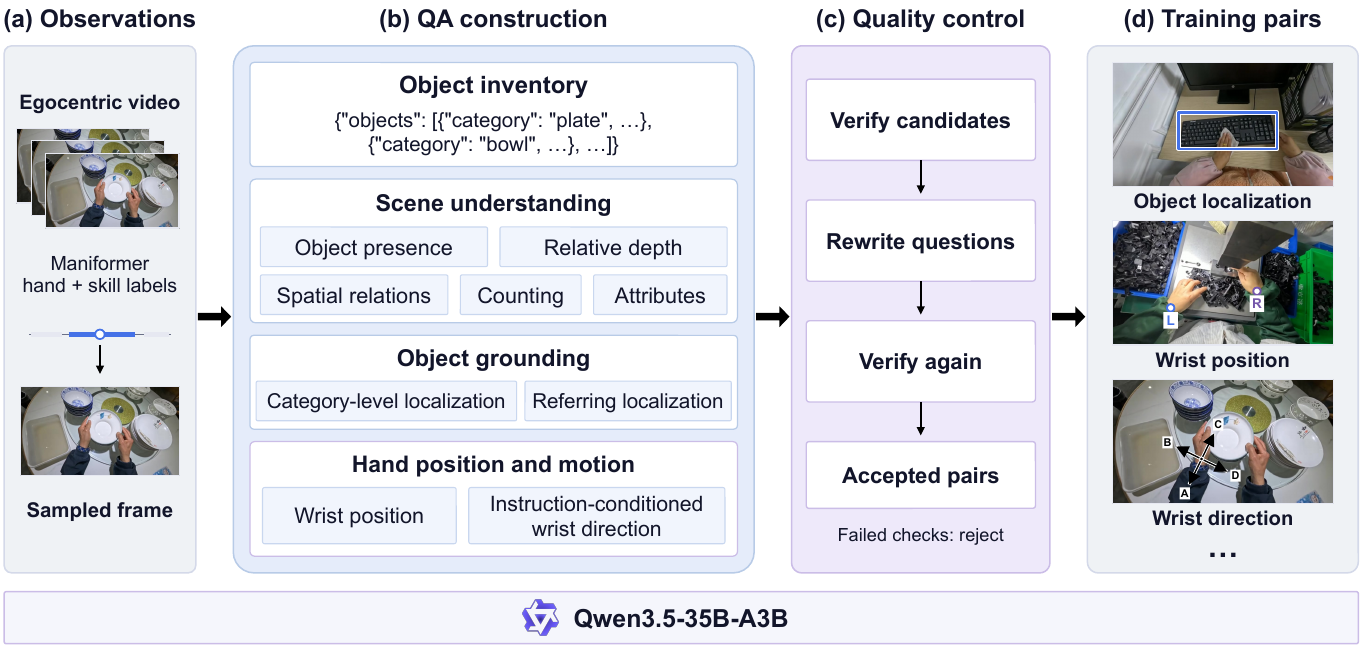}
  \caption{Automated VQA construction. (a) Frames are sampled from videos using Maniformer's hand and skill annotations. (b) Qwen3.5-35B-A3B generates QA pairs for scene understanding, object grounding, as well as wrist position and motion targets. (c) All types undergo verification, rewriting, and verification of the rewritten pairs. Failed checks reject a pair. (d) Accepted pairs are merged for training, with representative visualizations of object boxes, wrist centers, and candidate motion arrows.}
  \label{fig:vqa-generation-pipeline}
\end{figure}

Having defined the question types, we next describe how they are constructed from annotated recordings. Recall from Sec.~\ref{sec:corpus-sources} that Maniformer's hand-pose estimator recovers hand keypoints, while its in-house VLM supplies task instructions, subtask descriptions, and atomic-skill labels. The former provides geometric references, while the latter associate each observation with an interaction segment and its instruction. Using these inputs, as shown in Fig.~\ref{fig:vqa-generation-pipeline}, our pipeline samples frames, constructs candidate QA pairs, and applies verification, question rewriting, and a second verification round.

\textbf{Selecting observations with usable interaction evidence.}
Given a segmented episode, we first project both wrists into the head-camera image using the camera intrinsics. Within each segment, we retain contiguous intervals in which both projections stay inside the image. Then, we sample up to 5 mid-interval frames per episode, retaining the associated subtask description and wrist trajectory for QA construction.

\textbf{Constructing semantic and geometric answers.}
For each sampled frame, we construct answers from two complementary sources. Qwen3.5-35B-A3B~\cite{qwen35_2026} first produces the visible-object inventory, excluding hands and arms, which is the answer to the object-presence question. Then, the model uses the inventory to generate depth, spatial-relation, counting, and attribute pairs, while the object category also supplies the target for category-level and referring localization. In parallel, the projected wrist trajectories determine the current wrist centers and one-second net displacement. This displacement determines the correct candidate arrow, with a static option for net displacement below 15 pixels. Thus, scene and grounding answers come from visual interpretation, whereas hand answers are computed from the supplied motion annotations.

\textbf{Checking the evidence before refining the question.}
Subsequently, all question types undergo verification, question rewriting, and a second verification round. The first round rejects malformed outputs and answers that disagree with the visual evidence. Note that Qwen3.5-35B-A3B performs visual verification and question rewriting through separate requests. In particular, hand position and motion questions undergo the additional checks which are detailed below.

\textbf{Rewriting questions and verifying them again.}
Initial questions follow task-specific generation prompts, but can contain repetitive context or verbose formatting instructions. Therefore, after the first verification round, we rewrite questions into clearer, more varied language while retaining each answer verbatim. The rewrite must preserve object references, coordinate conventions, anatomical left and right, motion horizons, static thresholds, and option identities. However, we observe that a wording change can still alter the intended referent or introduce an unsupported visual claim. Hence, we verify the rewritten pairs again through fresh model requests. This second round checks that the revised question remains consistent with both the visual evidence and the unchanged answer.

\textbf{Additional checks for hand position and motion.}
For questions involving \emph{hand position and motion}, we compare projected wrist annotations with independent image-based estimates, using the current frame for position and intermediate and future frames as well for motion. Direction questions also undergo an answerability check using only the current frame with candidate arrows and the subtask instruction, with the stored answer and future frames withheld. We reject pairs with inconsistent geometry and direction pairs for which the verifier cannot answer or selects an option different from the trajectory-derived answer.

\textbf{Exporting training pairs.}
Finally, we export each accepted pair as an input image, a question, and an answer. Box and wrist coordinates are normalized to $[0,1000]$ on the padded 448\texttimes448 training canvas, with the origin at the upper-left corner.

\subsection{Corpus Composition and Visualization}
\label{app:vqa-composition}
\label{app:vqa-visual-examples}

Tab.~\ref{tab:vqa-composition} summarizes the corpus retained after construction and verification. Concretely, the training source contains 33,175,653 question--answer pairs: 25,884,581 for scene understanding, 4,873,617 for object grounding, and 2,417,455 for hand position and motion. The counts differ across types because each candidate must satisfy the corresponding construction and verification criteria. For instance, direction questions must additionally pass the wrist postion and answerability check described above, which further restricts the retained pairs.

\begingroup
\newcommand{\vqaExampleScale}{0.85}
\setlength{\textfloatsep}{7pt plus 1pt minus 1pt}
\setlength{\intextsep}{3pt plus 1pt minus 1pt}
\captionsetup{skip=3pt}

To complement these corpus statistics, the visualizations in Fig.~\ref{fig:vqa-scene-examples}--\ref{fig:vqa-motion-examples} show one complete pair per question type with visulization. The displayed questions and answers retain their source content, with JSON indentation added for readability. Scene questions use the original frame, localization and wrist-position pairs additionally show answer overlays, and direction pairs show the current arrow image alongside future evidence. Overlays that display answers and frames used only for verification are marked \emph{Verification only}, distinguishing them from the model inputs.

\begin{table}[H]
  \centering
  \caption{Composition of the embodied VQA corpus. Each question type is illustrated once in Fig.~\ref{fig:vqa-scene-examples}--\ref{fig:vqa-motion-examples}.}
  \label{tab:vqa-composition}
  \setlength{\tabcolsep}{5pt}
  \renewcommand{\arraystretch}{1.10}
  \resizebox{0.73\linewidth}{!}{%
  \begin{tabularx}{\linewidth}{@{}X >{\centering\arraybackslash}p{0.22\linewidth} >{\centering\arraybackslash}p{0.22\linewidth}@{}}
    \ReportTopRule
    \tablehead{Question type} & \tablehead{QA pairs} & \tablehead{Share of total} \\
    \ReportMidRule
    \cellcolor{GradeGood}\textbf{Scene understanding} & \cellcolor{GradeGood}\textbf{25,884,581} & \cellcolor{GradeGood}\textbf{78.02\%} \\
    Object presence & 4,952,293 & 14.93\% \\
    Relative depth & 5,695,029 & 17.17\% \\
    Spatial relations & 5,697,077 & 17.17\% \\
    Counting & 3,209,687 & 9.67\% \\
    Attributes & 6,330,495 & 19.08\% \\
    \addlinespace[2pt]
    \cellcolor{GradeLow}\textbf{Object grounding} & \cellcolor{GradeLow}\textbf{4,873,617} & \cellcolor{GradeLow}\textbf{14.69\%} \\
    Category-level localization & 2,530,810 & 7.63\% \\
    Referring localization & 2,342,807 & 7.06\% \\
    \addlinespace[2pt]
    \cellcolor{TableHeadNeutral}\textbf{Hand position and motion} & \cellcolor{TableHeadNeutral}\textbf{2,417,455} & \cellcolor{TableHeadNeutral}\textbf{7.29\%} \\
    Wrist position & 2,399,179 & 7.23\% \\
    Instruction-conditioned \mbox{wrist direction} & 18,276 & 0.06\% \\
    \ReportMidRule
    \textbf{Total} & \textbf{33,175,653} & \textbf{100.00\%} \\
    \bottomrule
  \end{tabularx}
  }
\end{table}

\begin{figure}[H]
  \centering
  \includegraphics[width=\vqaExampleScale\linewidth]{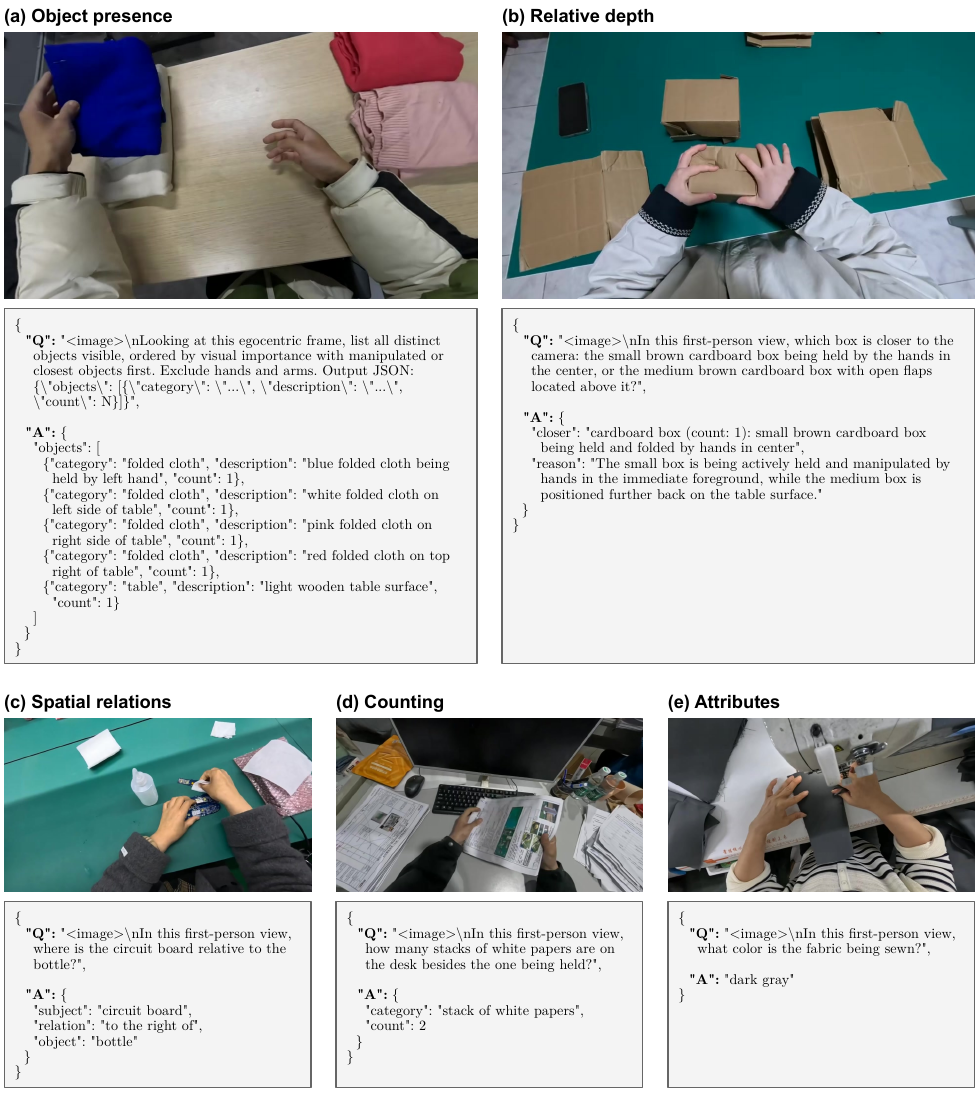}
  \caption{Visualization of VQA in the dimension of \textbf{Scene understanding}. (a) lists the cloths and table, (b) compares the depths of two boxes, (c) locates a circuit board relative to a bottle, and (d) and (e) ask about the number of paper stacks and the fabric color, respectively.}
  \label{fig:vqa-examples}
  \label{fig:vqa-scene-examples}
  \label{fig:vqa-scene-examples-continued}
\end{figure}

\begin{figure}[H]
  \centering
  \includegraphics[width=\vqaExampleScale\linewidth]{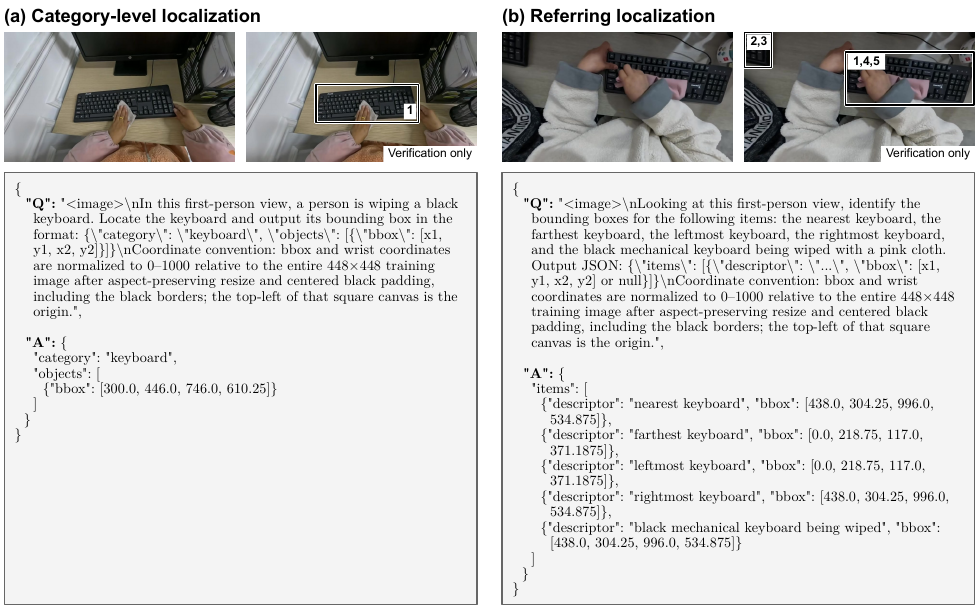}
  \caption{Visualization of VQA in the dimension of \textbf{Object grounding}. (a) localizes a keyboard by category, while (b) resolves descriptions such as nearest, farthest, and being wiped. Each pair shows the model input on the left and the bounding-box answer overlay on the right. Repeated box indices indicate descriptions that share a referent.}
  \label{fig:vqa-localization-examples}
  \label{fig:vqa-grounding-examples}
  \label{fig:vqa-affordance-examples}
\end{figure}

\begin{figure}[H]
  \centering
  \includegraphics[width=\vqaExampleScale\linewidth]{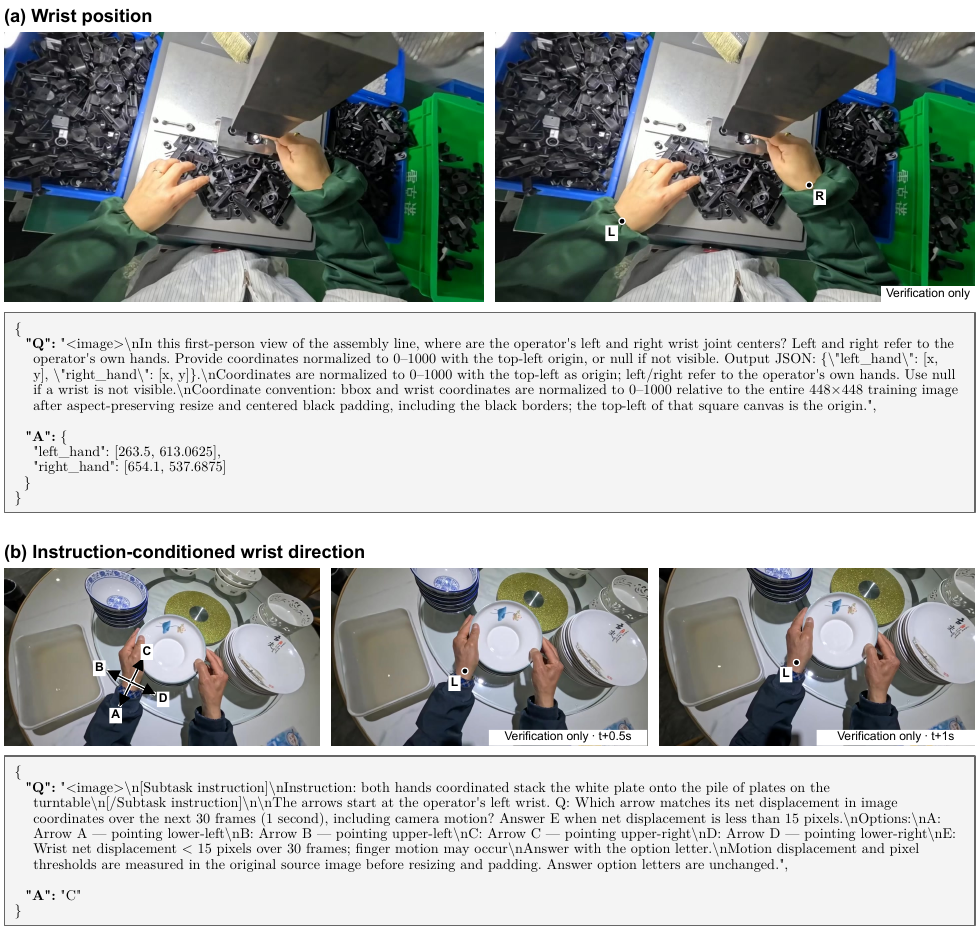}
  \caption{Visualization of VQA in the dimension of \textbf{Hand position and motion}. (a) Current wrist centers, with L/R referring to the operator's own hands. (b) Instruction-conditioned direction; the current frame with candidate arrows is the model input, and future frames show why option~C matches the recorded plate-stacking motion. These future frames provide verification evidence only.}
  \label{fig:vqa-motion-examples}
\end{figure}
\endgroup

\section{Public Simulation Leaderboards}
\label{app:public-simulation}

We complement the real-world experiments with two public simulation benchmarks to examine how EgoCraft adapts to different embodiments and task demands. RoboCasa-GR1-Tabletop~\cite{grootn1_2025} tests dexterous tabletop manipulation with a humanoid, while RoboCasa365~\cite{robocasa365_2026} tests mobile manipulation and generalization to new skill compositions. We load our pre-trained checkpoint and fine-tune it on each benchmark's official training data using action supervision only. We detail the training settings and compare EgoCraft with previous methods in the following subsections.

\newcommand{\benchvenue}[1]{\hspace{0.5em}\textcolor{gray}{{\normalfont[#1]}}}

\subsection{RoboCasa-GR1-Tabletop}
\label{app:robocasa-gr1}

RoboCasa-GR1-Tabletop~\cite{grootn1_2025} extends RoboCasa~\cite{robocasa_2024} to the Fourier GR-1 humanoid, which has two arms, dexterous hands, and a movable waist. Its 24 language-conditioned tasks cover two aspects of tabletop manipulation: six \emph{Articulated} tasks combine object placement with closing a drawer, cabinet, or microwave, and 18 \emph{Rearrangement} tasks require moving objects between surfaces and containers. Together, they assess grasping and placement as well as interaction with articulated receptacles. The released teleoperation dataset provides 1,000 demonstrations per task, totaling 24,000 episodes.

We fine-tune on all 24,000 demonstrations for 50,000 optimizer steps, using two nodes with 16 NVIDIA H200 GPUs and a global batch size of 256. The policy receives the proprioceptive state and current head-camera image which is resized with padding to 448\texttimes448. For each arm, the policy predicts delta end-effector pose in the head-camera frame fixed at the start of the action chunk, together with six absolute control targets for each hand. At inference, arm targets in each chunk are mapped to joint commands by the benchmark's whole-body inverse-kinematics controller. We evaluate 50 episodes per task, giving 1,200 episodes in total.

\begin{table}[!ht]
  \centering
  \caption{Success rates (\%) on RoboCasa-GR1-Tabletop. Best performance is marked with \textbf{Bold}.}
  \label{tab:public-gr1}
  \begingroup
  \setlength{\tabcolsep}{8pt}
  \renewcommand{\arraystretch}{1.32}
  \begin{tabular}{@{}lccc|c@{}}
    \ReportTopRule
    \tablehead{Method} & \tablehead{Type} & \tablehead{Articulated} & \tablehead{Rearrangement} & \tablehead{Overall} \\
    \ReportMidRule
    GR00T N1.6~\cite{grootn1_2025}\benchvenue{arXiv'25} & VLA & 24.17 & 55.43 & 47.60 \\
    SOMA~\cite{soma_2026}\benchvenue{ICML'26} & VLA & -- & -- & 52.00 \\
    LDA-1B~\cite{lda1b_2026}\benchvenue{RSS'26} & WAM & 56.33 & 55.06 & 55.38 \\
    CoRE-VLA~\cite{corevla_2026}\benchvenue{CoRL'26} & VLA & -- & -- & 56.50 \\
    IntentVLA~\cite{intentvla_2026}\benchvenue{EMNLP'26} & VLA & 59.70 & 56.10 & 57.00 \\
    ABot-M0~\cite{abotm0_2026}\benchvenue{arXiv'26} & VLA & 61.67 & 57.11 & 58.30 \\
    OpenWAM-$\alpha$~\cite{wang2026openwam}\benchvenue{arXiv'26} & WAM & -- & -- & 60.50 \\
    JoyAI-RA~\cite{joyaira_2026}\benchvenue{arXiv'26} & VLA & 71.67 & 60.33 & 63.20 \\
    ACE-Ego-0~\cite{aceego_2026}\benchvenue{arXiv'26} & VLA & 59.00 & 77.44 & 72.83 \\
    WALA~\cite{wala_2026}\benchvenue{arXiv'26} & WAM & \textbf{80.33} & 73.44 & 75.17 \\
    CF-WAM~\cite{cfwam_2026}\benchvenue{arXiv'26} & WAM & 75.00 & 85.00 & 82.50 \\
    WorldBridge~\cite{worldbridge_2026}\benchvenue{arXiv'26} & WAM & -- & -- & 82.75 \\
    R$^2$-WAM~\cite{r2wam_2026}\benchvenue{arXiv'26} & WAM & 79.67 & 86.33 & 84.67 \\
    \ReportMidRule
    \textbf{Ours} & VLA & 78.67 & \textbf{89.89} & \textbf{87.08} \\
    \bottomrule
  \end{tabular}
  \endgroup
\end{table}

As shown in Tab.~\ref{tab:public-gr1}, our method achieves an overall SR of 87.08\%, exceeding R$^2$-WAM by 2.41\% and WorldBridge by 4.33\%. Notably, our method achieves an SR of 89.89\% on the \emph{Rearrangement} suite, substantially outperforming R$^2$-WAM (86.33\%). These results demonstrate EgoCraft's superior performance on dexterous manipulation tasks.

\subsection{RoboCasa365}
\label{app:robocasa365}

RoboCasa365~\cite{robocasa365_2026} evaluates household mobile manipulation with a Franka Panda arm mounted on an Omron mobile base. It contains 365 tasks across 2,500 kitchen scenes, covering 65 atomic skills and 300 composite tasks. We use its 50-task multi-task learning benchmark, comprising 18 \emph{Atomic-Seen} tasks for individual skills, 16 \emph{Composite-Seen} tasks for skill combinations represented in training, and 16 \emph{Composite-Unseen} tasks for held-out combinations. Evaluation takes place in the pre-training kitchen scenes, with the held-out group testing new skill combinations in familiar environments.

We perform model training for 150,000 optimizer steps, using eight nodes with 64 NVIDIA H200 GPUs and a global batch size of 128. The training set contains 32,043 public human demonstrations across 65 atomic and 235 composite tasks, provided in the OpenWAM LeRobot conversion. At timestep $t$, the policy receives the current proprioceptive state and images from two external cameras and one wrist camera. Each camera provides four frames at timesteps $t-6$, $t-4$, $t-2$, and $t$, yielding 12 input images in total. Images are resized with padding to 448\texttimes448. We use the benchmark's native 12-dimensional action interface, comprising the arm's delta end-effector pose in the robot base frame, gripper commands, base velocities, torso motion, and an arm/base control mode. We evaluate 50 episodes per task, giving 2,500 episodes in total.

\begin{table}[!ht]
  \centering
  \caption{Success rates (\%) on the RoboCasa365 50-task benchmark. Best performance is marked with \textbf{Bold}.}
  \label{tab:public-robocasa365}
  \begingroup
  \setlength{\tabcolsep}{2.5pt}
  \renewcommand{\arraystretch}{1.32}
  \resizebox{\linewidth}{!}{%
  \begin{tabular}{@{}lcccc|c@{}}
    \ReportTopRule
    \tablehead{Method} & \tablehead{Type} & \tablehead{Atomic-Seen} & \tablehead{Composite-Seen} & \tablehead{Composite-Unseen} & \tablehead{Overall} \\
    \ReportMidRule
    Diffusion Policy~\cite{diffusion_policy_2023}\benchvenue{RSS'23} & Visuomotor & 15.70 & 0.20 & 1.30 & 6.10 \\
    $\pi_0$~\cite{pi0_2024}\benchvenue{RSS'25} & VLA & 34.60 & 6.10 & 1.10 & 14.80 \\
    $\pi_{0.5}$~\cite{pi05_2025}\benchvenue{CoRL'25} & VLA & 39.60 & 7.10 & 1.20 & 16.90 \\
    GigaWorld-Policy 0.1~\cite{gigaworldpolicy_2026}\benchvenue{ECCV'26} & WAM & 44.40 & 11.80 & 2.90 & 20.70 \\
    GR00T N1.6~\cite{grootn1_2025}\benchvenue{arXiv'25} & VLA & 51.10 & 9.40 & 1.70 & 21.90 \\
    GR00T N1.5~\cite{grootn1_2025}\benchvenue{arXiv'25} & VLA & 50.70 & 14.80 & 2.70 & 23.90 \\
    OpenWAM-$\alpha$~\cite{wang2026openwam}\benchvenue{arXiv'26} & WAM & 69.70 & 32.10 & 8.90 & 38.20 \\
    ABot-M0.5~\cite{abotm05_2026}\benchvenue{arXiv'26} & WAM & 75.60 & 37.70 & 3.30 & 40.30 \\
    ABot-M0.6~\cite{abotm0_2026}\benchvenue{arXiv'26} & VLA & 79.40 & 48.30 & 7.90 & 46.60 \\
    PatchWAM~\cite{patchwam_2026}\benchvenue{arXiv'26} & WAM & 78.70 & 46.40 & 13.80 & 47.60 \\
    ProWAM~\cite{prowam_2026}\benchvenue{arXiv'26} & WAM & 76.00 & 46.50 & 18.20 & 48.10 \\
    Meituan-Robotics-0~\cite{meituanrobotics_2026}\benchvenue{arXiv'26} & VLA & 77.30 & 57.80 & 27.10 & 55.00 \\
    Xiaomi-Robotics-1~\cite{xiaomirobotics_2026}\benchvenue{arXiv'26} & VLA & 80.20 & 57.10 & 32.10 & 57.40 \\
    \ReportMidRule
    \textbf{Ours} & VLA & \textbf{81.44} & \textbf{58.88} & \textbf{32.50} & \textbf{58.56} \\
    \bottomrule
  \end{tabular}
  }
  \endgroup
\end{table}

EgoCraft leads the compared methods on all three task groups in Tab.~\ref{tab:public-robocasa365}. It achieves 81.44\% success on \emph{Atomic-Seen} and 58.88\% on \emph{Composite-Seen}, covering both individual skills and their combinations. On \emph{Composite-Unseen}, which requires executing skill combinations absent from training, it reaches 32.50\% success, compared with 32.10\% for Xiaomi-Robotics-1 and 27.10\% for Meituan-Robotics-0. Across all 50 tasks, the overall SR is 58.56\%, exceeding these two methods by 1.16\% and 3.56\%, respectively. These results support the effectiveness of pre-training on egocentric data in improving atomic skill execution and generalization to unseen skill compositions.

\clearpage
\section{Zero-Shot Task Details}
\label{app:eval-tasks}
\label{app:zs-tasks}

As detailed in Tab.~\ref{tab:zs-tasks}, we present the 100 zero-shot tasks of \S~\ref{sec:cap-taxonomy} with their instructions, capability categories, and SRs over five trials at each pre-training data scale.

{\normalfont\footnotesize
\definecolor{ZSTableFill}{HTML}{EDF2FD}
\setlength{\tabcolsep}{3.5pt}
\renewcommand{\arraystretch}{1.05}
\begin{longtable}{@{}>{\raggedright\arraybackslash}p{0.55\linewidth} l ccc>{\columncolor{ZSTableFill}}c}
  \caption{Zero-shot tasks and success rates (\%) over five trials at 30K, 50K, 75K, and 100K hours of pre-training data. Overall reports full-task SR over all 500 trials per checkpoint. \textbf{Bold} marks the highest nonzero SR in each row.}
  \label{tab:zs-tasks}\\
  \ReportTopRule
  \tablehead{Instruction} & \tablehead{Category} & \tablehead{30K} & \tablehead{50K} & \tablehead{75K} & \tablehead{100K} \\
  \ReportMidRule
  \endfirsthead
  \ReportTopRule
  \tablehead{Instruction} & \tablehead{Category} & \tablehead{30K} & \tablehead{50K} & \tablehead{75K} & \tablehead{100K} \\
  \ReportMidRule
  \endhead
  \bottomrule
  \endfoot
    Pick up the largest block with the right arm. & Instruction grounding & 0 & \textbf{20} & 0 & \textbf{20} \\
    Pick up the nearest cup with the right arm. & Instruction grounding & 0 & \textbf{40} & 20 & 20 \\
    Put the apple into the red basket with the right arm. & Instruction grounding & \textbf{100} & \textbf{100} & \textbf{100} & \textbf{100} \\
    Put the red square into the paper cup. & Instruction grounding & 20 & \textbf{60} & 20 & \textbf{60} \\
    Stack the red square on top of the other red square. & Instruction grounding & 0 & 0 & \textbf{20} & 0 \\
    Push the black box to the middle with your right arm. & Instruction grounding & 40 & \textbf{60} & 0 & 40 \\
    The left arm places a mug on the left side of the table. & Instruction grounding & \textbf{100} & \textbf{100} & \textbf{100} & \textbf{100} \\
    Pick up the red cup and put it into the container on the right with the right arm. & Instruction grounding & 0 & \textbf{20} & 0 & 0 \\
    Pick up the white shallow bowl and place it on the wooden tray without touching the red cup, using the right arm. & Instruction grounding & 20 & 0 & \textbf{40} & 20 \\
    Pick up the charger and place it to the right of the power strip with the right arm. & Instruction grounding & 0 & 0 & 0 & 0 \\
    The right arm places the bottle on the right side of the table. & Instruction grounding & \textbf{100} & \textbf{100} & \textbf{100} & \textbf{100} \\
    The right arm places the spoon on the right side of the table. & Instruction grounding & \textbf{100} & \textbf{100} & \textbf{100} & \textbf{100} \\
    The right arm places the mouse in the yellow storage box. & Instruction grounding & 60 & 20 & 80 & \textbf{100} \\
    Place the cup on the coaster in front of the laptop with the right arm. & Instruction grounding & 60 & 60 & \textbf{80} & 60 \\
    Place the cup to the left of the pink plate with the right arm. & Instruction grounding & \textbf{40} & 0 & \textbf{40} & 0 \\
    The right arm places the bottled drink into the blue shopping basket. & Instruction grounding & \textbf{100} & 80 & \textbf{100} & \textbf{100} \\
    Put the apple on the table, not into the bowl, with the right arm. & Instruction grounding & \textbf{100} & 80 & 20 & 40 \\
    Place the book right next to the other book so that they touch, using the right arm. & Instruction grounding & \textbf{100} & 80 & 80 & 60 \\
    The right arm places the broom on the right side of the table. & Instruction grounding & \textbf{100} & \textbf{100} & \textbf{100} & \textbf{100} \\
    The right arm places a towel in the middle of the table. & Instruction grounding & \textbf{100} & 0 & \textbf{100} & \textbf{100} \\
    Push the water bottle to the left side of the table with the right arm. & Instruction grounding & 20 & \textbf{40} & 20 & 0 \\
  \ReportMidRule
    Pick up the rolling pin with the right arm. & Object generalization & 20 & 60 & 40 & \textbf{100} \\
    Put the marker pen into the open drawer with the right arm. & Object generalization & \textbf{80} & 0 & 40 & 40 \\
    Place the remote control onto the tray with the right arm. & Object generalization & \textbf{100} & 0 & 60 & 40 \\
    Put the mantou into the basin with the right arm. & Object generalization & \textbf{100} & \textbf{100} & \textbf{100} & \textbf{100} \\
    Use the left arm to pass the remote control to the right arm. & Object generalization & 40 & \textbf{80} & \textbf{80} & 60 \\
    The left arm picks up the stapler from the table. & Object generalization & 20 & \textbf{100} & 80 & \textbf{100} \\
    The right arm places the toy car on the table. & Object generalization & \textbf{100} & \textbf{100} & \textbf{100} & \textbf{100} \\
    Pick up the wooden spatula with the right arm, hand it to the left arm in the air, then let the left arm place it on the right side of the table. & Object generalization & 0 & 0 & 0 & 0 \\
    Use both arms to carry the bowl to the right side of the table and put it down. & Object generalization & 0 & 0 & \textbf{20} & 0 \\
    Take the orange out of the bowl, put it on the table to the right of the bowl, then put it back into the bowl with the right arm. & Object generalization & 0 & 0 & 0 & 0 \\
    The left arm picks up a plate. & Object generalization & \textbf{100} & 60 & \textbf{100} & 80 \\
    The right arm picks up a charger. & Object generalization & 0 & 20 & 20 & \textbf{40} \\
    Pick up the scissors and put them on the white paper with the right arm. & Object generalization & \textbf{80} & 40 & 60 & 60 \\
    The right arm places the hair clip into the storage box. & Object generalization & 60 & \textbf{100} & 60 & 80 \\
    Put the orange into the bowl with your right arm. & Object generalization & \textbf{100} & \textbf{100} & 80 & \textbf{100} \\
    The right arm places the bagged snack in the basket. & Object generalization & \textbf{100} & 80 & 80 & \textbf{100} \\
    Use the left arm to pass the paper cup to the right arm. & Object generalization & 0 & 60 & \textbf{100} & 20 \\
    The right arm picks up the sponge. & Object generalization & 40 & \textbf{100} & 80 & \textbf{100} \\
    The right arm places a block on the white wooden board. & Object generalization & \textbf{100} & \textbf{100} & 60 & 20 \\
    The right arm takes the apple out of the basket and puts it on the plate. & Object generalization & 0 & 0 & \textbf{20} & 0 \\
  \ReportMidRule
    Pour the white sesame into the plate with the right arm. & Tool use & \textbf{100} & 60 & 80 & 0 \\
    Pour the water from the cup into the bowl with the right arm. & Tool use & 20 & \textbf{40} & 20 & \textbf{40} \\
    Wipe the keyboard with the towel with the right arm. & Tool use & \textbf{100} & \textbf{100} & 60 & \textbf{100} \\
    Wipe the bottle with the right arm. & Tool use & 40 & \textbf{100} & 60 & \textbf{100} \\
    Hold the dustpan steady with one arm and use the brush in the other arm to sweep the paper scraps into the dustpan. & Tool use & 0 & 0 & 0 & 0 \\
    Pick up the spoon and use it to push the yellow block to the right with the right arm. & Tool use & 0 & 0 & 0 & 0 \\
    put the steamed bun  into the bowl with the right arm. & Tool use & 20 & \textbf{40} & 20 & 20 \\
    Stir the spoon in the bowl in a circle with the right arm. & Tool use & 0 & 0 & 0 & \textbf{20} \\
    The right arm sweeps the paper balls on the table with the broom. & Tool use & 60 & \textbf{100} & \textbf{100} & 80 \\
    Scoop some beans from the bowl with the spoon using the right arm. & Tool use & 0 & 0 & 0 & \textbf{60} \\
    Scoop the ping-pong ball out of the shallow tray with the slotted spoon using the right arm. & Tool use & 0 & 0 & 0 & 0 \\
    Clip the clothespin onto the edge of the cardboard with both arms. & Tool use & 0 & 0 & 0 & 0 \\
    Use the scissors to cut the paper strip with the right arm. & Tool use & 0 & 0 & 0 & 0 \\
    Pick up the brush and sweep the paper ball into the dustpan with the right arm. & Tool use & 0 & 0 & 0 & 0 \\
    Use the food tongs to pick up the bread slice and put it on the plate with the right arm. & Tool use & 60 & \textbf{80} & 20 & 20 \\
    Both arms coordinate to wipe the mouse with the cloth. & Tool use & 0 & \textbf{100} & 60 & 0 \\
  \ReportMidRule
    Pick up the towel from the rod with the right arm. & Non-rigid objects & 0 & \textbf{60} & 40 & 40 \\
    Pull out one piece of tissue from the tissue bag with the right arm. & Non-rigid objects & 20 & \textbf{60} & 20 & 40 \\
    Fold the towel in half once with the right arm. & Non-rigid objects & 0 & 0 & 0 & 0 \\
    Cover the purple block with the gray towel using the right arm. & Non-rigid objects & 40 & \textbf{60} & 40 & 20 \\
    Roll the cloth into a tube with both arms. & Non-rigid objects & 0 & 0 & 0 & 0 \\
    Fold this sheet of blue paper in half with both arms. & Non-rigid objects & 0 & 0 & 0 & 0 \\
    The right arm places the sock into the storage basket. & Non-rigid objects & \textbf{100} & \textbf{100} & 80 & \textbf{100} \\
    Put the socks into the open drawer with the right arm. & Non-rigid objects & 80 & 80 & 0 & \textbf{100} \\
    Put the towel into the open storage basket with the right arm. & Non-rigid objects & \textbf{100} & \textbf{100} & 80 & \textbf{100} \\
    Straighten the rope into a line on the table with both arms. & Non-rigid objects & \textbf{20} & \textbf{20} & 0 & 0 \\
    Cover the bowl with the towel using the right arm. & Non-rigid objects & \textbf{60} & \textbf{60} & 40 & \textbf{60} \\
  \ReportMidRule
    Stack the paper cup on the other paper cup with the right arm. & Stable placement & \textbf{20} & 0 & \textbf{20} & 0 \\
    Stack the coaster on the other coaster with the right arm. & Stable placement & 60 & \textbf{100} & 20 & 40 \\
    Stack the bowl on the other bowl with the right arm. & Stable placement & 40 & \textbf{80} & 20 & 60 \\
    Straighten the coconut water bottle with the right arm. & Stable placement & 0 & 0 & 0 & \textbf{20} \\
    Stack the three paper cups into one stack with the right arm. & Stable placement & 0 & 0 & 0 & 0 \\
    Put the green block into the red cup, then put the red cup into the blue bowl with the right arm. & Stable placement & 0 & 0 & 0 & 0 \\
    Stack the small plate onto the large plate with the right arm. & Stable placement & \textbf{80} & \textbf{80} & 0 & 20 \\
    The right arm stacks the sock on top of a sock. & Stable placement & \textbf{100} & 40 & 80 & \textbf{100} \\
    Set the fallen paper cup upright with the right arm. & Stable placement & 0 & 0 & 0 & 0 \\
  \ReportMidRule
    Insert the straw into the plastic cup with the right arm. & Insertion & 0 & 0 & 0 & 0 \\
    Insert the bread into the bread machine with the right arm. & Insertion & 0 & 20 & \textbf{60} & 40 \\
    Hang the mug on the hook of the cup rack with the right arm. & Insertion & 0 & 0 & \textbf{20} & 0 \\
    The right arm puts the toothbrush into the cup. & Insertion & 20 & 0 & 20 & \textbf{60} \\
    The right arm inserts the flower into the vase. & Insertion & 20 & 20 & 20 & \textbf{40} \\
    The right arm puts the pen into the pen holder. & Insertion & 0 & 0 & 0 & \textbf{100} \\
    Insert the plug into the power strip with the right arm. & Insertion & 0 & 0 & 0 & 0 \\
    Put the spoon into the cutlery holder with the right arm. & Insertion & \textbf{20} & 0 & 0 & 0 \\
  \ReportMidRule
    Close the light blue box lid with the right arm. & Articulated objects & \textbf{60} & 40 & 40 & 40 \\
    Cover the trash can with its lid with the right arm. & Articulated objects & 20 & 40 & 60 & \textbf{100} \\
    Close the open book with the right arm. & Articulated objects & 0 & 0 & \textbf{20} & \textbf{20} \\
    Unscrew the pen cap with both arms while holding the pen. & Articulated objects & 0 & 0 & \textbf{60} & 0 \\
    Open the top drawer with the right arm. & Articulated objects & 0 & 0 & \textbf{20} & \textbf{20} \\
    Open the white lunch box with both arms: one arm holds the box steady while the other unlatches the front clip and lifts the lid. & Articulated objects & \textbf{40} & \textbf{40} & 0 & 0 \\
    Pull open the drawer by its bar handle with the right arm. & Articulated objects & 0 & 0 & 0 & \textbf{60} \\
    Unscrew the loosened bottle cap with the right arm. & Articulated objects & 0 & 0 & 0 & \textbf{20} \\
  \ReportMidRule
    Pick up the toothpaste standing in the cup with the right arm. & Retrieval & 0 & \textbf{40} & \textbf{40} & 20 \\
    Take out the middle book from the bookshelf with the right arm. & Retrieval & 20 & 40 & \textbf{100} & 40 \\
    Pick up the purple block under the gray towel with the right arm. & Retrieval & \textbf{20} & 0 & 0 & 0 \\
    Move the gray towel off the blue block, then pick up the blue block with the right arm. & Retrieval & 0 & \textbf{20} & 0 & 0 \\
    Pick up the phone partly covered by the towel with the right arm. & Retrieval & 0 & \textbf{40} & 0 & 0 \\
    The right arm takes the orange out of the paper box. & Retrieval & 0 & 20 & \textbf{80} & 60 \\
    The right arm takes the apple out of the basket. & Retrieval & 0 & 0 & 20 & \textbf{80} \\
  \ReportMidRule
    \multicolumn{2}{@{}l}{\textbf{Overall}} & 35.4 & 39.4 & 37.2 & \textbf{41.0} \\
\end{longtable}
}

\section{Scoring Criteria for Real-World Robot Tasks}
\label{app:score-gradient}
\begingroup
\newenvironment{ecTaskList}{%
  \begin{itemize}[leftmargin=1.2em,itemsep=1.5pt,parsep=0pt,topsep=3pt]\small
}{\end{itemize}}

In this section, we describe the scoring criteria for the real-world evaluations in Secs.~\ref{sec:posttrain-eval} and~\ref{sec:ablations}. The task descriptions below summarize the starting scene, required actions, and successful outcome, while the visual examples illustrate the corresponding scoring criteria.

To evaluate task execution, we report two complementary metrics, \ie the \emph{full-task success rate} and the \emph{task progress score}. Specifically, we evaluate each task through designated substeps, each of which may contain multiple actions. Substeps receive 0 for failure or 1 for completion. For specific tasks, we also award 0.5 for partial outcomes defined in their scoring criteria. \emph{Full-task success rate} reports the percentage of trials in which all required substeps are completed. The \emph{task progress score} captures partial completion as the mean substep score across trials, expressed as a percentage.

We organize the task descriptions below into four groups: few-shot adaptation (Sec.~\ref{sec:cap-fewshot}), long-horizon manipulation (Sec.~\ref{sec:cap-longhorizon}), dexterous manipulation (Sec.~\ref{sec:cap-wuji}), and additional ablation tasks (Sec.~\ref{sec:ablations}).

\Needspace{6\baselineskip}
\par\medskip\noindent\textbf{Few-shot adaptation tasks.} As visualized in Fig.~\ref{fig:score-few-shot}, this group contains four tasks. Each task uses 25 trials across 5 test cases, with 5 trials per case.
\begin{ecTaskList}
\item \textbf{Bread to toaster.} A slice of bread starts in a bowl beside the toaster. The robot must lift it clear of the bowl and insert it into the narrow toaster slot, where it must remain after release.
\item \textbf{Stack three bowls.} Three bowls start separately on the table. The robot nests the left bowl in the center bowl, then adds the right bowl to form a single stack.
\item \textbf{Fold clothes.} A garment lies spread out beside a basket. The robot folds it from front to back, then from side to side, and places the folded garment completely inside the basket.
\item \textbf{Clean desktop with tool.} Three scraps lie on the table alongside a broom and a dustpan. The robot picks up the broom and hands it to the other gripper, grasps the dustpan, sweeps the scraps into it, and empties the dustpan into the bin. All three scraps must end up in the bin. If no scraps reach the bin, the disposal substep receives 0 and the trial is not a full success, even when earlier substeps earn partial credit.
\end{ecTaskList}

\begin{figure}[!htbp]
  \centering
  \includegraphics[width=\linewidth]{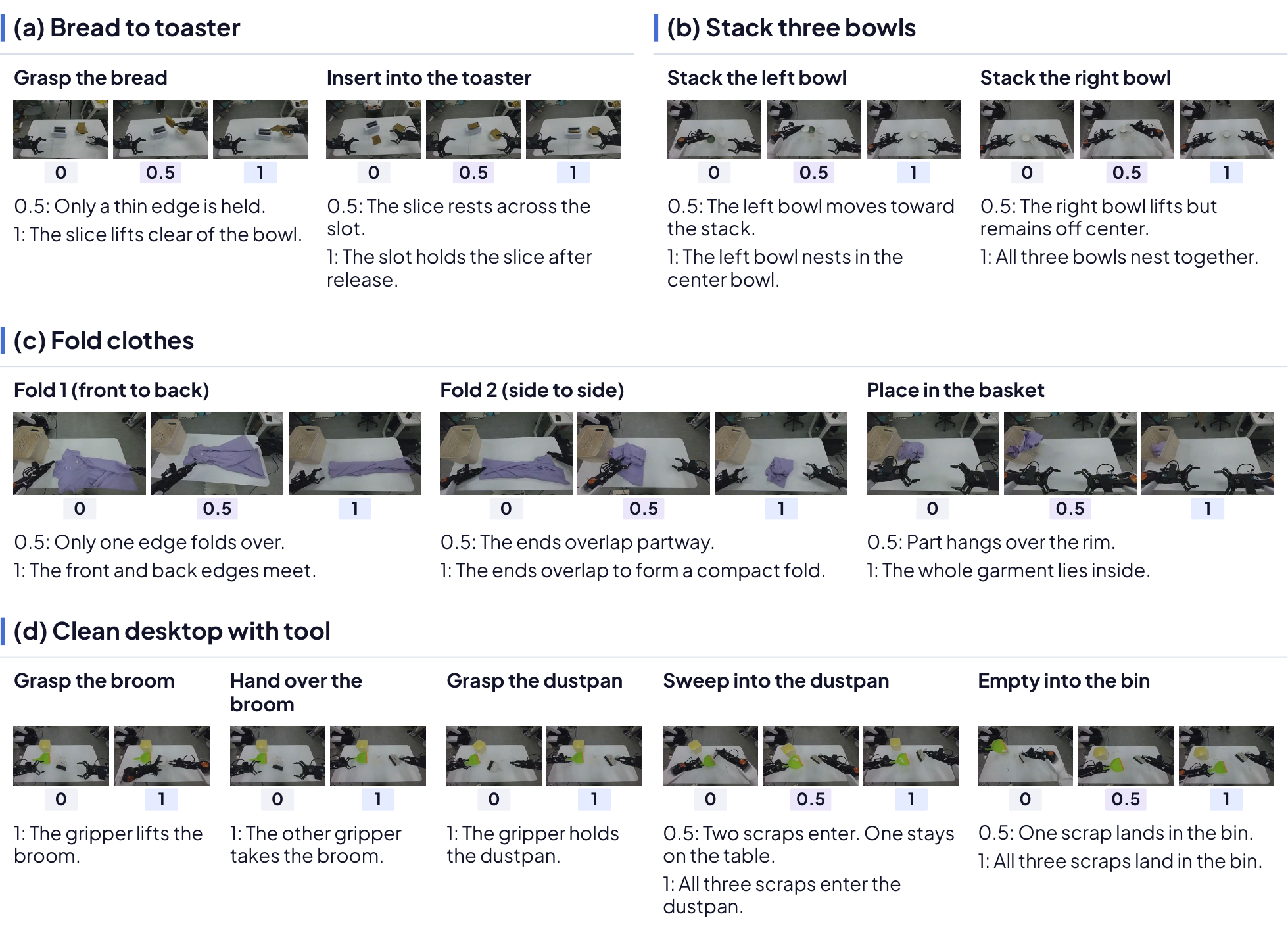}
  \caption{Scoring examples for few-shot adaptation tasks. (a)--(d) follow the task-list order. Numbers beneath the frames denote the illustrated substep scores; criteria for partial and complete outcomes are listed below each set.}
  \label{fig:score-few-shot}
\end{figure}

\FloatBarrier
\Needspace{6\baselineskip}
\par\medskip\noindent\textbf{Long-horizon manipulation tasks.} This group contains four tasks. Each task uses 10 trials across 2 test cases, with 5 trials per case. Fig.~\ref{fig:score-long-horizon} illustrates all scored stages.
\begin{ecTaskList}
\item \textbf{Tidy table.} The table holds a marker, a pen holder, a piece of trash, and a mouse beside a computer. The robot inserts the marker into the holder, bins the trash, sets the holder upright, and transfers the mouse between grippers before placing it to the right of the computer.
\item \textbf{Store hair dryer.} A hair dryer with a loose cord lies beside a closed storage box. The robot winds the cord around the dryer and sets it down before opening the box. It must then place both the dryer and cord inside and close the lid.
\item \textbf{Shelve books.} Two books, one open, lie on the table near a shelf. The robot first closes the open book, then moves each book to the table edge, lifts it, and transfers it between grippers for shelving. Both books must remain on the shelf.
\item \textbf{Spread jam on bread.} The table holds a slice of bread, a plate, a closed jam jar, and a spoon. The robot places the bread on the plate, opens the jar, sets the lid down, and uses the spoon to scoop and spread the jam onto the bread. It must then replace the lid.
\end{ecTaskList}

\begin{figure}[!htbp]
  \centering
  \includegraphics[width=\linewidth]{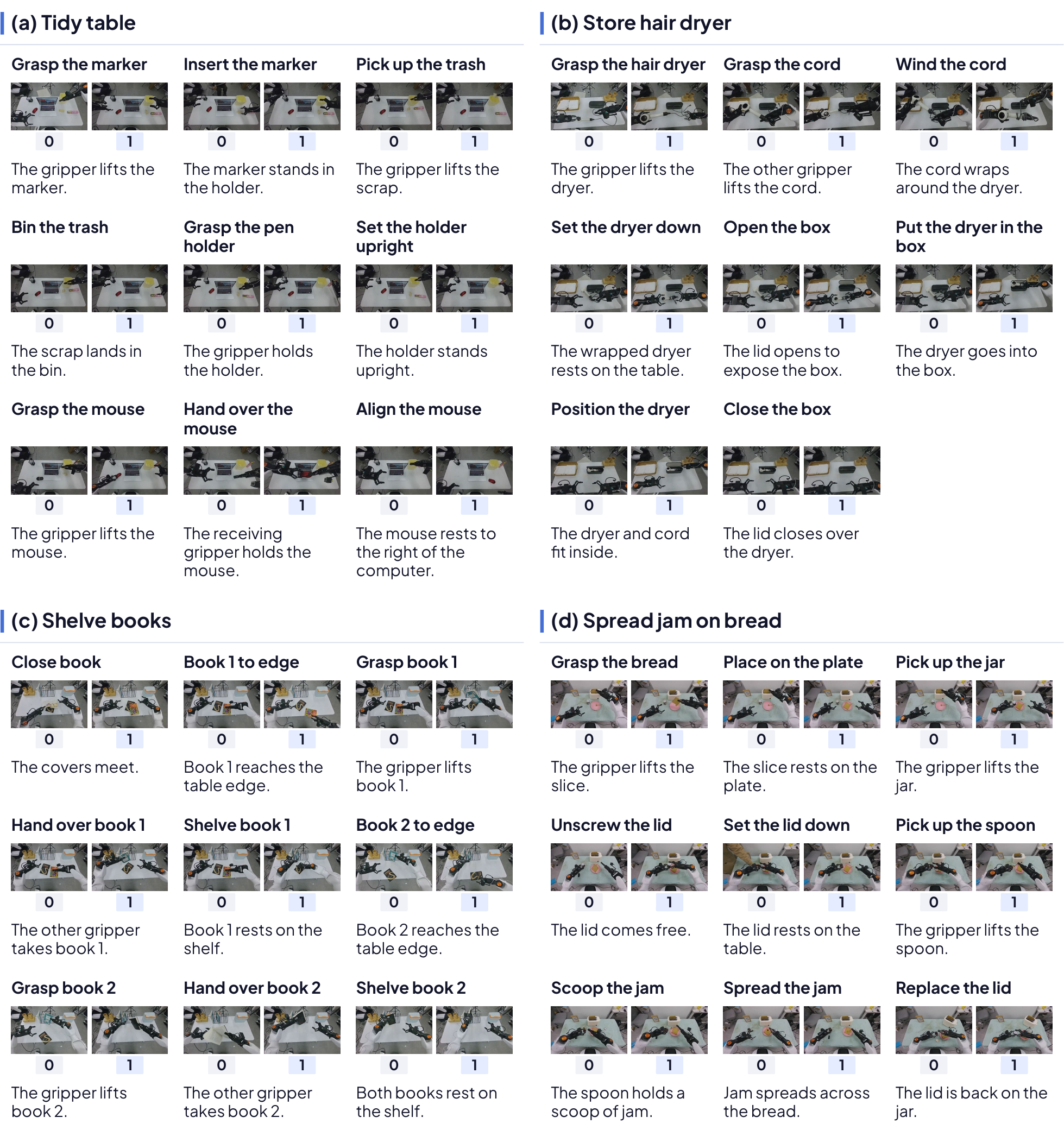}
  \caption{Scoring examples for long-horizon manipulation tasks. (a)--(d) follow the task-list order. Each pair shows an incomplete (0) and completed (1) stage, with its completion criterion below.}
  \label{fig:score-long-horizon}
\end{figure}

\FloatBarrier
\Needspace{6\baselineskip}
\par\medskip\noindent\textbf{Dexterous manipulation tasks.} As shown in Fig.~\ref{fig:score-dexterous}, this group contains six tasks. Each task uses 25 trials across 5 test cases, with 5 trials per case.
\begin{ecTaskList}
\item \textbf{Bun to basin.} The robot must grasp and lift a steamed bun from outside the basin, then release it inside.
\item \textbf{Wipe whiteboard.} A circle is drawn on the whiteboard, and an eraser rests on the table. The robot must pick up the eraser and erase the entire circle.
\item \textbf{Stack bowls.} Three bowls start separately on the table. The two scored substeps are stacking one bowl with the left hand and adding the remaining bowl with the right hand; grasping and placement belong to the same stacking substep. All three bowls must remain nested after placement for full-task success.
\item \textbf{Bun to paper cup.} A bun rests on a board beside tongs and a paper cup. The robot must use the tongs to lift the bun and release it inside the cup.
\item \textbf{Tidy trash.} The robot must pick up all trash scattered on the table and deposit it in the bin.
\item \textbf{Sweep trash.} Scraps lie on the table beside a broom and a dustpan. The robot transfers the broom between its hands, picks up the dustpan, sweeps the scraps into it, and empties all of them into the bin.
\end{ecTaskList}

\begin{figure}[!htbp]
  \centering
  \includegraphics[width=\linewidth]{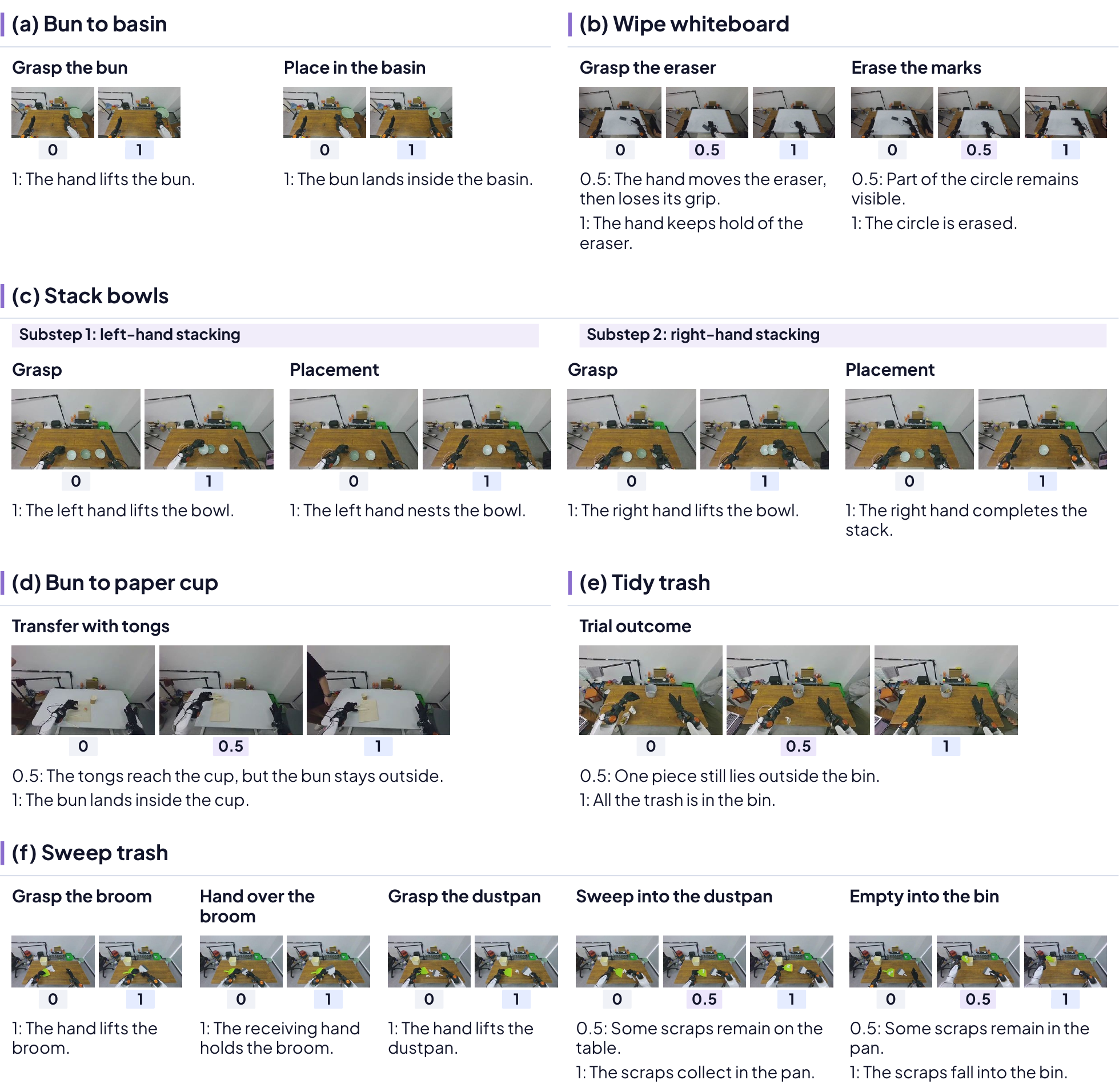}
  \caption{Scoring examples for dexterous manipulation tasks. (a)--(f) follow the task-list order. For \emph{stack bowls}, the grasping and placement panels illustrate actions within each of the two scored stacking substeps.}
  \label{fig:score-dexterous}
\end{figure}

\FloatBarrier
\Needspace{6\baselineskip}
\par\medskip\noindent\textbf{Additional ablation tasks.} The ablations reuse tasks from the groups above and introduce five additional task types, as illustrated in Fig.~\ref{fig:score-ablations}. Each task uses 25 trials in the standard evaluation. The action-grading and pre-training-schedule ablations use 5 initial object positions per task, while \emph{pick and place} and \emph{pouring} use 5 object--position configurations. Each position or configuration is tested 5 times.
\begin{ecTaskList}
\item \textbf{Insert straw.} In the hand-representation ablation, a straw lies in a bowl near a cup on the left. The robot must lift the straw without lifting the bowl, then insert it into the left cup, where it must remain after release.
\item \textbf{Block to basin.} The robot must pick up a block from outside the basin and release it inside.
\item \textbf{Hang mug.} The robot must lift a mug and hang it by its handle on the hook, which must support it after release.
\item \textbf{Pick and place.} The configurations use a pen in a holder, a box in a tray, or a sponge. The robot must lift the object, carry it to the designated target, and release it there. The examples illustrate the pen transfer.
\item \textbf{Pouring.} The configurations combine two pouring vessels with three target containers. The robot must lift the vessel, pour into the target without spilling, and set the vessel down so that it stands upright after release. The examples show a jug and cup.
\end{ecTaskList}

The initial-pose robustness test in Sec.~\ref{sec:ablation-posttrain} additionally evaluates \emph{sponge pick-and-place} and \emph{bottle pouring}. Each task uses 10 trials with height perturbations and 10 with pitch perturbations.

\begin{figure}[!htbp]
  \centering
  \includegraphics[width=\linewidth]{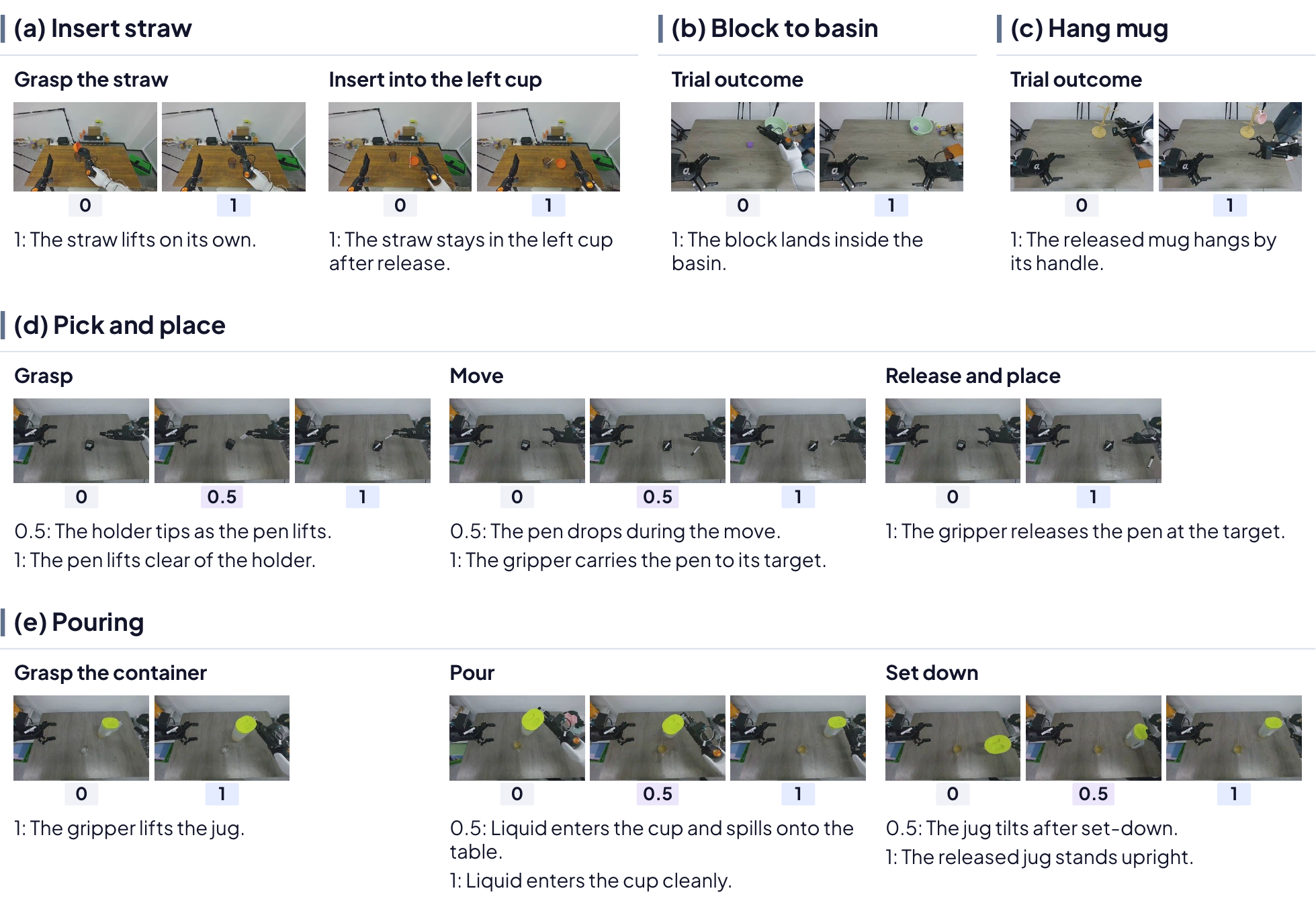}
  \caption{Scoring examples for additional ablation tasks. (a)--(e) follow the task-list order. Partial credit is available only for the illustrated graded criteria.}
  \label{fig:score-ablations}
\end{figure}

\FloatBarrier
\endgroup

\end{document}